\documentclass[
  pra,
 reprint,
  superscriptaddress,
  amsmath,
  amssymb,
  aps,
  longbibliography
]{revtex4-2}

\usepackage{tikz}
\usetikzlibrary{positioning,fit,arrows.meta}
\usepackage{graphicx}
\usepackage{amsmath,amssymb,amsfonts}
\usepackage{amsthm}
\usepackage{bm}
\usepackage{mathrsfs}
\usepackage{booktabs}
\usepackage{multirow}
\usepackage{enumerate}
\usepackage{subcaption}
\usepackage{placeins}
\usepackage{pgfplots}
\pgfplotsset{compat=1.18}
\usepackage{url}
\usepackage{hyperref}
\usepackage[capitalize]{cleveref}
\usepackage{chngcntr}

\usepackage{xcolor}
\usepackage{environ}
\definecolor{CRoldColor}{RGB}{170,35,45}
\definecolor{CRnewColor}{RGB}{20,65,170}
\newif\ifCRshowold
\CRshowoldtrue
\newif\ifCRcolorchanges
\CRcolorchangestrue
\newcounter{CRarchive}
\makeatletter
\NewEnviron{CRold}[1][]{%
  \ifCRshowold
    \par\begingroup
    \stepcounter{CRarchive}%
    \def\CR@counters{equation,theorem,lemma,proposition,corollary,definition,example,remark,figure,table,section,subsection,subsubsection,footnote}%
    \@for\CR@counter:=\CR@counters\do{%
      \@ifundefined{c@\CR@counter}{}{%
        \expandafter\edef\csname CR@saved@\CR@counter\endcsname{\number\value{\CR@counter}}%
      }%
      \@ifundefined{theH\CR@counter}{}{%
        \expandafter\edef\csname theH\CR@counter\endcsname{CRold.\arabic{CRarchive}.\CR@counter.\noexpand\arabic{\CR@counter}}%
      }%
    }%
    \let\CR@savedtheequation\theequation
    \renewcommand{\theequation}{old-\CR@savedtheequation}%
    \let\label\@gobble
    \let\label@in@display\@gobble
    \let\ltx@label\@gobble
    \color{CRoldColor}\hypersetup{allcolors=CRoldColor}%
    \noindent\textbf{Before (#1).}\par\nobreak
    \BODY\par
    \@for\CR@counter:=\CR@counters\do{%
      \@ifundefined{c@\CR@counter}{}{%
        \setcounter{\CR@counter}{\csname CR@saved@\CR@counter\endcsname}%
      }%
    }%
    \endgroup\par
  \fi
}

\makeatother
\graphicspath{{fig/}}

\allowdisplaybreaks

\hypersetup{
  colorlinks=true,
  linkcolor={blue},
  filecolor={Maroon},
  citecolor={blue},
  urlcolor={blue}
}

\newtheorem{definition}{Definition}
\newtheorem{theorem}{Theorem}
\newtheorem{corollary}{Corollary}
\newtheorem{proposition}{Proposition}
\newtheorem{lemma}{Lemma}
\newtheorem{example}{Example}
\newtheorem{remark}{Remark}

\DeclareMathOperator*{\argmin}{argmin}

\newcommand{\bmA}{{\mathbf{A}}}

\newcommand{\bmy}{{\mathbf{y}}}
\newcommand{\bmx}{{\mathbf{x}}}
\newcommand{\bmX}{{\mathbf{X}}}
\newcommand{\bmc}{{\mathbf{c}}}
\newcommand{\bmz}{{\mathbf{z}}}

\newcommand{\bmtheta}{{\boldsymbol{\theta}}}

\newcommand{\bmTheta}{{\boldsymbol{\Theta}}}

\newcommand{\cH}{{\mathcal{H}}}

\newcommand{\cJ}{{\mathcal{J}}}
\newcommand{\cR}{{\mathcal{R}}}
\newcommand{\cS}{{\mathcal{S}}}
\newcommand{\cE}{{\mathcal{E}}}
\newcommand{\cK}{{\mathcal{K}}}
\newcommand{\cT}{{\mathcal{T}}}
\newcommand{\cX}{{\mathcal{X}}}
\newcommand{\cF}{{\mathcal{F}}}
\newcommand{\cG}{{\mathcal{G}}}

\newcommand{\cM}{{\mathcal{M}}}
\newcommand{\cY}{{\mathcal{Y}}}
\newcommand{\cU}{{\mathcal{U}}}
\newcommand{\cD}{{\mathcal{D}}}

\newcommand{\cL}{{\mathcal{L}}}
\newcommand{\cN}{{\mathcal{N}}}

\newcommand{\bbE}{{\mathbb{E}}}

\newcommand{\bbR}{{\mathbb{R}}}
\newcommand{\bbH}{{\mathbb{H}}}
\newcommand{\bbC}{{\mathbb{C}}}
\newcommand{\bbN}{{\mathbb{N}}}
\newcommand{\bbP}{{\mathbb{P}}}

\newcommand{\scrF}{{\mathscr{F}}}
\newcommand{\scrM}{{\mathscr{M}}}

\begin{document}

\title{Quantum Kernel Methods for Functional Data}

\author{Kyujin Lee}
\email{lkjdoc1@snu.ac.kr}
\affiliation{Department of Statistics, Seoul National University, Seoul 08826, Republic of Korea}

\author{Jisu Kim}
\email{jkim82133@snu.ac.kr}
\affiliation{Department of Statistics, Seoul National University, Seoul 08826, Republic of Korea}

%\date{\today}

\begin{abstract}
We propose a quantum-kernel regression framework for
function-valued classical inputs.
The framework applies quantum data encodings pointwise
over a compact index domain and constructs an integrated
kernel for functional inputs.
The induced kernel defines an RKHS representation of
models specified by Hermitian operator-valued measurement
profiles, with regularized predictors expressed through
finite kernel expansions.
We study prediction in a statistical regression setting
with random output noise.
Under uniform spectral and fourth-moment assumptions,
we establish prediction-risk upper and minimax lower
bounds in probability that account for the sample size
and an encoding-dependent covariance scale.
For two explicit block-encoding families, we construct
a non-Gaussian functional input distribution under which
these assumptions hold uniformly in the qubit number.
We distinguish the original fixed-strength encodings
from phase-scaled variants: the former have nonconstant
limiting kernels, whereas the latter have a vanishing
covariance scale.
Numerical studies illustrate the phase-scaled models,
whose target functions and signal variances vary with
the qubit number.
We also apply the fixed-strength encodings to the
Seoul Bike Sharing Demand dataset.
\end{abstract}

\maketitle
%\CRlegend

\section{Introduction} \label{ch:intro}
% -----------------------------------------------------------

Recently, quantum machine learning (QML) has been studied in a wide range of learning tasks, including quantum principal component analysis \citep{Lloyd2014}, quantum support vector machines and classification \citep{Rebentrost2014, Havlicek2019, Ding2025}, quantum neural networks \citep{Schuld2014, Abbas2021}, and quantum kernel methods \citep{Havlicek2019, Huang2021, CaoWang2025, Thanasilp2024}.
The use of quantum kernels and quantum feature maps is discussed in detail in \citet{SchuldKilloran2019} and \citet{Schuld2021}.
In the quantum-kernel models considered here, classical input data are mapped into quantum states, or equivalently density matrices, through a suitable quantum encoding, and the predictor is linear in the corresponding quantum feature representation.
Within this representation, estimating the regression function corresponds to selecting a Hermitian measurement operator.
In particular, \citet{Schuld2021} showed that supervised quantum models with fixed data encodings can be reformulated as kernel methods, where the quantum kernel induces an RKHS and training the model is equivalent to optimizing over the corresponding RKHS.

Functional data analysis provides a natural statistical framework for data observed over a continuum, such as curves, trajectories, or time-indexed processes.
In functional regression, at least one input or output is modeled as a random function on a compact domain $\cT$.
In this paper, we focus on the function-to-scalar setting, where the classical input is function-valued and the target output is real-valued.
The statistical theory of functional linear regression has been extensively studied, including convergence rates and minimax prediction theory; see, for example, \citet{CaiHall2006}, \citet{HallHorowitz2007}, \citet{CaiYuan2012}, and \citet{GuoLiHsing2024}.
These works show that the prediction risk in functional regression depends on the sample size, the regularity of the function-valued inputs, and the spectral decay of the associated covariance or kernel operator.
Nonlinear extensions include functional generalized additive models, which express the mean response through an integral of a pointwise nonlinear function of the functional input \citep{McLean2014}.
This integral structure provides a useful classical reference for the pointwise quantum encodings considered here.

Quantum-kernel learning has also been studied from the perspective of generalization and spectral properties \citep{Huang2021,Kubler2021}.
In particular, \citet{Kubler2021} considered regression with random output noise and analyzed the inductive bias of quantum kernels through their spectra.
\citet{ShaydulinWild2022} studied how the bandwidth of a quantum kernel controls expressivity and affects generalization as the qubit number changes.
Finite measurement sampling and quantum system noise have also been analyzed in quantum-kernel learning \citep{Wang2021}.
These measurement and device effects are distinct from the statistical output noise considered in our regression model.
Building on these perspectives, we consider a supervised learning setting in which the classical input is function-valued and defined on a compact domain $\cT$.
We allow random output noise with conditional mean zero and bounded conditional variance, without specifying a parametric error distribution.
Our focus is the functional feature representation, its encoding-dependent covariance spectrum, and the resulting prediction risk.

To handle function-valued inputs within a quantum-kernel framework, we introduce a functional quantum kernel and its induced kernel $K$.
The resulting kernel defines an RKHS, which provides an equivalent representation of the corresponding measurement-based quantum model.
In this sense, our approach extends the kernel formulation of supervised quantum models in \citet{Schuld2021} from finite-dimensional classical inputs to function-valued inputs on a compact domain.
Within this framework, we study prediction risk in a regression model with statistical output noise, using the spectral approach of classical functional regression theory.
In classical kernel and functional regression settings, the prediction risk is typically governed by the sample size $M$ and the spectral properties of the underlying covariance or kernel operator.
In the present quantum setting, the number of qubits $n$ also affects the data-encoding map and hence the induced kernel.
Under uniform spectral and fourth-moment assumptions
on the encoded features, we derive prediction-risk
bounds in probability that depend on the sample
size $M$ and a qubit-dependent covariance scale $a_n$.
We give a non-Gaussian input family with tunable
coordinate correlations for which both assumptions
hold for the E1 and E2 block encodings, uniformly
over all positive integer qubit numbers and correlation
parameters in a fixed range.
A separate phase-scaled version of both pure-state
encodings provides a concrete example with the
qubit-dependent spectral scale $a_n=n^{-1}$ under
the same input distribution.
For these phase-scaled encodings, we report empirical
covariance spectra and evaluate prediction risks using
100 independent repetitions per correlation setting.
We also analyze the large-$n$ behavior of the
original fixed-strength E1 and E2 block encodings.

For the block construction, we use separable
rotation blocks and IQP-style blocks with diagonal
single-qubit and pairwise phase terms.
The input dimension is fixed at $p=4$.
When fewer than four qubits are available, a fixed
linear projection reduces the input dimension.
For $n\ge4$, all four coordinates enter each
four-qubit block without linear compression.
At fixed encoding strength, both families have
nonconstant limiting kernels and admit exact classical
kernel evaluation.
The phase-scaled variants used in the numerical
study have the covariance scale $a_n=1/n$.

The rest of the paper is organized as follows.
In \cref{sec:regression_framework}, we introduce the functional data-encoding map and the corresponding quantum kernels for function-valued classical inputs.
In \cref{sec:Functional quantum models and reproducing kernel Hilbert spaces}, we construct the RKHS induced by the functional quantum kernel $K$ and study its basic properties.
In \cref{sec:Training functional quantum models}, we show that training the measurement-based quantum model admits an equivalent kernel representation.
In \cref{sec:prediction risk}, we analyze the minimax prediction risk and its joint dependence on the sample size $M$ and the number of qubits $n$.
In \cref{sec:Simulation studies}, we establish the
qubit-dependent spectral scale for phase-scaled E1/E2
circuits and report their empirical spectra and
100-repetition prediction-risk comparisons.
Finally, \cref{sec:Real data application} reports a
Seoul Bike Sharing Demand analysis using the
original fixed-strength encodings.

% -----------------------------------------------------------
\section{Function-valued inputs, quantum feature maps and kernels} \label{sec:regression_framework}
% -----------------------------------------------------------
% -----------------------------------------------------------
Throughout the paper, $n$ denotes the number of qubits and $M$ denotes the number of training samples. 
For a real number $u$, $\lceil u\rceil$ is the smallest integer greater than or equal to $u$.

Let $\cT\subset\bbR^d$ be compact, equipped with Lebesgue measure, and assume $0<|\cT|<\infty$.
The real Hilbert space $L_2(\cT)$ consists of equivalence classes of measurable square-integrable functions, with
\[
\langle f,g\rangle_2=\int_{\cT}f(t)g(t)\,{\rm d}t,
\qquad \|f\|_2^2=\langle f,f\rangle_2.
\]
All Hilbert spaces carry their norm Borel sigma-fields; a functional input $\bmX$ is measurable as an $L_2^p(\cT)$-valued random element.

For a finite-dimensional real or complex vector $z$, $\|z\|$ denotes its Euclidean norm.
For a matrix $A$, we use the Hilbert--Schmidt norm
$\|A\|_{HS}=\{\operatorname{tr}(A^\dagger A)\}^{1/2}$;
$\|T\|_{\rm op}$ denotes the operator norm of a bounded operator $T$.
Norms in other Hilbert spaces carry a space subscript, as in $\|f\|_2$.
We use $\otimes$ in two settings: between qubit spaces, states, or gates it is the usual tensor product; for $u,v$ in a real Hilbert space $\mathcal V$, $u\otimes v$ is the rank-one operator on $\mathcal V$ given by
$(u\otimes v)h=\langle v,h\rangle_{\mathcal V}u$ for $h\in\mathcal V$.
The latter convention is used for covariance operators and their spectral expansions.
We consider classical inputs of the form
\begin{equation*}
\bmx=(x_1,\ldots,x_p)^\top \in \cX \subset L_2^p(\cT),
\end{equation*}
where each realization $\bmx(\cdot)$ is a function-valued input.

% -----------------------------------------------------------
\subsection{Function-valued inputs and quantum feature map} \label{sec:Regression framework and feature map}
Classical functional linear regression provides a useful reference point. 
After centering the input and output, the corresponding regression setting is written as
\begin{equation}\label{FLM1}
Y=\sum_{j=1}^p\int_{\cT} X_j(t) \beta_{0j}(t)\,{\rm d}t+\varepsilon,
\end{equation}
where $\beta_{0j}(\cdot)$ are unknown function in $L_2(\cT)$, and $\varepsilon$  satisfies $\bbE(\varepsilon \, | \, X_1,\dots, X_p)=0$ and $\operatorname{Var}(\varepsilon \,| \, X_1,\dots, X_p)<\infty$.
In the quantum setting developed below, the pointwise input value $\bmx(t)\in\bbR^p$ is encoded into an $n$-qubit quantum state. 
The resulting density operator will be used as the quantum feature representation of the function-valued input.

A \textit{pure quantum state} is represented by a unit vector $|\psi\rangle$ in a complex Hilbert space $\bbH$.
Its density operator is $\rho=|\psi\rangle\langle\psi|$, so
\[
\rho=\rho^\dagger\succeq0,\qquad
\operatorname{tr}(\rho)=1,\qquad \rho^2=\rho.
\]

Throughout this paper, we restrict attention to $n$-qubit quantum systems.
Accordingly, the Hilbert space of the quantum system is $\bbH=(\bbC^2)^{\otimes n}\cong \bbC^{2^n}$.
For an initial state $| \psi_0 \rangle$ and a \textit{data-encoding quantum circuit} $U(\bmx(t))$ depending on the functional value $\bmx(t)$, we can define a \textit{data-encoding feature map}.
The term \textit{data-encoding feature map} is defined in Definition 6.1 of \citet{SchuldPetruccione2021}.
In our setting, however, we consider a functional feature space. 
To distinguish our framework from the standard data-encoding feature map, we introduce the term \textit{functional data-encoding feature map} in this section.
We extend data-encoding feature map to functional inputs in a pointwise manner.
%---------------------------------------------------------------------------------------%
\begin{definition}[Functional data-encoding feature map]\label{def:functional_data_encoding_feature_map} 
Let $\cT$ be a compact domain, and let $\cX\subset L_2^p(\cT)$ be a class of $p$-dimensional real-valued functional inputs on $\cT$.
Consider an $n$-qubit quantum system, and let $\cF$ be the space of complex-valued $2^n \times 2^n$--dimensional matrices equipped with the Hilbert--Schmidt inner product $\langle A,B\rangle_{HS}=\operatorname{tr}(A^\dagger B)$ for $A, B \in \cF$.
Let $|\psi_0\rangle \in \bbC^{2^n}$ be a fixed normalized initial state, and let $\cU(2^n)$ be the set of unitary operators on ${\bbC}^{2^n}$, that is,
\begin{equation}\label{Unitary_set}
\cU(2^n):=\{Q\in{\bbC}^{2^n\times 2^n}: Q^\dagger Q=QQ^\dagger=I\}.
\end{equation}
Let $U:\bbR^p\to\cU(2^n)$ be a Borel-measurable unitary-valued map.
The \textit{functional data-encoding feature map} $\Phi: \cX \times \cT \to \cF$ is defined by 
\begin{equation*}
\begin{aligned}
\Phi(\bmx,t):=\rho_\bmx(t):=| \psi_\bmx(t) \rangle \langle \psi_\bmx(t) |,
\end{aligned}
\end{equation*}
where $| \psi_\bmx(t)\rangle:=U(\bmx(t)) | \psi_0 \rangle$.
Indeed, for each $(\bmx,t) \in \cX \times \cT$, $\rho_\bmx(t)$ is a pure-state density operator acting on $\bbC^{2^n}$.
\end{definition}
%---------------------------------------------------------------------------------------%
The density operator $\rho_\bmx(t)$ is used as the feature representation because quantum-mechanical expectation values are linear in density operators. 
Therefore, by setting $\Phi(\bmx,t)=\rho_\bmx(t)$, the encoded input can later be paired with Hermitian operator-valued measurement functions through Hilbert--Schmidt inner products.

Since $\rho_\bmx(t)\in\cF$ for each $t\in\cT$, the encoded input $\rho_\bmx(\cdot)$ is naturally viewed as an $\cF$-valued function on $\cT$. 
We define the corresponding feature space by
\begin{equation*}
\cG:=L_2(\cT;\cF)=\left\{A:\cT\to\cF:\int_{\cT}\|A(t)\|_{HS}^2\,{\rm d}t<\infty\right\}
\end{equation*}
as the feature space for encoded function-valued inputs. This space is equipped with
the inner product
\begin{equation}\label{cG_inner_product}
\begin{aligned}
\langle A,B\rangle_{\cG}
=
\int_{\cT}
\langle A(t),B(t)\rangle_{HS}\, {\rm d}t.
\end{aligned}
\end{equation}
Since $\cF$ is a Hilbert space, $\cG$ is also a Hilbert space.

% -----------------------------------------------------------
\subsection{Functional quantum kernel and its induced kernel} \label{sec:Functional quantum kernel and its induced kernel}

We extend the notion of the \textit{quantum kernel} in Definition 6.2 of \citet{SchuldPetruccione2021} from finite-dimensional inputs to function-valued inputs.
%---------------------------------------------------------------------------------------%
\begin{definition}[Functional quantum kernel]\label{def:functional_quantum_kernel} 
Let $\Phi : \cX \times \cT \to \cF$ be the functional data-encoding feature map defined in \cref{def:functional_data_encoding_feature_map}. 
The functional quantum kernel on $\cX\times\cT$ is defined as
\begin{equation*}
\begin{aligned}
\kappa\big((\bmx,t),(\bmx',t')\big)
&:= \langle \Phi(\bmx,t), \Phi(\bmx',t') \rangle_{HS}
\\
&= \operatorname{tr}\!\big( \rho_\bmx(t)\rho_{\bmx'}(t') \big)\\
&=|\langle \psi_{\bmx}(t)| \psi_{\bmx'}(t')\rangle |^2
\end{aligned}
\end{equation*}
for $\bmx, \bmx' \in \cX$ and $t, t' \in \cT$.
\end{definition}
%---------------------------------------------------------------------------------------%

For any finite collection $(\bmx_i,t_i)$ and real coefficients $c_i$,
\begin{equation}\label{eq:pointwise-kernel-psd}
\begin{aligned}
&\sum_{i,j=1}^M c_ic_j
\kappa((\bmx_i,t_i),(\bmx_j,t_j))\\
&\qquad=\left\|\sum_{i=1}^Mc_i\rho_{\bmx_i}(t_i)\right\|_{HS}^2
\ge0.
\end{aligned}
\end{equation}
Thus, $\kappa$ is positive semidefinite directly from its Hilbert--Schmidt feature representation.

In addition to $\cG$, we further define the subset of Hermitian-valued functions in $\cG$ as
\begin{equation}\label{Hermitian_space}
\cG_{\rm{Herm}}:= \{B \in \cG: B(t)=B^{\dagger}(t) \quad \text{ for a.e. } t\in\cT  \}.
\end{equation}
Here a.e. stands for ``almost everywhere''. 
This means that the Hermitian condition may fail only on a set of measure zero. 
Such exceptional sets are irrelevant in $L_2$-type spaces, since functions that differ only on sets of measure zero represent the same element and give the same integrated quantities.

Note that $\cG_{\rm{Herm}}$ is not a complex subspace in general.
For example, take $B\in\cG_{\rm{Herm}}$ with $B\neq 0$.
Then, the set $\{t\in\cT:B(t)\ne0\}$ has positive measure, and on this set $(iB(t))^\dagger=-iB(t)\ne iB(t)$.
Hence, $iB\notin\cG_{\rm{Herm}}$.
Although $\cG_{\rm{Herm}}$ is not a complex subspace of $\cG$, the following proposition establishes that, when equipped with the restriction of the inner product on $\cG$, it is a real Hilbert space.

Throughout this paper, pointwise expressions use fixed measurable representatives of $L_2$ elements. The kernel $\kappa$ on pointwise arguments is understood for these representatives. If $\bmx=\widetilde\bmx$ a.e., then
\[
\Phi_\bmx=\Phi_{\widetilde\bmx}\quad\hbox{in }\cG.
\]
Consequently, the integrated kernel $K$ and model $f_\cM$ below do not depend on the representative. We suppress a.e. qualifications in integrated expressions.

%---------------------------------------------------------------------------------------%
\begin{proposition}[$\cG_{\rm{Herm}}$ is a real Hilbert space]\label{prop:cG_Herm_is_a_real_Hilbert_space}
$\cG_{\rm{Herm}}$ is a closed real linear subspace of $\cG$. 
Consequently, equipped with the restriction of the inner product on $\cG$, $\cG_{\rm{Herm}}$ is a real Hilbert space.
\end{proposition}
%---------------------------------------------------------------------------------------%
For each $\bmx\in\cX$, let $\Phi_\bmx(t):=\Phi(\bmx,t)$.
We define the \textit{induced functional quantum kernel} $K: \cX \times \cX \to \bbR$ by
\begin{equation}\label{RKHS_kernel}
K(\bmx,\bmx'):=\langle \Phi_\bmx,\Phi_{\bmx'}\rangle_{\cG},
\qquad \bmx,\bmx'\in\cX.
\end{equation}
Equivalently,
\begin{equation*}
K(\bmx,\bmx')=\int_\cT \kappa\big((\bmx,t), (\bmx',t)\big)\, {\rm d}t.
\end{equation*}
The kernel $K$ is positive semidefinite. 
Indeed, for any $\bmx_1,\dots, \bmx_M\in\cX$ and any $c_1,\dots, c_M\in\bbR$,
\begin{equation*}
\sum_{m=1}^M\sum_{m'=1}^M c_m c_{m'}^* K(\bmx_m, \bmx_{m'})=\left\|\sum_{m=1}^M c_m \Phi_{\bmx_m}\right\|_{\cG}^2\ge 0.
\end{equation*}
Moreover, $K:\cX\times\cX\to\bbR$ is well-defined, 
Indeed, for each $\bmx\in\cX$, $\Phi_\bmx(t)=\rho_\bmx(t)$ is a pure-state density operator and hence is Hermitian for every $t\in\cT$. 
Also, we have $\|\Phi_\bmx(t)\|_{HS}^2=\operatorname{tr}(\rho_\bmx(t)^2)=\operatorname{tr}(\rho_\bmx(t))=1$ for all $t\in \cT$.
Since \(\mathcal T\) is compact, it has finite measure, and hence
\[
\int_{\mathcal T}\|\Phi_\bmx(t)\|_{HS}^2\,{\rm d}t<\infty.
\]
Thus, $\Phi_\bmx\in\cG_{\rm{Herm}}\subset\cG$.

Next, it can be seen that $K$ is real-valued and symmetric.
We note that 
\begin{equation}\label{K is real}
\begin{aligned}
\langle \Phi(\bmx,t), \Phi(\bmx',t)\rangle_{HS}&=\operatorname{tr}\big(\Phi(\bmx,t)^\dagger \Phi(\bmx',t) \big)\\
&=\operatorname{tr}\big(\Phi(\bmx,t) \Phi(\bmx',t)\big)
\end{aligned}
\end{equation}
and 
\begin{equation}\label{trace conjugate}
\begin{aligned}
\overline{\operatorname{tr}\big(\Phi(\bmx,t)\Phi(\bmx',t)\big)}&=\operatorname{tr}\big(\left(\Phi(\bmx,t)\Phi(\bmx',t)\right)^\dagger\big)\\
&=\operatorname{tr}\big(\Phi(\bmx',t)^\dagger \Phi(\bmx,t)^\dagger\big)\\
&=\operatorname{tr}\big(\Phi(\bmx',t)\Phi(\bmx,t)\big)\\
&=\operatorname{tr}\big(\Phi(\bmx,t)\Phi(\bmx',t)\big).
\end{aligned}
\end{equation}
Hence, the right hand side of \eqref{K is real} is real-valued and by \eqref{K is real}, K is symmetric.
In \cref{sec:Functional quantum models and reproducing kernel Hilbert spaces}, we will study some properties of the reproducing kernel Hilbert space (RKHS) generated by $K$.

%---------------------------------------------------------------------------------------%
\begin{example}[Pointwise Pauli-$X$ encoding for functional inputs]\label{ex:Pauli-X_encoding}\label{Pauli-X encoding}
Let $\cX \subset L_2(\cT)$, and consider a single-qubit quantum system with
initial state $|\psi_0\rangle = |0\rangle$. 
For $z\in\bbR$, the data-encoding quantum circuit is given by $U(z) := R_X(z) = e^{-iz\sigma_x/2}$,
where $\sigma_x$ is the Pauli-$X$ operator. 
Then, for each $x \in \cX$ and $t \in\cT$,
\begin{equation}\label{example_quantum_state}
|\psi_x(t)\rangle
=
U(x(t))|\psi_0\rangle
=
\cos\left(\frac{x(t)}{2}\right)|0\rangle
-
i\sin\left(\frac{x(t)}{2}\right)|1\rangle.
\end{equation}
The associated density operator is $\rho_x(t)=|\psi_x(t)\rangle\langle\psi_x(t)|$.
Therefore, the functional quantum kernel is
\begin{equation*}
\begin{aligned}
\kappa\big((x,t),(x',t')\big)
&=
\lvert
\langle\psi_x(t)|\psi_{x'}(t')\rangle
\rvert^2\\
&=
\cos^2\left(
\frac{x(t)-x'(t')}{2}
\right).
\end{aligned}
\end{equation*}
Consequently, the induced functional quantum kernel is
\begin{equation*}
K(x,x')=\int_{\cT}\cos^2\left(\frac{x(t)-x'(t)}{2}\right)\,{\rm d}t .
\end{equation*}
Thus, a pointwise single-qubit encoding naturally yields an integrated similarity
measure for function-valued inputs.
\end{example}

% -----------------------------------------------------------
\section{Functional quantum models and reproducing kernel Hilbert spaces}\label{sec:Functional quantum models and reproducing kernel Hilbert spaces}
% -----------------------------------------------------------
% -----------------------------------------------------------

% -----------------------------------------------------------
\subsection{Functional linear models}\label{sec:Functional linear models}

Following the terminology of \citet{SchuldPetruccione2021}, we use the term linear model to refer to a model that is linear in the quantum feature representation. 
This usage should be distinguished from the classical functional linear regression setting in statistics, where the systematic part of the response is linear in the original functional input $\bmx(t)$.
In the present setting, the original input $x$ is first encoded into the operator-valued feature
\begin{equation*}
\Phi_\bmx(t):=\Phi(\bmx,t)=\rho_\bmx(t),
\qquad t\in\cT,
\end{equation*}
and linearity is imposed after this quantum encoding.
The trainable object is a Hermitian operator-valued measurement function $B_0\in\cG_{\rm Herm}$. 
Pairing the encoded input with this measurement function through the Hilbert--Schmidt inner product gives the model output.

%---------------------------------------------------------------------------------------%
\begin{definition}[Functional linear model]\label{def:functional_linear_model} 
Let $\Phi : \cX \times \cT \to \cF$ be the functional data-encoding feature map defined in \cref{def:functional_data_encoding_feature_map}, and let $B_0\in{\cG}_{\rm{Herm}}$.
Then, 
\begin{equation}\label{functional_linear_model}
\begin{aligned}
f(\bmx)&=\int_{\cT} \langle  \Phi(\bmx,t), B_0(t) \rangle_{HS}\,{\rm d}t\\
&=\langle \Phi_\bmx, B_0\rangle_{\cG}
\end{aligned}
\end{equation}
is functional linear model in the feature element $\Phi_\bmx\in{\cG}_{\rm{Herm}}$.
\end{definition}
%---------------------------------------------------------------------------------------%
Thus, the model is linear in the operator-valued feature $\Phi_\bmx$, although it is generally nonlinear as a function of the original input $\bmx$. 
This is the sense in which we use the term functional linear model: the linearity is with respect to the quantum feature representation, not with respect to the original functional input.

The output $f(\bmx)$ is well defined for every $\bmx\in \cX$. 
Indeed, since $\Phi_\bmx\in\cG_{\rm Herm}\subset\cG$ and $B_0\in\cG_{\rm Herm}\subset\cG$, the Cauchy--Schwarz inequality gives
\begin{equation*}
\int_{\cT}\left|\langle \Phi_\bmx(t),B_0(t)\rangle_{HS}\right|\,{\rm d}t\le\|\Phi_\bmx\|_{\cG}\|B_0\|_{\cG}<\infty .
\end{equation*}
Hence, $f(\bmx)=\int_{\cT}\langle \Phi_\bmx(t),B_0(t)\rangle_{HS}\,{\rm d}t$ is finite.
Moreover, the output is real-valued. 
Since $\Phi_\bmx(t)$ and $B_0(t)$ are Hermitian for a.e. $t\in\cT$, we have $\langle \Phi_\bmx(t),B_0(t)\rangle_{HS}=\operatorname{tr}\{\Phi_\bmx(t)B_0(t)\}\in\bbR$ for a.e. $t\in\cT$. 
Therefore, $f(\bmx)\in\bbR$.

% -----------------------------------------------------------
\subsection{Functional quantum models are functional linear models in feature space} \label{sec:Functional_quantum_models_are_functional_linear_models_in_feature_space}
%---------------------------------------------------------------------------------------%
\begin{definition}[Functional quantum model]\label{def:functional_quantum_model}
Let $\Phi:\cX\times \cT\to \cF$ be the functional data-encoding feature map defined in \cref{def:functional_data_encoding_feature_map}.

Let $\cM\in\cG_{\rm{Herm}}$ be a measurable profile of Hermitian observables. We refer to this observable profile as a measurement function; its operators need not be positive semidefinite.

The functional quantum model associated with $\cM$ is defined by
\begin{equation}\label{functional_quantum_model}
\begin{aligned}
f_{\cM}(\bmx)&:=\int_{\cT} \operatorname{tr}\!\big(\rho_\bmx(t)\cM(t)\big)\,{\rm d}t\\
&=\int_{\cT} \langle \Phi(\bmx,t),\cM(t)\rangle_{HS}\,{\rm d}t\\
&=\langle \Phi_\bmx,\cM\rangle_{\cG}.
\end{aligned}
\end{equation}
For pure-state embeddings with $\rho_\bmx(t)=| \psi_\bmx(t)\rangle \langle \psi_\bmx(t) |$, the above equation simplifies to 
\begin{equation}\label{functional_quantum_model_expectation_version}
f_{\cM}(\bmx)=\int_{\cT} \langle \psi_\bmx(t) | \cM(t) |\psi_\bmx(t)\rangle\,{\rm d}t,
\end{equation}
where $| \psi_\bmx(t)\rangle$ is a unit vector representing a quantum state.
\end{definition}
%---------------------------------------------------------------------------------------%
For each $t\in \cT$, the Hermitian operator $\cM(t)$ plays the role of a measurement operator for the encoded state $\rho_\bmx(t)$. 
Hence, $\operatorname{tr}\!\big(\rho_\bmx(t)\cM(t)\big)$ is the corresponding expectation value.
In the pure-state case, where $\rho_\bmx(t)=|\psi_\bmx(t)\rangle\langle\psi_\bmx(t)|$, this becomes 
\begin{equation*}
\operatorname{tr}(\rho_\bmx(t)\cM(t))=\langle \psi_\bmx(t)\mid \cM(t)\mid \psi_\bmx(t)\rangle.
\end{equation*}
Accordingly, the functional quantum model $f_{\cM}(\bmx)$ is obtained by integrating these pointwise expectations over the index set $\cT$.
Here, the index $t$ refers to the functional argument of the input $\bmx(\cdot)$, and not necessarily to physical time.

%---------------------------------------------------------------------------------------%
\begin{example}[Parameterized measurement function]\label{ex:parameterized_measurement_family}
We use the pointwise Pauli-$X$ encoding in \cref{ex:Pauli-X_encoding} and introduce a $t$-dependent Hermitian measurement operator.
Let $\theta_1,\theta_2,\theta_3:\cT\to\bbR$ be measurable functions.
Define 
\begin{equation*}
\cM(t):=R(\theta_1(t),\theta_2(t),\theta_3(t))^\dagger
\sigma_z
R(\theta_1(t),\theta_2(t),\theta_3(t)),
\end{equation*}
$t\in \cT$, where $\sigma_z$ denotes the Pauli-$Z$ operator and
\begin{equation*}
\begin{aligned}
&R(\theta_1,\theta_2,\theta_3)\\
&=
\begin{pmatrix}
e^{i(-\theta_1/2-\theta_3/2)}\cos(\theta_2/2)
&
-\,e^{i(-\theta_1/2+\theta_3/2)}\sin(\theta_2/2)
\\[6pt]
e^{i(\theta_1/2-\theta_3/2)}\sin(\theta_2/2)
&
e^{i(\theta_1/2+\theta_3/2)}\cos(\theta_2/2)
\end{pmatrix}.
\end{aligned}
\end{equation*}
Then, for each fixed $t\in \cT$, $\operatorname{tr}\bigl(\rho_x(t)\cM(t)\bigr)=\langle \psi_x(t)\mid \cM(t)\mid \psi_x(t)\rangle$, where $| \psi_x(t)\rangle$ is given by \eqref{example_quantum_state}.
A direct calculation gives
\begin{equation*}
\begin{aligned}
&\langle \psi_x(t)\mid \cM(t)\mid \psi_x(t)\rangle\\
&=
\cos(\theta_2(t))\cos(x(t))\\
&\quad-
\sin(\theta_3(t))\sin(\theta_2(t))\sin(x(t)).
\end{aligned}
\end{equation*}
Hence, the associated functional quantum model is given by
\begin{equation}\label{example_functional_quantum_model}
\begin{aligned}
f_\cM(x)
&= \int_\cT \operatorname{tr}\bigl(\rho_x(t)\cM(t)\bigr)\,{\rm d}t \\
&= \int_\cT
\Bigl[
\cos(\theta_2(t))\cos(x(t)) \\
&\qquad\qquad
-\sin(\theta_3(t))\sin(\theta_2(t))\sin(x(t))
\Bigr]\,{\rm d}t .
\end{aligned}
\end{equation}
Thus, under the pointwise Pauli-$X$ encoding, the functional quantum model is obtained
by integrating a $t$-dependent nonlinear transformation of the functional input over the
domain $\cT$.
Moreover, the functional quantum model in \eqref{example_functional_quantum_model} is independent of the parameter function $\theta_1$.
\end{example}
%---------------------------------------------------------------------------------------%

The following proposition immediately follows from \cref{def:functional_linear_model} and \cref{def:functional_quantum_model}.
%---------------------------------------------------------------------------------------%
\begin{proposition}[Functional quantum models are functional linear models in feature space]\label{prop:functional_quantum_models_are_functional_linear_models_in_feature_space} 
Let $f_{\cM}(\bmx):=\int_{\cT} \operatorname{tr}\bigl(\rho_\bmx(t)\cM(t)\bigr)\,{\rm d}t$ be a functional quantum model with functional data-encoding feature map
\begin{equation*}
\Phi:\cX\times \cT\to \cF,\qquad \Phi(\bmx,t)=\rho_\bmx(t),
\end{equation*}
and let $\cM\in\cG_{\rm{Herm}}$ be a Hermitian operator-valued measurement function.
Then $f_{\cM}$ is linear in the encoded feature element $\Phi_\bmx\in{\cG}_{\rm{Herm}}$.
\end{proposition}
%---------------------------------------------------------------------------------------%

The next proposition shows that the functional quantum model induced by $\cM$ admits an equivalent representation in the closed real linear span of the encoded feature elements.
%---------------------------------------------------------------------------------------%
\begin{proposition}[Feature-subspace representation of functional quantum models]\label{prop:Measurement_family_can_be_represented_in_the_functional_data-encoding_feature_subspace}
Let $f_{\cM}(\bmx):=\int_{\cT} \operatorname{tr}(\rho_\bmx(t)\cM(t))\,{\rm d}t=\langle \Phi_\bmx,\cM\rangle_{\cG}$ be a functional quantum model, where $\cM\in \cG_{\rm{Herm}}$.
Define
\begin{equation}\label{cH_Phi}
\cH_\Phi:=\overline{\operatorname{span}_{\bbR}\{\Phi_\bmx:\bmx\in\cX\}}\subset {\cG}_{\rm{Herm}}.
\end{equation}
Then, there exists $\cM_{\rm{eff}}\in \cH_\Phi$ such that $f_{\cM}(\bmx)=f_{\cM_{\rm{eff}}}(\bmx)$ for all $\bmx\in\cX$.
\end{proposition}
%---------------------------------------------------------------------------------------%

%---------------------------------------------------------------------------------------%
\begin{remark}\label{rmk:set inclusion}
The space $\cH_\Phi$ defined in \eqref{cH_Phi}  is a closed real linear subspace of $\cG_{\rm Herm}$.
Indeed, each $\Phi_\bmx$ belongs to $\cG_{\rm Herm}$, and therefore $\operatorname{span}_{\bbR}\{\Phi_\bmx:\bmx\in\cX\}\subset \cG_{\rm Herm}$.
Since $\cG_{\rm Herm}$ is closed in $\cG$, the closure of this real span in $\cG$ remains contained in $\cG_{\rm Herm}$.
Thus $\cH_\Phi\subset\cG_{\rm Herm}$.
\end{remark}
%---------------------------------------------------------------------------------------%

% -----------------------------------------------------------
\subsection{The RKHS of the induced functional quantum kernel and the space of functional quantum models are equivalent}\label{sec:The_RKHS_of_the_induced_functional_quantum_kernel_and_the_space_of_functional_quantum_models_are_equivalent}

The general theory of RKHS is well established in the literature \citep{CaiYuan2012,GuoLiHsing2024,Lian2015,SchuldKilloran2019,SchuldPetruccione2021}.
In our setting, the RKHS associated with the induced functional quantum kernel $K$ is defined as follows.

%---------------------------------------------------------------------------------------%
\begin{definition}[RKHS associated with the induced functional quantum kernel]\label{def:RKHS} 
Let $K:\cX\times\cX\to\bbR$ be the induced functional quantum kernel defined in \eqref{RKHS_kernel}.
Define
\begin{equation}\label{cH_K,0}
\cH_{K,0}:=\operatorname{span}_{\bbR}\{K(\bmx,\cdot):\bmx\in\cX\}.
\end{equation}
For $f(\cdot)=\sum_{i=1}^M \alpha_i K(\bmx_i,\cdot), g(\cdot)=\sum_{j=1}^{M'} \beta_j K(\bmx_j',\cdot)$, with \(\alpha_i,\beta_j\in\bbR\), define
\begin{equation}\label{RKHS_inner_product}
\langle f,g\rangle_{\cH_{K,0}}
:=
\sum_{i=1}^M\sum_{j=1}^{M'} \alpha_i\beta_j K(\bmx_i,\bmx_j'),
\end{equation}
The reproducing kernel Hilbert space associated with $K$, denoted by $\cH_K$,
is defined as the completion of $\cH_{K,0}$ with respect to the inner product.
\end{definition}

The inner product is independent of the finite expansion chosen. Indeed, if $g=\sum_i c_iK(\bmx_i,\cdot)=0$ as a function, then
\[
\left\|\sum_i c_i\Phi_{\bmx_i}\right\|_\cG^2
=\sum_i c_i g(\bmx_i)=0.
\]
Hence, a zero expansion represents the zero feature element, and its pairing with every other expansion is zero. Conversely, zero feature norm implies $g(\bmx)=0$ for every $\bmx$ by Cauchy--Schwarz. Thus, \eqref{RKHS_inner_product} is a well-defined positive-definite inner product on the space of functions $\cH_{K,0}$.

%---------------------------------------------------------------------------------------%
\begin{remark}\label{rmk:infinite_series_inner_product}
Although $\cH_{K,0}$ is defined through finite linear combinations, the RKHS $\cH_K$ is its completion. 
Therefore, elements of $\cH_K$ can be viewed as limits of finite kernel expansions. 
In this sense, one may write $f(\cdot)=\sum_{i=1}^{\infty}\alpha_i K(\bmx_i,\cdot)$, whenever the series converges in $\cH_K$.
\end{remark}
%---------------------------------------------------------------------------------------%

By the definition of the inner product in \eqref{RKHS_inner_product}, we get that 
\begin{equation}\label{RKHS_inner_product_property}
\langle K(\bmx, \cdot), K(\bmx', \cdot)\rangle_{\cH_K}=K(\bmx,\bmx'), \qquad  \bmx,\bmx' \in \cX.
\end{equation}
The next property is the reproducing property of the RKHS generated by the induced functional quantum kernel $K$. 
Although this property is sometimes taken as part of the definition of an RKHS, here it follows from the construction in \cref{def:RKHS}. 
The proof is given in the Supplementary Material.
%---------------------------------------------------------------------------------------%
\begin{proposition}[Reproducing property]\label{prop:reproducing_property}
Let $K$ be the induced functional quantum kernel defined in \eqref{RKHS_kernel}, and let $\cH_K$ denote the RKHS associated with $K$.
Then, for every $\bmx\in\cX$ and every $f\in\cH_K$,
\begin{equation}\label{reproducing_property}
f(\bmx)=\langle f,K(\bmx,\cdot)\rangle_{\cH_K}.
\end{equation}
\end{proposition}
%---------------------------------------------------------------------------------------%
The following theorem identifies functional quantum models with the RKHS associated with $K$. Every RKHS function has a unique measurement representative in $\cH_\Phi$, and this correspondence preserves the Hilbert-space norm.
%---------------------------------------------------------------------------------------%
\begin{theorem}[Isometric identification of measurement functions and RKHS functions]\label{thm:RKHS_equivalence2}
Let $\cH_K$ be the RKHS associated with the induced functional quantum kernel $K$, and let $\cH_{\Phi}$ be the space defined in \eqref{cH_Phi}.
Define
\begin{equation}\label{Psi_map}
\Psi:\cH_{\Phi}
\to \cH_K,
\qquad
(\Psi \cM)(\bmx):=\langle \Phi_\bmx,\cM\rangle_{\cG},
\qquad
\bmx\in\cX.
\end{equation}
Then, $\Psi$ is a linear isometry onto $\cH_K$.
In particular, $\Psi$ is bijective.
Equivalently,
\begin{enumerate}
\item [(i)]  for every $f\in\cH_K$, there exists a unique $\cM\in\cH_\Phi$ such that $f(\bmx)=\langle \Phi_\bmx, \cM\rangle_{\cG}$;
\item [(ii)]   for every $\cM\in\cH_\Phi$, there exists a unique $f\in\cH_K$ such that $f(\bmx)=\langle \Phi_\bmx, \cM\rangle_{\cG}$.
\end{enumerate}
\end{theorem}
%---------------------------------------------------------------------------------------%
\cref{thm:RKHS_equivalence2} shows that, after restricting to the feature subspace $\cH_\Phi$, measurement functions and RKHS functions provide equivalent descriptions of the same model outputs. 
In the next section, we use this correspondence to rewrite the optimization over functional quantum models as an equivalent kernel-based optimization problem in $\cH_K$.
%---------------------------------------------------------------------------------------%

% -----------------------------------------------------------
\section{Training functional quantum models} \label{sec:Training functional quantum models}
% -----------------------------------------------------------
In machine learning, the term \textit{training} usually refers to \textit{regularized empirical risk minimization}; see \cite{SchuldPetruccione2021}.

% -----------------------------------------------------------
\subsection{Optimizing functional quantum models is equivalent to optimizing over the RKHS}\label{sec:Optimizing functional quantum models is equivalent to optimizing over the RKHS}

Let $(\bmX,Y)$ denote an input-output pair drawn from an underlying data distribution on $\cX\times\cY$, where $\bmX=(X_1,\ldots,X_p)^\top\in\cX\subset L_2^p(\cT)$ and $Y\in\bbR$.
For a functional quantum model
\begin{equation*}
f_\cM(\bmx)=\langle \Phi_\bmx,\cM\rangle_\cG
=
\int_\cT \langle \Phi_\bmx(t),\cM(t)\rangle_{HS}\,{\rm d}t,
\end{equation*}
define the \textit{expected loss (expected risk)} of $f_\cM$ under a loss function $\ell:\cY\times\bbR\to[0,\infty)$ by
\begin{equation}\label{expected risk}
\cR_\ell(f_\cM):=\bbE\bigl[\ell(Y,f_\cM(\bmX))\bigr],
\end{equation}
and the \textit{empirical risk} by
\begin{equation}\label{empirical risk}
\hat \cR_\ell(f_\cM):=\frac1M\sum_{m=1}^M \ell(y_m,f_{\cM}(\bmx_m)),
\end{equation}
where $\{(\bmx_m,y_m)\}_{m=1}^M$ are training samples of $\cX\times\cY$.

Now, we are interested in the following minimization problem:
\begin{equation}\label{minimization problem measurement}
\begin{aligned}
\cM_{\rm{opt}}&:=\argmin_{\cM\in{\cG}_{\rm{Herm}}}\left[\hat{\cR}_\ell(f_\cM)+\lambda \|\cM \|_\cG^2 \right]\\
&=\argmin_{\cM \in \cG_{\rm Herm}}
\Biggl[\frac{1}{M} \sum_{m=1}^M
\left(y_m-\langle \Phi_{\bmx_m},\cM\rangle_{\cG}\right)^2\\
&\qquad+\lambda\|\cM\|_{\cG}^2\Biggr],
\end{aligned}
\end{equation}
where $\lambda>0$ is a tuning parameter. 
Here, we used the squared loss function.
To solve the problem \eqref{minimization problem measurement}, we introduce the following representer theorem as a proposition. 
The following proposition guarantees that the optimization problem is well defined and the solution is in a finite-dimensional subspace.

%---------------------------------------------------------------------------------------%
\begin{proposition}[Representer theorem]\label{prop:representer theorem}

The optimization problem \eqref{minimization problem measurement} has a unique minimizer, and it belongs to $\operatorname{span}_{\bbR}\{\Phi_{\bmx_1},\dots,\Phi_{\bmx_M}\}\subset\cG_{\rm{Herm}}$.

Equivalently, the minimizer can be expressed as 
\begin{equation}\label{estimator1}
\begin{aligned}
\cM_{\rm{opt}}(t)=\sum_{m=1}^M \alpha_m \Phi_{\bmx_m}(t), \qquad t\in\cT
\end{aligned}
\end{equation}
for some $\alpha_m \in \bbR$.
\end{proposition}
%---------------------------------------------------------------------------------------%
For \(\lambda>0\), the regularized objective in \eqref{minimization problem measurement}  is strictly convex on the real Hilbert space $\cG_{\rm Herm}$. 
Hence, \cref{prop:representer theorem}  shows that this unique minimizer lies in the finite-dimensional span of the training feature elements.

Note that $\Phi_{\bmx_m}=\Phi(\bmx_m,\cdot)\in\cG_{\rm Herm}\subset\cG$ for $m=1,\ldots,M$.
For $\cM\in\cG_{\rm Herm}$, the rank-one operator generated by $\Phi_{\bmx_m}$ is understood as
\begin{equation}
(\Phi_{\bmx_m}\otimes\Phi_{\bmx_m})\cM
=
\langle \Phi_{\bmx_m},\cM\rangle_{\cG}\Phi_{\bmx_m}.
\end{equation}
This operator maps $\cG_{\rm Herm}$ into itself, since the inner product is real-valued on $\cG_{\rm Herm}$ and $\Phi_{\bmx_m}\in\cG_{\rm Herm}$.
Given the training sample $\{(\bmx_m,y_m)\}_{m=1}^M$, define
\begin{equation}\label{operators}
\hat\Sigma_\Phi:=\frac1M\sum_{m=1}^M\Phi_{\bmx_m}\otimes\Phi_{\bmx_m},\qquad\hat g:=\frac1M\sum_{m=1}^M y_m\Phi_{\bmx_m},
\end{equation}
and let $I_{\cG_{\rm Herm}}:\cG_{\rm Herm}\to\cG_{\rm Herm}$ denote the identity operator.
Here, $\hat\Sigma_\Phi$ is the uncentered empirical covariance operator of the training feature elements. 
The following proposition characterizes the estimator $\cM_{\rm opt}$ in terms of the operators defined above.

%---------------------------------------------------------------------------------------%
\begin{proposition}\label{prop:operator estimator} 
The estimator $\cM_{\rm{opt}}$ of \eqref{minimization problem measurement} is characterized by the normal equation
\begin{equation}\label{estimator2}
\begin{aligned}
(\hat{\Sigma}_{\Phi}+\lambda I_{{\cG}_{\rm{Herm}}} ) \cM_{\rm{opt}}=\hat{g}.
\end{aligned}
\end{equation}
\end{proposition}
%---------------------------------------------------------------------------------------%

Using the representer form in \eqref{estimator1}, the coefficients $\alpha_1,\ldots,\alpha_M$ can be written in matrix form.
Let 
\begin{equation}\label{Gram matrix}
G=(G_{ij})_{1 \le i,j \le M}, \qquad G_{ij}:= \langle \Phi_{\bmx_i}, \Phi_{\bmx_j} \rangle_{\cG}=K(\bmx_i, \bmx_j).
\end{equation}
Since $\Phi_{\bmx_1},\ldots,\Phi_{\bmx_M}\in\cG_{\rm{Herm}}$, each entry $G_{ij}$ is real.
Moreover, for any $\bmc=(c_1,\ldots,c_M)^\top\in\bbR^M$,
\begin{equation*}
\bmc^\top G \bmc=
\left\|\sum_{m=1}^M c_m \Phi_{\bmx_m}\right\|_{\cG}^2
\ge 0,
\end{equation*}
so \(G\) is symmetric positive semidefinite.
We denote  $I_M$ by the $M \times M$ identity matrix and $\bmy=(y_1, \dots, y_M)^{\top}$.
Solving the finite-dimensional normal equation gives
\begin{equation}\label{alpha_vector}
(\alpha_1, \dots, \alpha_M)^{\top}=(G+M\lambda I_M)^{-1}\bmy.
\end{equation}
By \cref{prop:representer theorem}, the minimizer lies in $\operatorname{span}_{\bbR}\{\Phi_{\bmx_1},\ldots,\Phi_{\bmx_M}\}\subset \cH_\Phi$.
Hence, the optimization in \eqref{minimization problem measurement}, although formulated over $\cG_{\rm Herm}$, can be restricted to $\cH_\Phi$ without loss of generality. 
By \cref{thm:RKHS_equivalence2}, $\cH_\Phi$ is isometrically equivalent to $\cH_K$ through the map $\Psi$. 
The uniqueness of \(\mathcal M_{\rm opt}\) implies the uniqueness of the corresponding RKHS solution.
Therefore, \eqref{minimization problem measurement} is equivalent to the regularized empirical risk minimization problem over the RKHS,
\begin{equation}\label{minimization problem RKHS}
f_{\rm{opt}}:=\argmin_{f\in\cH_K}\left[\hat{\cR}_\ell(f)+\lambda \|f\|_{\cH_K}^2 \right].
\end{equation}

% -----------------------------------------------------------
\subsection{Kernel representation of the optimal functional quantum model}\label{sec:The optimal RKHS solution admits a kernel expansion}

\cref{thm:RKHS_equivalence2} allows us to pass from the operator-valued measurement description to the RKHS description without changing the model outputs on $\cX$. 
In this representation, the optimal functional quantum model admits a finite kernel expansion.
%---------------------------------------------------------------------------------------%
\begin{proposition}[Kernel representation of the optimal model]\label{prop:Representer form in the RKHS}
Let $f_{\rm opt}$ be the minimizer of the RKHS problem in \eqref{minimization problem RKHS}.
Then,
\begin{equation}\label{f_opt_representation}
f_{\rm{opt}}(\bmx)=\sum_{m=1}^M \alpha_m K(\bmx_m,\bmx),
\qquad \bmx\in\cX
\end{equation}
for some $\alpha_1,\dots,\alpha_M\in\bbR$.
\end{proposition}
%---------------------------------------------------------------------------------------%

% -----------------------------------------------------------
\section{Minimax prediction risk for functional quantum models}\label{sec:prediction risk}
% -----------------------------------------------------------
% -----------------------------------------------------------
In the previous section, we formulated the training of functional quantum models as a regularized empirical risk minimization problem and expressed the corresponding estimator in RKHS form. 
We now study the prediction risk of the resulting estimators based on $M$ training samples.

The minimax framework evaluates this risk through the smallest achievable worst-case prediction risk over a prescribed class of functional quantum models.
In this sense, it quantifies the intrinsic statistical difficulty of the model class. 
This viewpoint is standard in nonparametric estimation theory \citep{Tsybakov2009}. 
The functional-input and Hilbert-space aspects of our formulation follow the operator-theoretic framework of functional data analysis \citep{HsingEubank2015}.

In addition, we allow the number of qubits to depend on the sample size in the minimax analysis. 
Specifically, we consider a sequence $n=n_M$, where $M$ denotes the sample size, and $n_M$ may increase with $M$. 
This setting captures the effect of increasing quantum system complexity on statistical estimation.
The precise minimax risk will be defined after introducing the corresponding function classes and covariance operators.
% -----------------------------------------------------------
\subsection{Functional quantum regression framework}\label{sec:Quantum functional regression framework}

We now consider a statistical setting for predicting a real-valued output from functional quantum features.
Let $\bmX$ be an $\cX$-valued random element, where $\cX\subset L_2^p(\cT)$, and let $\Phi(\bmX,t)$ denote the corresponding functional data-encoding quantum feature map. 
We assume that the data are generated according to
\begin{equation}\label{FLM2}
\begin{aligned}
Y&=\alpha_0+\int_{\cT}\langle \Phi(\bmX,t),B_0(t)\rangle_{HS}\,{\rm d}t+\varepsilon\\
&=\alpha_0+\langle \Phi_\bmX,B_0\rangle_{\cG}+\varepsilon,
\end{aligned}
\end{equation}
where $\alpha_0\in\bbR$, $B_0\in\cG_{\rm Herm}$, and $\Phi_\bmX:=\Phi(\bmX,\cdot)$. 
Throughout the minimax analysis, the input distribution
$\bbP_{\bmX}$ and the constant $\tau>0$ are fixed independently
of $M$ and $n$.
Let $Q({\rm d}\varepsilon\mid\bmx)$ denote the conditional
probability measure of the scalar error $\varepsilon$ given
$\bmX=\bmx$; here ${\rm d}\varepsilon$ is measure notation,
not a newly defined random quantity or differential.
Let $\mathcal Q_\tau$ denote the class of such conditional
probability kernels satisfying
\begin{equation*}
\mathcal Q_\tau
:=
\left\{
Q:
\bbE_Q(\varepsilon\mid\bmX)=0,\ 
\bbE_Q(\varepsilon^2\mid\bmX)\le\tau^2
\right\}.
\end{equation*}
where both conditions hold $\bbP_{\bmX}$-almost surely.
The conditional distribution of $\varepsilon$ given $\bmX$
is allowed to be any $Q\in\mathcal Q_\tau$.
We observe i.i.d. samples
$\{(\bmX_m,Y_m)\}_{m=1}^M$
from the resulting joint distribution of $(\bmX,Y)$.
The operator-valued coefficient $B_0$ plays the role of the unknown measurement profile in the encoded feature space. 
For each $t\in\cT$, the Hermitian operator $B_0(t)$ acts on the encoded state $\rho_\bmX(t)$, and the quantity $\langle \Phi(\bmX,t),B_0(t)\rangle_{HS}=\operatorname{tr}(\rho_\bmX(t)B_0(t))$ is the corresponding pointwise expectation value. 
To emphasize this quantum-mechanical interpretation, we write $\cM_0$ in place of $B_0$, and use $\cM$ for a generic candidate measurement function.

Here, $\varepsilon$ represents random variability in the observed output conditional on $\bmX$, and is distinct from finite-shot fluctuations arising from quantum measurements. 
Throughout the statistical analysis, quantum expectation values are treated at the ideal level; finite-shot effects are discussed separately in \cref{sec:shot_error}.

% -----------------------------------------------------------
\subsection{Qubit-dependent function classes and covariance operators}\label{sec:Function classes and covariance operators}

For the minimax analysis, we make explicit the dependence on the number of qubits.
For an $n$-qubit system, the underlying Hilbert space is $\bbH_n=\bbC^{2^n}$.
We denote by $\cF_n:=\mathcal L(\bbH_n)\cong \bbC^{2^n\times 2^n}$, the space of linear operators on $\bbH_n$.
Let
\begin{equation*}
\Phi^{(n)} : \cX \times \cT \to \cF_n,\qquad\Phi_\bmx^{(n)} := \Phi^{(n)}(\bmx,\cdot).
\end{equation*}
We define
\begin{equation*}
\begin{aligned}
\cG_n &:= L_2(\cT; \cF_n),\\
\cG_{\rm{Herm}, n} &:= \{ \cM \in \cG_n : \cM(t)^\dagger = \cM(t)\text{ for a.e. } t \in \cT \},
\end{aligned}
\end{equation*}
and
\begin{equation*}
\cH_{\Phi,n}
:=\overline{\operatorname{span}_{\bbR}\{\Phi_\bmx^{(n)} : \bmx \in \cX\}}.
\end{equation*}
The corresponding $n$-dependent functional quantum kernel is
\begin{equation*}
K_n(\bmx,\bmx'):=\langle \Phi_\bmx^{(n)},\Phi_{\bmx'}^{(n)}\rangle_{\cG_n},
\end{equation*}
and its RKHS is denoted by $\cH_{K,n}$. 
We write $K_{\bmx,n}:=K_n(\bmx,\cdot)\in\cH_{K,n}$.

We now introduce the radius-$R$ function class.

For a fixed $R>0$, define the RKHS ball

\begin{equation}\label{eq:FR_class}
\scrF_n(R):=\{f\in \cH_{K, n} : \|f\|_{\cH_{K,n}}\le R\}.
\end{equation}
To emphasize the dependence on the number of qubits, we write the map in \cref{thm:RKHS_equivalence2} as
\begin{equation*}
\Psi_n : \cH_{\Phi,n} \to \cH_{K,n},
\qquad
(\Psi_n \cM)(\bmx)
:=
\langle \Phi_\bmx^{(n)}, \cM\rangle_{\cG_n}.
\end{equation*}
For each fixed $n$, the map $\Psi_n$ is linear, isometric, and onto.
Since $\cH_{\Phi,n}$ is a closed subspace of $\cG_{{\rm Herm},n}$,
let $P_{\Phi,n}:\cG_{{\rm Herm},n}\to\cH_{\Phi,n}$ be its
orthogonal projection. Define the extension
\begin{equation*}
\begin{aligned}
\tilde\Psi_n &: \cG_{{\rm Herm},n}\to\cH_{K,n},\\
(\tilde\Psi_n\cM)(\bmx)
&:=(\Psi_n(P_{\Phi,n}\cM))(\bmx)\\
&=\langle\Phi_\bmx^{(n)},\cM\rangle_{\cG_n}.
\end{aligned}
\end{equation*}
The last equality holds because $\Phi_\bmx^{(n)}\in\cH_{\Phi,n}$.
The extension is linear and onto, with
\begin{equation*}
\begin{aligned}
\|\tilde\Psi_n\cM\|_{\cH_{K,n}}
&=\|P_{\Phi,n}\cM\|_{\cG_n}\le\|\cM\|_{\cG_n},\\
\ker\tilde\Psi_n&=\cH_{\Phi,n}^{\perp},
\end{aligned}
\end{equation*}
where the orthogonal complement is taken in $\cG_{{\rm Herm},n}$.
The bijective-isometry statement applies to the restriction
$\Psi_n$, not to the full extension in general. Coefficients differing by an element of
$\cH_{\Phi,n}^{\perp}$ yield the same predictor.
We allow coefficients in the full Hermitian function ball
\begin{equation}\label{eq:MR_class}
\scrM_n(R):=\{\cM\in \cG_{{\rm Herm},n} : \|\cM\|_{\cG_n} \le R\}.
\end{equation}
Nevertheless, $\tilde\Psi_n\{\scrM_n(R)\}=\scrF_n(R)$:
projection does not increase the coefficient norm, and each
$f\in\scrF_n(R)$ has the representative $\Psi_n^{-1}f$
in $\scrM_n(R)\cap\cH_{\Phi,n}$. Thus the larger coefficient
class induces exactly the same prediction-function class.
The covariance operators below remain defined on $\cH_{\Phi,n}$
and $\cH_{K,n}$, respectively.

We note that
\begin{equation}\label{trivial expectation boundedness property}
\sup_{n\ge1}\bbE\|\Phi_\bmX^{(n)}\|_{\cG_n}^2<\infty.
\end{equation}
Indeed, in the present operator setting, for every $n\ge 1$, $t\in\cT$, and $\bmx\in\cX$,
\begin{equation*}
\begin{aligned}
\|\Phi_\bmX^{(n)}\|_{\cG_n}^2&=\int_{\cT}\|\Phi^{(n)}(\bmX,t)\|_{HS}^2\,{\rm d}t\\
&=\int_{\cT}\operatorname{tr}\{(\rho_\bmX^{(n)}(t))^2\}\,{\rm d}t\\
&= |\cT|.
\end{aligned}
\end{equation*}
Since \(K_{\bmX,n}=\Psi_n(\Phi_\bmX^{(n)})\) and \(\Psi_n\) is isometric, we also have
\[
\sup_{n\ge1}
\mathbb E\|K_{\bmX,n}\|_{\mathcal H_{K,n}}^2
=
\sup_{n\ge1}
\mathbb E\|\Phi_\bmX^{(n)}\|_{\mathcal G_n}^2
<\infty.
\]
This boundedness ensures that the following mean elements are well defined:
\begin{equation}\label{mean elements}
\begin{aligned}
\mu_{\Phi,n}&:=\bbE[\Phi_\bmX^{(n)}]=\int_{\cX}\Phi_\bmx^{(n)}\,{\rm d}\bbP_\bmX(\bmx),\\
\mu_{K,n}&:=\bbE[K_{\bmX,n}]=\int_{\cX}K_{\bmx,n}\,{\rm d}\bbP_\bmX(\bmx).
\end{aligned}
\end{equation}
Here, the expectations are understood as Hilbert-space-valued expectations, and $\bbP_\bmX$ denotes the distribution of $\bmX$.

Using the rank-one-operator convention, define the covariance operators of the random feature elements by
\begin{equation}\label{covariance operator C_Phi}
\begin{aligned}
C_{\Phi,n} &:= \bbE\big[\,(\Phi_\bmX^{(n)}-\mu_{\Phi,n})\otimes(\Phi_\bmX^{(n)}-\mu_{\Phi,n})\,\big]
\quad \text{on } \cH_{\Phi,n},\\
&=\int_{\cX}(\Phi_\bmx^{(n)}-\mu_{\Phi,n})\otimes(\Phi_\bmx^{(n)}-\mu_{\Phi,n})\,{\rm d}\bbP_\bmX(\bmx),
\end{aligned}
\end{equation}
and
\begin{equation}\label{covariance operator C_K}
\begin{aligned}
C_{K,n} &:= \bbE\big[\,(K_{\bmX,n}-\mu_{K,n})\otimes(K_{\bmX,n}-\mu_{K,n})\,\big]
\quad \text{on } \cH_{K,n}\\
&=\int_{\cX}
(K_{\bmx,n}-\mu_{K,n})\otimes(K_{\bmx,n}-\mu_{K,n})\,{\rm d}\bbP_\bmX(\bmx).
\end{aligned}
\end{equation}
Equivalently, for $\cM\in \cH_{\Phi,n}$ and $f\in \cH_{K,n}$,
\begin{equation}\label{covariance operator C_Phi output}
C_{\Phi,n} \cM=\bbE\Big[\langle \Phi_\bmX^{(n)}-\mu_{\Phi,n}, \cM\rangle_{\cG_n} (\Phi_\bmX^{(n)}-\mu_{\Phi,n})\Big],
\end{equation}
and
\begin{equation}\label{covariance operator C_K output}
C_{K,n} f=\bbE\Big[\langle K_{\bmX,n}-\mu_{K,n}, f\rangle_{\cH_{K,n}} (K_{\bmX,n}-\mu_{K,n})\Big].
\end{equation}

%---------------------------------------------------------------------------------------%
\begin{proposition}[Correspondence of feature covariance operators]\label{prop:Covariance correspondence under Psi}
For each fixed $n$, let $X$ be an $\cX$-valued random element.
Moreover, let $\mu_{\Phi,n}$, $\mu_{K,n}$, $C_{\Phi,n}$, and $C_{K,n}$ be defined as in \eqref{mean elements}--\eqref{covariance operator C_K}. 
Then
\begin{equation}\label{covariance operators relation}
\mu_{K,n}=\Psi_n(\mu_{\Phi,n})\qquad  \text{ and }  \qquad C_{K,n}=\Psi_n C_{\Phi,n} \Psi_n^{-1}.
\end{equation}
\end{proposition}
%---------------------------------------------------------------------------------------%

The next proposition shows some properties of the covariance operator $C_{\Phi,n}$.
%---------------------------------------------------------------------------------------%
\begin{proposition}[Basic properties of the feature covariance operator]\label{prop:Basic properties of the covariance operator C_Phi}
For each $n$, the covariance operator $C_{\Phi,n}:\cH_{\Phi,n}\to \cH_{\Phi,n}$ is a bounded, self-adjoint, positive semidefinite, and trace-class on $\cH_{\Phi,n}$. 
In particular, $C_{\Phi,n}$ is compact.
\end{proposition}
%---------------------------------------------------------------------------------------%
The centered covariance need not be injective. Set
\[
\cN_{\Phi,n}:=\ker C_{\Phi,n},
\qquad
\cH_{\Phi,n}^{+}
:=\cN_{\Phi,n}^{\perp}
=\overline{\operatorname{ran}C_{\Phi,n}}.
\]
Then,
$\cH_{\Phi,n}=\cH_{\Phi,n}^{+}\oplus\cN_{\Phi,n}$.
Let $\mathcal J_n$ index the positive eigenvalues of
$C_{\Phi,n}$; it may be finite, countably infinite,
or empty. By the spectral theorem, there is an
orthonormal basis
$\{\varphi_{j,n}\}_{j\in\mathcal J_n}$ of
$\cH_{\Phi,n}^{+}$ such that
\[
C_{\Phi,n}\varphi_{j,n}
=s_{j,n}\varphi_{j,n},
\qquad s_{j,n}>0.
\]
The eigenvalues are arranged in nonincreasing order,
\begin{equation}\label{ordering of nonnegative eigenvalues}
s_{j,n}\ge s_{j+1,n}>0
\quad(j,j+1\in\mathcal J_n),
\end{equation}
and tend to zero if $\mathcal J_n$ is infinite.
On the full feature space,
\begin{equation}\label{C_Phi spectral representation}
C_{\Phi,n}
=\sum_{j\in\mathcal J_n}
s_{j,n}\,\varphi_{j,n}\otimes\varphi_{j,n},
\end{equation}
with the operator acting as zero on $\cN_{\Phi,n}$.
The relation
$C_{K,n}=\Psi_n C_{\Phi,n}\Psi_n^{-1}$
transfers this decomposition to the RKHS.

%---------------------------------------------------------------------------------------%
\begin{corollary}[Basic properties of the RKHS covariance operator]
\label{cor:Basic properties of the covariance operator C_K}
For each $n$, the covariance operator $C_{K,n}:\cH_{K,n}\to\cH_{K,n}$ is bounded, self-adjoint, positive semidefinite, and trace-class. 
In particular, $C_{K,n}$ is compact.
\end{corollary}
%---------------------------------------------------------------------------------------%
These properties follow from
\cref{prop:Covariance correspondence under Psi}
because $\Psi_n$ is a bijective linear isometry.
Set
\[
\cN_{K,n}:=\ker C_{K,n},
\qquad
\cH_{K,n}^{+}:=\cN_{K,n}^{\perp}.
\]
For $j\in\mathcal J_n$, define
\[
\phi_{j,n}:=\Psi_n\varphi_{j,n}.
\]
Since $\Psi_n$ maps $\cN_{\Phi,n}$ onto
$\cN_{K,n}$, it also maps
$\cH_{\Phi,n}^{+}$ onto $\cH_{K,n}^{+}$. 
Thus, $\cH_{K,n}=\cH_{K,n}^{+}\oplus\cN_{K,n}$, and $\{\phi_{j,n}\}_{j\in\mathcal J_n}$ is an
orthonormal basis of $\cH_{K,n}^{+}$. Moreover,
$C_{K,n}\phi_{j,n}=s_{j,n}\phi_{j,n}$, so
\begin{equation}\label{C_K spectral representation}
C_{K,n}
=\sum_{j\in\mathcal J_n}
s_{j,n}\,\phi_{j,n}\otimes\phi_{j,n},
\end{equation}
with the operator acting as zero on $\cN_{K,n}$.

The null space is nontrivial. Let $I_{2^n}$ be
the identity matrix on the $2^n$-dimensional
Hilbert space and let $\mathbf{1}$ be the
constant-one function on $\cX$. For
$B_n(t)=I_{2^n}/|\cT|$, the unit trace of
$\rho_{\bmx}^{(n)}(t)$ gives
\[
\Psi_n(P_{\Phi,n}B_n)(\bmx)
=\langle\Phi_{\bmx}^{(n)},B_n\rangle_{\cG_n}
=1.
\]
Thus, $\mathbf{1}\in\cH_{K,n}$. Since
\[
\langle K_{\bmX,n}-\mu_{K,n},
\mathbf{1}\rangle_{\cH_{K,n}}
=\mathbf{1}(\bmX)
-\bbE\{\mathbf{1}(\bmX)\}=0,
\]
we have $C_{K,n}\mathbf{1}=0$, and therefore
$\mathbf{1}\in\cN_{K,n}$.
Moreover, the projection
equivalence and the isometry of $\Psi_n$ allow the minimax
prediction analysis to be carried out equivalently in
$\cH_{K,n}$.

% -----------------------------------------------------------
\subsection{Prediction risk and centered estimator representation}\label{sec:Prediction risk}

We assume that the data are generated according to the $n$-qubit
functional quantum regression equation
\begin{equation}\label{prediction risk model}
\begin{aligned}
Y&= \alpha_0+ \langle \Phi_\bmX^{(n)}, \cM_{0,n}\rangle_{\cG_n}+ \varepsilon, \\
&\qquad\bbE(\varepsilon\mid \bmX)=0,\qquad
\operatorname{Var}(\varepsilon\mid \bmX)\le \tau^2,
\end{aligned}
\end{equation}
where $\alpha_0\in\bbR$, $\tau>0$, and the measurement profile
may be any element $\cM_{0,n}\in\cG_{{\rm Herm},n}$.
The regression function depends on this profile only through its
orthogonal projection onto $\cH_{\Phi,n}$.
Indeed, for any $\cM\in\cG_{{\rm Herm},n}$,
\[
\langle \Phi_{\bmx}^{(n)},\cM\rangle_{\cG_n}
=
\langle \Phi_{\bmx}^{(n)},P_{\Phi,n}\cM\rangle_{\cG_n},
\qquad \bmx\in\cX.
\]
We retain $\cM_{0,n}$ as the full profile and denote its effective
representative by
\[
\cM_{0,n}^{\rm eff}:=P_{\Phi,n}\cM_{0,n}\in\cH_{\Phi,n}.
\]
The orthogonal component
$(I-P_{\Phi,n})\cM_{0,n}$ does not affect the
regression function. Our results concern prediction
rather than recovery of that component.
The intercept is kept because the encoded feature $\Phi_\bmX^{(n)}$ is generally not centered. 
In our encoding, $\Phi_\bmX^{(n)}(t)=\rho_\bmX^{(n)}(t)$, where $\rho_\bmX^{(n)}(t)$ is a density operator with unit trace.
Hence, $\bbE[\Phi_\bmX^{(n)}(t)]$ is generally nonzero.
For prediction-risk analysis, we work with the centered variables
\begin{equation}\label{centered random variables}
\begin{aligned}
Y_c
&:= Y-\bbE(Y), \\
\Phi_{\bmX,c}^{(n)}
&:= \Phi_\bmX^{(n)}-\mu_{\Phi,n}, \\
\mu_{\Phi,n}
&:= \bbE\bigl[\Phi_\bmX^{(n)}\bigr].
\end{aligned}
\end{equation}
Then, since bounded linear functionals commute with Hilbert-space-valued expectations, $\bbE\langle\Phi_\bmX^{(n)},\cM_{0,n}\rangle_{\cG_n}=\langle\bbE[\Phi_\bmX^{(n)}],\cM_{0,n}\rangle_{\cG_n}$.
Hence, \eqref{prediction risk model} is equivalently written as
\begin{equation}\label{centered regression form}
Y_c=\langle \Phi_{\bmX,c}^{(n)},\cM_{0,n}\rangle_{\cG_n}+\varepsilon,\qquad\bbE(\varepsilon\mid \bmX)=0.
\end{equation}

We now pass from the population equation to the finite-sample training problem.
Let $\{(\bmX_m,Y_m)\}_{m=1}^M$ be i.i.d. copies of $(\bmX,Y)$. 
We denote the resulting estimators by $\hat{\cM}_{\lambda,n}$ and $\hat{\alpha}_{0,\lambda,n}$, indicating their dependence on the training sample, the tuning parameter $\lambda$, and the number of qubits $n$.
For $\alpha\in\bbR$ and $\cM\in\cG_{{\rm Herm},n}$, define the regularized empirical objective with an intercept by
\begin{equation}\label{standard loss function}
\begin{aligned}
\cL_{\lambda,n}(\alpha,\cM)&:=\frac{1}{M}\sum_{m=1}^M\left(Y_m-\alpha-\langle\Phi_{\bmX_m}^{(n)},\cM\rangle_{\cG_n}\right)^2\\
&\qquad +\lambda\|\cM\|_{\cG_n}^2 .
\end{aligned}
\end{equation}
The corresponding estimators are
\begin{equation}\label{standard optimization problem}
(\hat{\alpha}_{0,\lambda,n},\hat{\cM}_{\lambda,n}):=\argmin_{\alpha\in\bbR,\,\cM\in\cG_{{\rm Herm},n}}\cL_{\lambda,n}(\alpha,\cM).
\end{equation}
It is useful to rewrite this training problem in empirically centered form. 
Let
\begin{equation}
\bar Y:=\frac{1}{M}\sum_{m=1}^M Y_m,\qquad\bar\Phi_\bmX^{(n)}:=\frac{1}{M}\sum_{m=1}^M\Phi_{\bmX_m}^{(n)}.
\end{equation}
We define the centered regularized empirical objective by
\begin{equation}\label{centered loss function}
\begin{aligned}
\cL_{\lambda,n}^{c}(\cM)&:=\frac{1}{M}\sum_{m=1}^M\left[(Y_m-\bar Y)-\langle\Phi_{\bmX_m}^{(n)}-\bar\Phi_\bmX^{(n)},\cM\rangle_{\cG_n}\right]^2\\
&\qquad +\lambda\|\cM\|_{\cG_n}^2 .
\end{aligned}
\end{equation}
The following proposition shows that fitting the intercept in the original variables is equivalent to fitting the Hermitian operator-valued coefficient after empirical centering.

%---------------------------------------------------------------------------------------%
\begin{proposition}[Centered form of the intercept-adjusted estimator]\label{prop:centering equivalence}
The estimator $\hat{\cM}_{\lambda,n}$ defined by \eqref{standard optimization problem} is the unique
minimizer of the centered regularized empirical objective:
\begin{equation}\label{centering equivalence estimator}
\hat{\cM}_{\lambda,n}=\argmin_{\cM\in\cG_{{\rm Herm},n}}\cL_{\lambda,n}^{c}(\cM).
\end{equation}
Moreover, the corresponding intercept is
\begin{equation}\label{alpha_0 hat}
\hat{\alpha}_{0,\lambda,n}=\bar Y-\langle\bar\Phi_\bmX^{(n)},\hat{\cM}_{\lambda,n}\rangle_{\cG_n}.
\end{equation}
\end{proposition}
%---------------------------------------------------------------------------------------%

The next proposition gives the finite-dimensional form of this centered estimator. 
It shows that, although the optimization is posed over the Hilbert space $\cG_{{\rm Herm},n}$, the solution is supported on the finite-dimensional subspace generated by the centered training features.

%---------------------------------------------------------------------------------------%
\begin{proposition}[Representer form of the centered estimator]\label{prop:representer theorem for the centered problem} 
The minimizer $\hat{\cM}_{\lambda,n}$ of the centered objective $\cL_{\lambda,n}^{c}$ belongs to
\begin{equation*}
\operatorname{span}_{\bbR}\{\Phi_{\bmX_1}^{(n)}-\bar\Phi_\bmX^{(n)},\ldots,\Phi_{\bmX_M}^{(n)}-\bar\Phi_\bmX^{(n)}\}\subset \cG_{{\rm Herm},n},
\end{equation*}
and can be expressed as
\begin{equation}\label{centered_estimator1}
\begin{aligned}
\hat{\cM}_{\lambda,n}(t)=\sum_{m=1}^M c_{m,n}\bigl(\Phi_{\bmX_m}^{(n)}(t)-\bar{\Phi}_\bmX^{(n)}(t)\bigr), \qquad t\in\cT
\end{aligned}
\end{equation}
for some $c_{m,n} \in \bbR$.
\end{proposition}
%---------------------------------------------------------------------------------------%

For the RKHS-based analysis, it is not necessary to work on the whole space $\cG_{{\rm Herm},n}$. 
We use projected representatives in the feature subspace
$\cH_{\Phi,n}\subset\cG_{{\rm Herm},n}$, which is mapped
isometrically onto the RKHS $\cH_{K,n}$ by $\Psi_n$, without
restricting the full true profile. 
The same argument applies after empirical centering, since $\bar\Phi_\bmX^{(n)}\in\cH_{\Phi,n}$ implies
\begin{equation*}
\Phi_{\bmX_m}^{(n)}-\bar\Phi_\bmX^{(n)}\in\cH_{\Phi,n},\qquad m=1,\ldots,M.
\end{equation*}
Moreover, \cref{prop:representer theorem for the centered problem}  shows that the centered estimator $\hat{\cM}_{\lambda,n}$ itself belongs to $\cH_{\Phi,n}$. 
Hence, the estimator and the induced predictors can be analyzed on
$\cH_{\Phi,n}$, and therefore in $\cH_{K,n}$, even when the true
profile lies in $\cG_{{\rm Herm},n}$.

The empirical covariance operators and centered noise-feature terms are defined as follows:
\begin{align}
\hat{C}_{\Phi,n}
&:= \frac{1}{M}\sum_{m=1}^M
\bigl(\Phi_{\bmX_m}^{(n)}-\bar{\Phi}_\bmX^{(n)}\bigr)\otimes
\bigl(\Phi_{\bmX_m}^{(n)}-\bar{\Phi}_\bmX^{(n)}\bigr), 
\label{empirical-C-Phi}\\
\hat{C}_{K,n}
&:= \frac{1}{M}\sum_{m=1}^M
\bigl(K_{\bmX_m,n}-\bar{K}_n\bigr)\otimes
\bigl(K_{\bmX_m,n}-\bar{K}_n\bigr),
\label{empirical-C-K}\\
\hat{g}_{\Phi,n}
&:= \frac{1}{M}\sum_{m=1}^M
(\varepsilon_m-\bar{\varepsilon})
\bigl(\Phi_{\bmX_m}^{(n)}-\bar{\Phi}_\bmX^{(n)}\bigr),
\label{centered-noise-Phi}\\
\hat{g}_{K,n}
&:= \frac{1}{M}\sum_{m=1}^M
\bigl(K_{\bmX_m,n}-\bar{K}_n\bigr)
(\varepsilon_m-\bar{\varepsilon}),
\label{centered-noise-K}
\end{align}
where
\begin{equation*}
\begin{aligned}
\bar{K}_n&:= \frac{1}{M}\sum_{m=1}^M K_{\bmX_m,n},\\
\bar{\varepsilon}&:= \frac{1}{M}\sum_{m=1}^M \varepsilon_m.
\end{aligned}
\end{equation*}
Here, $\hat C_{\Phi,n}$ is an operator on $\cH_{\Phi,n}$;
when the full coefficient occurs in its argument, its projection
$P_{\Phi,n}\cM_{0,n}$ is used.
The next proposition characterizes the centered estimator $\hat{\cM}_{\lambda,n}\in\cH_{\Phi,n}$ defined in \eqref{centering equivalence estimator},
together with its RKHS representation $\hat f_{\lambda,n}:=\Psi_n(\hat{\cM}_{\lambda,n})\in\cH_{K,n}$.
We denote by $I_{\cH_{\Phi,n}}$ and $I_{\cH_{K,n}}$ the identity operators on $\cH_{\Phi,n}$ and $\cH_{K,n}$, respectively.

%---------------------------------------------------------------------------------------%
\begin{proposition}[Operator form of the centered estimator and its RKHS representation]\label{prop:Optimal solutions on cH_Phi and cH_K}

For each fixed $n$, the centered estimator $\hat{\cM}_{\lambda,n}\in\cH_{\Phi,n}$ defined by \eqref{centering equivalence estimator} admits the representation
\begin{equation}\label{hat_cM_lambda}
\begin{aligned}
\hat{\cM}_{\lambda,n}
&=(\hat{C}_{\Phi,n}+\lambda I_{{\cH}_{\Phi,n}})^{-1}\\
&\quad\times(\hat{C}_{\Phi,n}P_{\Phi,n}\cM_{0,n}
+\hat{g}_{\Phi,n}).
\end{aligned}
\end{equation}
Moreover, 
\begin{equation}\label{empirical operators transformation}
\hat g_{K,n}=\Psi_n(\hat g_{\Phi,n}),
\qquad
\hat C_{K,n}=\Psi_n\,\hat C_{\Phi,n}\,\Psi_n^{-1}.
\end{equation}
Let $f_{0,n}=\tilde\Psi_n(\cM_{0,n})=\Psi_n(P_{\Phi,n}\cM_{0,n})$.
Then, the RKHS representation $\hat{f}_{\lambda,n}=\Psi_n(\hat{\cM}_{\lambda,n})$ satisfies
\begin{equation}\label{hat_f_lambda}
\hat f_{\lambda,n}=(\hat C_{K,n}+\lambda I_{{\cH}_{K,n}})^{-1}(\hat C_{K,n} f_{0,n}+\hat g_{K,n}).
\end{equation}
\end{proposition}
%---------------------------------------------------------------------------------------%
We now introduce the prediction risk that will be used in the minimax analysis.
Following the standard prediction risk formulation in functional linear regression \citep{CaiYuan2012,Lian2015}, we define the risk in a centered
form adapted to the functional quantum feature representation.
%---------------------------------------------------------------------------------------%
\begin{definition}[Prediction risk]\label{def:prediction risk}
For each fixed $n$, let $\cM_{0,n}\in\cG_{{\rm Herm},n}$ denote the true Hermitian operator-valued coefficient in \eqref{prediction risk model}, and let $f_{0,n} := \tilde\Psi_n(\cM_{0,n}) \in \cH_{K,n}$ be the corresponding regression component.
We denote by $\bmX^*$ an independent copy of $\bmX$, independent of the training sample $\{(\bmX_m,Y_m)\}_{m=1}^M$.
For $\cM\in\cG_{{\rm Herm},n}$, define the $n$-dependent prediction risk of $\cM$ by
\begin{equation}\label{prediction_risk1}
\cE_n(\cM):=\bbE\biggl[\bigl\langle \Phi_{\bmX^*}^{(n)}-\mu_{\Phi,n},\cM-\cM_{0,n}\bigr\rangle_{\cG_n}^2\biggr].
\end{equation}
Equivalently, if $f_n := \tilde\Psi_n(\cM)$, then
\begin{equation}\label{prediction_risk2}
\begin{aligned}
\cE_n(\cM)
&=\bbE\Bigl[\Bigl\{
\bigl(f_n(\bmX^*)-\bbE f_n(\bmX^*)\bigr)\\
&\qquad-\bigl(f_{0,n}(\bmX^*)-\bbE f_{0,n}(\bmX^*)\bigr)
\Bigr\}^{2}\Bigr].
\end{aligned}
\end{equation}
All expectations in this definition are taken with respect to $\bmX^*$.
\end{definition}

Equivalently, the loss is a variance over the independent test input:
\begin{equation}\label{eq:centered-risk-as-variance}
\cE_n(\cM)=\operatorname{Var}_{\bmX^*}
\!\left(\langle\Phi_{\bmX^*}^{(n)},\cM-\cM_{0,n}\rangle_{\cG_n}\right).
\end{equation}
For a fitted coefficient, the variance is conditional on the training sample. This loss does not penalize a constant prediction offset. The full excess prediction error of the fitted intercept is decomposed in \eqref{eq:full-risk-centered-decomposition} of the Supplementary Material.

%---------------------------------------------------------------------------------------%
% -----------------------------------------------------------
\subsection{Encoded covariance spectra and spectral assumptions}\label{sec:Minimax rate}

We construct a family of input distributions indexed by
$\varrho\in\{0,0.3,0.75\}$. Fix $r>1/2$ and define
disjoint intervals $\mathcal{I}_k\subset[0,1/2]$, $k\ge1$, whose
lengths are
\begin{equation}\label{eq:verified_interval_lengths}
\ell_k=\frac{k^{-2r}}{2\sum_{j\ge1}j^{-2r}}.
\end{equation}

We place these intervals consecutively by setting
\begin{equation}\label{eq:canonical-interval-placement}
\begin{gathered}
b_0=0,\qquad b_k=\sum_{h=1}^{k}\ell_h,\\
\mathcal I_k=(b_{k-1},b_k],\qquad k\ge1.
\end{gathered}
\end{equation}
Since $\sum_{k\ge1}\ell_k=1/2$, their union is
$(0,1/2)$.
The input process is set to zero on the complement
in $[0,1]$.
The numerical experiments retain the first 256
intervals with these endpoints and set the input
to zero on the remaining region.

Independently across observations $i$ and intervals
$k$, draw $\mathbf W_{ik}=(W_{ik1},\ldots,W_{ik4})^\top
\in\{-1,1\}^{4}$. Conditional on the chosen
$\varrho$, start with
$\bbP_\varrho(W_{ik1}=1)
=\bbP_\varrho(W_{ik1}=-1)=1/2$ and use the
stationary Markov transitions
\begin{equation}\label{eq:verified_markov_transition}
\begin{aligned}
\bbP_\varrho(W_{ik,j+1}=s'\mid W_{ikj}=s)
&=\frac{1+\varrho ss'}{2},\\
s,s'&\in\{-1,1\},\qquad j=1,2,3.
\end{aligned}
\end{equation}
Thus, $\bbE_\varrho W_{ikj}=0$ and
$\operatorname{Cov}_\varrho(W_{ikj},W_{ik\ell})
=\varrho^{|j-\ell|}$. Set $\delta_k=1/2$ for odd
$k$ and $\delta_k=1$ for even $k$. For
$j=1,\ldots,4$, define
\begin{equation}\label{eq:verified_step_input}
X_{ij}(t)=
\begin{cases}
\delta_k W_{ikj},&t\in \mathcal{I}_k,\\
0,&t\notin\bigcup_{k\ge1}\mathcal{I}_k.
\end{cases}
\end{equation}
\Cref{prop:verified_step_input} proves (A1)--(A2)
for every $\varrho\in[0,0.75]$ when the encoding
parameters are $\gamma=\zeta=1$. This fixed-strength
population calculation is separate from the
phase-scaled spectral figures in
\cref{sec:Simulation studies}, which use the
qubit-dependent encoding strengths.

Let the possible active qubit counts be
\[
\mathcal N_{\mathrm{blk}}
=\{1,2\}\cup\{4m:m\in\mathbb N\}.
\]
For each integer $n\ge1$, define
\[
\begin{aligned}
n_{\rm act}&=\max\{d\in\mathcal N_{\mathrm{blk}}:d\le n\},\\
q&=\min(n_{\rm act},4),\qquad m=n_{\rm act}/q.
\end{aligned}
\]
Thus, $n_{\rm act}=qm$ qubits are used for encoding;
the remaining $n-n_{\rm act}$ qubits stay in $|0\rangle$
under identity gates. We set $I_2^{\otimes0}=1$.
Tensoring the resulting density operator with the
fixed pure state of the remaining qubits preserves
Hilbert--Schmidt inner products and positive covariance
eigenvalues. Hence, the population results below hold
for every integer $n\ge1$.
We use the preprocessing matrices
\begin{equation}
\label{eq:block_preprocessing}
\begin{gathered}
\bmA_1=\frac12\begin{pmatrix}1&1&1&1\end{pmatrix},\\
\bmA_2=\frac12
\begin{pmatrix}1&1&1&1\\1&-1&1&-1\end{pmatrix},
\qquad \bmA_4=I_4.
\end{gathered}
\end{equation}
Write
\[
\mathbf z_{\bmx}(t):=\bmA_q\bmx(t)
=
\bigl(z_{\bmx,1}(t),\ldots,z_{\bmx,q}(t)\bigr)^\top,
\]
where $z_{\bmx,j}(t)$ denotes the $j$th component of the
preprocessed input.
For $n=1,2,3$, this is a noninjective projection of the
four-dimensional input, although every input coordinate
participates. For $n\ge4$, no linear compression is applied.
Thus, comparisons involving $n=1,2,3$ also reflect a change
in the input representation.

Both encodings use $m$ identical $q$-qubit blocks
and identity gates on the remaining qubits.
We use $\mathsf{e}\in\{1,2\}$ to index E1 and E2,
distinguishing it from the exponential base $e$. 
Let
$U_n^{(\mathsf{e})}:\bbR^4\to\cU(2^n)$ denote the encoding map,
where $\cU(2^n)$ is the set of unitary operators on
$(\bbC^2)^{\otimes n}$, and define
\[
|\psi_{\bmx,\mathsf{e}}^{(n)}(t)\rangle
=U_n^{(\mathsf{e})}(\bmx(t))|0\rangle^{\otimes n}.
\]
The associated density-operator feature is
\begin{equation*}
\Phi_{\bmx,\mathsf{e}}^{(n)}(t)
=|\psi_{\bmx,\mathsf{e}}^{(n)}(t)\rangle
\langle\psi_{\bmx,\mathsf{e}}^{(n)}(t)|.
\end{equation*}
We write $K_{\mathsf{e},n}$ for its functional kernel and
$C_{\Phi,n}^{(\mathsf{e})}$ for its centered covariance operator.
The numerical parameters are $\gamma=\zeta=1$;
the limits below hold for fixed $\gamma>0$ and $\zeta\ge0$.

Let $\mathbf z=(z_1,\ldots,z_q)^{\mathsf T}\in\mathbb R^q$.

{\bf E1: Separable block encoding.}\quad
Let $R_Y(a)=\exp(-ia\sigma_y/2)$ and define
\begin{equation}
\label{unitary evolutions2}
\begin{aligned}
u_{q,m}^{(1)}(\mathbf z)
&=\bigotimes_{j=1}^{q}R_Y
  \left(\frac{\gamma z_j}{\sqrt m}\right),\\
U_n^{(1)}(\mathbf v)
&=\left[u_{q,m}^{(1)}(\bmA_q\mathbf v)\right]^{\otimes m}
\otimes I_2^{\otimes(n-n_{\rm act})}.
\end{aligned}
\end{equation}
The resulting state is separable across all $n$ qubits.
Its functional kernel has the closed form
\begin{equation}
\label{E1 kernel}
\begin{aligned}
&K_{1,n}(\bmx,\bmx')\\
&\quad=\int_0^1
\left[
\prod_{j=1}^{q}
\cos^2\left\{
\frac{\gamma(z_{\bmx,j}(t)-z_{\bmx',j}(t))}
     {2\sqrt m}
\right\}
\right]^m\,{\rm d}t.
\end{aligned}
\end{equation}
The power $m$ is taken pointwise before integration.
%---------------------------------------------------------------------------------------%
\begin{lemma}[Large-$n$ limit of E1]
\label{lemma:E1_large_n}
For the encoding in \eqref{unitary evolutions2}
and every $\bmx,\bmx'\in L_2^4([0,1])$,
\begin{equation}
\label{E1_kernel_limit}
\begin{aligned}
\lim_{n\to\infty}K_{1,n}(\bmx,\bmx')
&=K_{1,\infty}(\bmx,\bmx'),\\
K_{1,\infty}(\bmx,\bmx')
&=\int_0^1
\exp\left\{-\frac{\gamma^2}{4}
\|\bmx(t)-\bmx'(t)\|^2\right\}
\,{\rm d}t.
\end{aligned}
\end{equation}
\end{lemma}
%---------------------------------------------------------------------------------------%
All four input components enter the limiting kernel.
In particular, $K_{1,\infty}(\bmx,\bmx')<1$
whenever $\bmx\ne\bmx'$ as elements of $L_2^4([0,1])$.
This statement does not assert injectivity of the
finite-$n$ periodic encoding.

{\bf E2: IQP-style block encoding.}\quad
Let $\sigma_z^{(j)}$ act on the $j$-th qubit of a
$q$-qubit block. Define the diagonal unitary
\begin{equation}
\label{IQP encoding}
\begin{aligned}
D_{q,m}(\mathbf z)
=\exp\Bigg[\frac{i}{2\sqrt m}\Bigg\{
&\gamma\sum_{j=1}^{q}z_j\sigma_z^{(j)}\\
&+\zeta\sum_{1\le j<k\le q}
z_jz_k\sigma_z^{(j)}\sigma_z^{(k)}
\Bigg\}\Bigg].
\end{aligned}
\end{equation}
With $H$ denoting the Hadamard gate, set
\begin{equation}
\label{IQP encoding2}
\begin{aligned}
u_{q,m}^{(2)}(\mathbf z)&=D_{q,m}(\mathbf z)H^{\otimes q},\\
U_n^{(2)}(\mathbf v)
&=\left[u_{q,m}^{(2)}(\bmA_q\mathbf v)\right]^{\otimes m}
\otimes I_2^{\otimes(n-n_{\rm act})}.
\end{aligned}
\end{equation}
The pairwise terms allow entanglement within each block;
different blocks remain in a product state.
For $\mathbf s\in\{-1,1\}^{q}$, define
\[
h_{\mathbf z}(\mathbf s)
=\gamma\sum_{j=1}^{q}z_js_j
+\zeta\sum_{1\le j<k\le q}z_jz_ks_js_k.
\]
The block overlap and functional kernel are
\begin{equation}
\label{E2 kernel}
\begin{aligned}
b_{q,m}(\mathbf z,\mathbf z')
&=2^{-q}\sum_{\mathbf s\in\{-1,1\}^{q}}
\exp\left\{\frac{i[
h_{\mathbf z}(\mathbf s)-h_{\mathbf z'}(\mathbf s)]}
{2\sqrt m}\right\},\\
K_{2,n}(\bmx,\bmx')
&=\int_0^1
\left|b_{q,m}(\mathbf z_{\bmx}(t),
\mathbf z_{\bmx'}(t))\right|^{2m}\,{\rm d}t.
\end{aligned}
\end{equation}
At $n=1$, the pairwise sum is empty and
$K_{2,1}=K_{1,1}$. More generally, $\zeta=0$ gives
$K_{2,n}=K_{1,n}$ for every integer $n\ge1$.
Because $q\le4$, exact evaluation uses at most $2^4=16$
computational-basis amplitudes per block.
This particular construction is classically tractable
and is not intended to establish a computational
quantum advantage.
%---------------------------------------------------------------------------------------%
\begin{lemma}[Large-$n$ limit of E2 and covariance traces]\label{lemma:E2_large_n}
For $\mathbf v,\mathbf v'\in\bbR^4$, define
\[
\begin{aligned}
d_2^2(\mathbf v,\mathbf v')
&=\gamma^2\|\mathbf v-\mathbf v'\|^2\\
&\quad+\zeta^2\sum_{1\le j<k\le4}
(v_jv_k-v_j'v_k')^2.
\end{aligned}
\]
For every $\bmx,\bmx'\in L_2^4([0,1])$,
\begin{equation}
\label{E2_kernel_limit}
\begin{aligned}
\lim_{n\to\infty}K_{2,n}(\bmx,\bmx')
&=K_{2,\infty}(\bmx,\bmx'),\\
K_{2,\infty}(\bmx,\bmx')
&=\int_0^1
\exp\left\{-\frac14
d_2^2(\bmx(t),\bmx'(t))\right\}\,{\rm d}t.
\end{aligned}
\end{equation}
For either $\mathsf{e}=1$ or $\mathsf{e}=2$, let $\bmX'$ be an
independent copy of the $L_2^4([0,1])$-valued input
$\bmX$. Then
\begin{equation}
\label{eq:block_trace_limit}
\begin{aligned}
\operatorname{tr}(C_{\Phi,n}^{(\mathsf{e})})
&=1-\bbE K_{\mathsf{e},n}(\bmX,\bmX')\\
&\longrightarrow
v_\mathsf{e}:=1-\bbE K_{\mathsf{e},\infty}(\bmX,\bmX').
\end{aligned}
\end{equation}
If the input distribution is not concentrated at a single
element of $L_2^4([0,1])$, then $0<v_\mathsf{e}<1$.
\end{lemma}
%---------------------------------------------------------------------------------------%
These conclusions concern the limiting kernels and the trace of the
centered covariance operator; they do not establish decay rates for
individual covariance eigenvalues.

The following assumptions are imposed on the input distribution
$\mathbb{P}_{\mathbf{X}}$ and the encoding family
$\{\Phi^{(n)}\}_{n\ge1}$.

\begin{enumerate}

\item[(A1)]
For every $n\ge1$, the population covariance operator
$C_{\Phi,n}$ has infinitely many positive eigenvalues
$\{s_{k,n}\}_{k\ge1}$.
There exist constants
$0<c_1<c_2<\infty$ and
$r_2\ge r_1>1/2$, independent of $n$ and $M$,
such that

\begin{equation}\label{eq:uniform-spectral-assumption}
\begin{gathered}
c_1a_n k^{-2r_2}
\le s_{k,n}
\le c_2a_n k^{-2r_1},\\
k\ge1,\qquad n\ge1,
\end{gathered}
\end{equation}

where $\{a_n\}_{n\ge1}$ is a positive bounded sequence. Monotonicity in $n$ is not required.

\item[(A2)]
There exists a constant $c_0>0$, independent of
$n$, $M$, and $f_n$, such that, for every $n\ge1$
and every $f_n\in\cH_{K,n}$,

\begin{equation}\label{eq:uniform-fourth-moment}
\begin{aligned}
&\bbE\left[
\{f_n(\bmX)-\bbE f_n(\bmX)\}^{4}
\right]\\
&\qquad\le
c_0\left(
\bbE\left[
\{f_n(\bmX)-\bbE f_n(\bmX)\}^{2}
\right]
\right)^2.
\end{aligned}
\end{equation}

\end{enumerate}
%---------------------------------------------------------------------------------------%
% -----------------------------------------------------------
\subsection{An input distribution verifying the spectral assumptions}
\label{sec:verified_input_law}

The following construction keeps both encodings
\eqref{unitary evolutions2} and \eqref{IQP encoding2}
unchanged. It is designed to make the population
spectrum of the \emph{encoded} feature explicit.
Recall the population input distribution
\eqref{eq:verified_step_input}, with
interval lengths \eqref{eq:verified_interval_lengths}.
The four signs within each interval have
autoregressive correlation $\varrho^{|j-\ell|}$,
and the sign vectors for distinct intervals are
independent. 
The resulting input functions are bounded and square-integrable,
with $\mathbb{E}_{\varrho}X_{ij}(t)=0$.
Under the input distribution \eqref{eq:verified_step_input}, let
$s_{j,\mathsf{e},n,\varrho}$ denote the positive population
covariance eigenvalues for encoding $\mathsf{e}$ and parameter
$\varrho$, listed in nonincreasing order and counted with
multiplicity.

%---------------------------------------------------------------------------------------%

\begin{proposition}[Spectral bounds for fixed-strength E1 and E2]
\label{prop:verified_step_input}
Fix $\gamma=1$, $\zeta\ge0$, and $r>1/2$.
Under the input distribution
\eqref{eq:verified_step_input}, the positive
encoded-covariance eigenvalues, in decreasing order, satisfy
\[
c_-\ell_j\le s_{j,\mathsf{e},n,\varrho}
\le c_+\ell_j,\qquad j\ge1,
\]
for constants $c_-,c_+>0$ independent of
$\mathsf{e}\in\{1,2\}$, the integer $n\ge1$, $\varrho\in[0,0.75]$, and $\zeta\ge0$.
Consequently, (A1) holds with $r_1=r_2=r$
and $a_n=1$, and (A2) holds with $c_0=1024$.
\end{proposition}
Under the conditions and along the sequences of \cref{thm:minimax upper bound,thm:minimax lower bound}, these spectral and fourth-moment bounds yield the matching centered prediction rate $M^{-2r/(2r+1)}$ in probability.

%---------------------------------------------------------------------------------------%

The synthetic numerical study below uses a finite-interval approximation to the same input process, with phase-scaled E1 and E2 encodings,

for which \cref{prop:phase_scaled_step_input}
verifies (A1)--(A2) with $a_n=1/n$,
rather than the fixed-strength scale $a_n=1$.

% -----------------------------------------------------------
\subsection{Minimax prediction risk and rate bounds}\label{sec:Minimax prediction risk and rate bounds}

For each $n$, consider the coefficient class
\[
\scrM_n(R)
=
\left\{
\cM\in\cG_{{\rm Herm},n}:
\|\cM\|_{\cG_n}\le R
\right\},
\]
with $\alpha_0\in\bbR$, $Q\in\mathcal Q_\tau$,
and a fixed input distribution $\bbP_{\bmX}$.
Its image under $\tilde\Psi_n$ is $\scrF_n(R)$.
Orthogonal projection onto $\cH_{\Phi,n}$
preserves predictions and does not increase
the coefficient norm, for both true coefficients
and estimators. The covariance-null component
of the corresponding RKHS function is constant
almost surely and can be absorbed into the
intercept. Thus the minimax problem
is equivalently formulated on $\cH_{K,n}^{+}$.

Let $\bbP_{\alpha_0,\cM_{0,n},Q}$ denote the joint
distribution of the $M$ training observations
generated by \eqref{prediction risk model},
with dependence on $M$ and $n$ suppressed.
The centered prediction loss
$\cE_n(\tilde{\cM}_n)$ in
\eqref{prediction_risk1} averages over an
independent test input and remains random
through the training sample. Although absent
from this loss, $\alpha_0$ remains a nuisance
parameter of the training-sample distribution.

For a threshold $u>0$, we consider the minimax tail probability
\begin{equation*}
\begin{aligned}
&\inf_{\tilde{\cM}_n}
\sup_{\substack{
\alpha_0\in\bbR,\ Q\in\mathcal Q_\tau\\
\cM_{0,n}\in\scrM_n(R)
}}
\bbP_{\alpha_0,\cM_{0,n},Q}
\left(
\cE_n(\tilde{\cM}_n)\ge u
\right),
\end{aligned}
\end{equation*}
where the infimum is over all measurable
$\cG_{{\rm Herm},n}$-valued estimators constructed from the
training sample.
The following results establish uniform upper and
minimax lower bounds in probability for the centered
prediction risk defined in \eqref{prediction_risk1}.

Throughout this paper, $b_M\asymp c_M$ means that $b_M/c_M$ is bounded above and below by positive constants independent of $M$, for all sufficiently large $M$.
%---------------------------------------------------------------------------------------%

\begin{theorem}[Minimax upper bound]
\label{thm:minimax upper bound}
Assume (A2) and the upper spectral inequality in (A1), with infinitely many positive eigenvalues and the constants $c_2,r_1,a_n$ specified there, uniformly in $n$ and $M$. Fix $R>0$.
Let $n=n_M$ and $\lambda=\lambda_M$ depend on $M$,
and suppose that $Ma_{n_M}\to\infty$ as $M\to\infty$.
If
\begin{equation*}
\lambda_M
\asymp
a_{n_M}^{1/(2r_1+1)}
M^{-2r_1/(2r_1+1)},
\end{equation*}
then
\begin{equation*}
\begin{aligned}
&\lim_{A\to\infty}\limsup_{M\to\infty}
\sup_{\substack{
\alpha_0\in\bbR,\ Q\in\mathcal Q_\tau\\
\cM_{0,n}\in\scrM_n(R)
}}
\\
&\qquad\bbP_{\alpha_0,\cM_{0,n},Q}\Bigl(
\cE_n(\hat{\cM}_{\lambda,n})\\
&\qquad\quad\ge
A a_{n_M}^{1/(2r_1+1)}
M^{-2r_1/(2r_1+1)}\Bigr)=0.
\end{aligned}
\end{equation*}
\end{theorem}

%---------------------------------------------------------------------------------------%
%---------------------------------------------------------------------------------------%

\begin{theorem}[Minimax lower bound]
\label{thm:minimax lower bound}
Assume the lower spectral inequality in (A1), with infinitely many positive eigenvalues and the constants $c_1,r_2,a_n$ specified there, uniformly in $n$ and $M$. Fix $R>0$. No fourth-moment assumption is required.
Let $n=n_M$ depend on $M$, and suppose that
$Ma_{n_M}\to\infty$ as $M\to\infty$.
Then,
\begin{equation*}
\begin{aligned}
&\lim_{\eta\downarrow0}\liminf_{M\to\infty}
\inf_{\tilde{\cM}_n}
\sup_{\substack{
\alpha_0\in\bbR,\ Q\in\mathcal Q_\tau\\
\cM_{0,n}\in\scrM_n(R)
}}
\\
&\qquad\bbP_{\alpha_0,\cM_{0,n},Q}\Bigl(
\cE_n(\tilde{\cM}_n)\\
&\qquad\quad\ge
\eta a_{n_M}^{1/(2r_2+1)}
M^{-2r_2/(2r_2+1)}\Bigr)=1.
\end{aligned}
\end{equation*}
Here, the infimum is over all measurable
$\cG_{{\rm Herm},n}$-valued estimators constructed from
$\{(\bmX_m,Y_m)\}_{m=1}^M$.
\end{theorem}

The upper bound also holds if (A2) is replaced by the following condition for a choice of orthonormal positive-eigenvalue basis at each $n$:
\begin{equation}\label{eq:score-fourth-moment}
\begin{gathered}
Z_{k,n}=\langle K_{\bmX,n}-\mu_{K,n},\phi_{k,n}\rangle_{\cH_{K,n}},\\
\bbE Z_{k,n}^4\le c_0s_{k,n}^2,\qquad k,n\ge1,
\end{gathered}
\end{equation}
with one constant $c_0$ independent of $k,n$. Assumption (A2) implies this condition. The covariance proof uses these individual fourth moments and Cauchy--Schwarz; the noise proof uses only the conditional second-moment bound. We retain the coordinate-free form (A2) as a convenient sufficient assumption.

%---------------------------------------------------------------------------------------%

\cref{thm:minimax upper bound} and
\cref{thm:minimax lower bound} give uniform upper
and minimax lower bounds in probability under
(A1)--(A2), along the sequences specified in
the respective theorems.
When $r_1<r_2$, the two bounds do not match in general.

The ratio of the lower-bound order to the upper-bound order is
\begin{equation}\label{eq:upper-lower-rate-ratio}
\begin{aligned}
&\frac{a_{n_M}^{1/(2r_2+1)}M^{-2r_2/(2r_2+1)}}
{a_{n_M}^{1/(2r_1+1)}M^{-2r_1/(2r_1+1)}}\\
&\qquad=(Ma_{n_M})^{-\frac{2(r_2-r_1)}{(2r_1+1)(2r_2+1)}}.
\end{aligned}
\end{equation}
This ratio is bounded when $Ma_{n_M}\to\infty$, and tends to zero if $r_2>r_1$. The proof of the upper bound uses only the upper spectral inequality, whereas the lower bound uses only the lower spectral inequality and a Gaussian noise submodel.

The special case $r_1=r_2=r$ corresponds to the usual two-sided polynomial eigenvalue condition used in classical functional linear regression \citep{CaiYuan2012,Lian2015,GuoLiHsing2024}. 
In this case, the upper and lower bounds match, giving
the minimax prediction rate $a_{n_M}^{1/(2r+1)}M^{-2r/(2r+1)}$ in probability.
The sequence $a_n$ describes the possible qubit-dependent scale of the covariance eigenvalues.
If $\{a_n\}_{n \ge 1}$ is bounded away from zero, then (A1) reduces to the usual polynomial eigenvalue condition $s_{k,n}\asymp k^{-2r}$, and the minimax rate reduces to the classical rate $M^{-2r/(2r+1)}$.

Under (A1), summing the spectral bounds gives
\begin{equation*}
c_1a_n\sum_{k\ge1}k^{-2r_2}\le \operatorname{tr}(C_{\Phi,n})\le c_2a_n\sum_{k\ge1}k^{-2r_1}.
\end{equation*}
Since $r_2\ge r_1>1/2$, both series are finite,
and hence
\[
\operatorname{tr}(C_{\Phi,n})\asymp a_n
\]
with comparison constants independent of $n$.
For either block encoding, \eqref{eq:block_trace_limit}
gives a positive limiting covariance trace under a
nondegenerate input distribution.
Consequently, if (A1) holds for that encoding with
constants uniform over all positive integer qubit numbers,
then
\[
a_n\asymp1\qquad(n\to\infty).
\]
Along any integer sequence $n_M\to\infty$,
the condition $Ma_{n_M}\to\infty$ is therefore
automatic as $M\to\infty$.
It imposes no additional growth restriction such as
$n_M=o(M)$ for these block encodings.
If (A2) also holds uniformly and $r_1=r_2=r$,
the matching bounds give the conditional minimax
rate $M^{-2r/(2r+1)}$ in probability.
For the original fixed-strength E1 and E2
encodings, \cref{prop:verified_step_input}
verifies (A1) with $a_n\asymp 1$ and also verifies
(A2), uniformly over all positive integer qubit numbers.
These conclusions require bounds on the
individual eigenvalues and fourth moments;
a positive limiting covariance trace alone
does not establish them.

The phase-scaled E1 and E2 encodings used
in \cref{sec:Simulation studies} have a
different behavior. Their phase strengths
decrease with $n$, and
\cref{prop:phase_scaled_step_input} verifies
(A1)--(A2) with $a_n=1/n$.
In this setting, the kernel converges to
the constant $1$ and the covariance trace
tends to zero. 
Thus, the preceding conclusion
$a_n\asymp1$ for the fixed-strength encodings
does not apply. The condition
$Ma_{n_M}\to\infty$ in the minimax theorems
becomes $M/n_M\to\infty$.

For the constructed infinite-interval input law and $r_1=r_2=r$, the two regimes can be summarized as follows:
\begin{center}
\small
\begin{tabular}{@{}lcc@{}}
\hline
Quantity & Fixed strength & Phase scaled\\
\hline
Covariance scale & $a_n=1$ & $a_n=1/n$\\
Kernel limit & nonconstant & $1$\\
Trace order & $1$ & $1/n$\\
Growth condition & $M\to\infty$ & $M/n\to\infty$\\
\hline
\end{tabular}
\end{center}
The corresponding matching rate is $a_n^{1/(2r+1)}M^{-2r/(2r+1)}$. These spectral assertions concern the constructed population law, not the empirical bike-sharing distribution.

% -----------------------------------------------------------
\section{Numerical studies}\label{sec:Numerical studies}
% -----------------------------------------------------------
% -----------------------------------------------------------

% -----------------------------------------------------------
% Empirical spectra and 100-repetition prediction risks for the phase-scaled encoding.
\subsection{Simulation design and results with $a_n=n^{-1}$}
\label{sec:Simulation studies}

\paragraph{Qubit-dependent E1 and E2 variants.}
We use the input distribution \eqref{eq:verified_step_input}
and preprocessing \eqref{eq:block_preprocessing},
but set the phase strengths of both encodings according to
\begin{equation}\label{eq:phase_scaling_schedule}
a_n=\frac1n,\qquad
t_n=\frac{1}{2\sqrt n}=\frac{\sqrt{a_n}}2,
\qquad n\ge1.
\end{equation}
Use the same $n_{\rm act}$, $q$, and $m$ defined
above for every integer $n\ge1$.
In \eqref{unitary evolutions2}, set $\gamma=t_n$;
in \eqref{IQP encoding2}, set both $\gamma=\zeta=t_n$.
The identity gates on the remaining qubits are unchanged.
The resulting
unitaries $U_n^{(1,a)}$ and $U_n^{(2,a)}$ define
E1$^{(a)}$ and E2$^{(a)}$, respectively; the latter
retains the pair interactions. Both differ from the
fixed-strength encodings in the preceding analysis.

For $\mathsf{e}\in\{1,2\}$, define
\[
|\psi_{\mathbf{x},\mathsf{e}}^{(n,a)}(t)\rangle
=
U_n^{(\mathsf{e},a)}(\mathbf{x}(t))
|0\rangle^{\otimes n}.
\]
The associated density-operator feature is
\[
\Phi_{\mathbf{x},\mathsf{e}}^{(n,a)}(t)
=
|\psi_{\mathbf{x},\mathsf{e}}^{(n,a)}(t)\rangle
\langle\psi_{\mathbf{x},\mathsf{e}}^{(n,a)}(t)|.
\]
We write $K_{\mathsf{e},n}^{(a)}$ for its functional kernel,
given by
\begin{equation}
\label{eq:phase_scaled_feature_kernel}
K_{\mathsf{e},n}^{(a)}(\mathbf{x},\mathbf{x}')
=
\int_0^1
\operatorname{tr}
\left\{
\Phi_{\mathbf{x},\mathsf{e}}^{(n,a)}(t)
\Phi_{\mathbf{x}',\mathsf{e}}^{(n,a)}(t)
\right\}\,dt.
\end{equation}

For E1, the functional kernel is
\begin{equation}\label{eq:phase_scaled_E1_kernel}
\begin{aligned}
&K_{1,n}^{(a)}(\mathbf{x},\mathbf{x}')\\
&\quad=
\int_0^1
\left[
\prod_{j=1}^{q}
\cos^2\!\left\{
\frac{
t_n[z_{\mathbf{x},j}(t)-z_{\mathbf{x}',j}(t)]
}{2\sqrt m}
\right\}
\right]^m\,dt.
\end{aligned}
\end{equation}
For E2, let
$\mathbf s=(s_1,\ldots,s_q)^{\mathsf T}\in\{-1,1\}^{q}$
and define
\[
\tilde h_{\mathbf z}(\mathbf s)
:=
\sum_{j=1}^{q}z_js_j
+
\sum_{1\le j<l\le q}z_jz_ls_js_l.
\]
Thus, $\tilde h_{\mathbf z}$ is the previously defined
$h_{\mathbf z}$ evaluated at $\gamma=\zeta=1$.
With $\mathbf z_{\mathbf{x}}(t)=\mathbf A_q\mathbf{x}(t)$,
the functional kernel is
\begin{equation}\label{eq:phase_scaled_E2_kernel}
\begin{aligned}
&K_{2,n}^{(a)}(\mathbf{x},\mathbf{x}')\\
&\quad=
\int_0^1
\Biggl|
2^{-q}\sum_{\mathbf s\in\{-1,1\}^{q}}
\exp\Biggl\{
\frac{it_n}{2\sqrt m}\\
&\qquad\qquad\times
\Bigl[
\tilde h_{\mathbf z_{\mathbf{x}}(t)}(\mathbf s)
-
\tilde h_{\mathbf z_{\mathbf{x}'}(t)}(\mathbf s)
\Bigr]
\Biggr\}
\Biggr|^{2m}\,dt.
\end{aligned}
\end{equation}
At $n=1$, the two kernels coincide:
$K_{2,1}^{(a)}=K_{1,1}^{(a)}$.
Since $t_n\to0$, the same pointwise expansion and dominated
convergence argument as in
\cref{lemma:E1_large_n,lemma:E2_large_n} yield
\[
\lim_{n\to\infty}
K_{\mathsf{e},n}^{(a)}(\mathbf{x},\mathbf{x}')
=1,
\qquad \mathsf{e}\in\{1,2\},
\]
for every $\mathbf{x},\mathbf{x}'\in L_2^4([0,1])$.
Thus, both phase-scaled kernels converge pointwise to the
constant kernel.

Under the input distribution \eqref{eq:verified_step_input}, let
$s_{j,\mathsf{e},n,\varrho}^{(a)}$ denote the positive population
covariance eigenvalues for the phase-scaled E1 or E2 encoding,
according to $\mathsf{e}\in\{1,2\}$, and parameter $\varrho$,
listed in nonincreasing order and counted with multiplicity.
%---------------------------------------------------------------------------------------%
\begin{proposition}[A qubit-dependent spectral scale]
\label{prop:phase_scaled_step_input}
Fix $r>1/2$.
Under the input distribution \eqref{eq:verified_step_input},
the positive encoded-covariance eigenvalues of
$\mathrm{E1}^{(a)}$ and $\mathrm{E2}^{(a)}$ satisfy
\begin{equation}\label{eq:phase_scaled_spectrum_bound}
c_-a_n\ell_j
\le s_{j,\mathsf{e},n,\varrho}^{(a)}
\le c_+a_n\ell_j,
\qquad j\ge1,
\end{equation}
for constants $c_-,c_+>0$ independent of
$\mathsf{e}\in\{1,2\}$, the integer $n\ge1$,
and $\varrho\in[0,0.75]$.
Consequently, (A1) holds with $r_1=r_2=r$ and
$a_n=n^{-1}$, and (A2) holds.
\end{proposition}
%---------------------------------------------------------------------------------------%

\paragraph{Data generation.}

The population input process is given by \eqref{eq:verified_step_input}: it takes the value $\mathbf x_k=\delta_k\mathbf W_k$ on $\mathcal I_k$, $k\ge1$.
For computation, we use its finite-interval approximation retaining the first 256 intervals with their original lengths, and the first 30 terms of $\gamma_0$ below; details and approximation bounds are given in \cref{sec:simulation_implementation}.
The infinite-spectrum assertions of \cref{prop:phase_scaled_step_input} concern the population process.

For a constant input $\mathbf v$, write
$\Phi_{\mathbf v,\mathsf{e}}^{(n,a)}$ for the constant
value of $\Phi_{\bmx,\mathsf{e}}^{(n,a)}(t)$ when
$\bmx(t)\equiv\mathbf v$.
The functional kernel can therefore be written as
\begin{equation}\label{eq:simulation_grid_kernel}
\begin{aligned}
&K_{\mathsf{e},n}^{(a)}(\bmx,\bmx')\\
&\quad=\frac{1}{2}+\sum_{k\ge 1}\ell_k\operatorname{tr}\{
\Phi_{\mathbf x_k,\mathsf{e}}^{(n,a)}
\Phi_{\mathbf x'_k,\mathsf{e}}^{(n,a)}\}.
\end{aligned}
\end{equation}

\begin{figure*}[tbp]
\centering
\begin{subfigure}[t]{0.32\textwidth}\centering
\includegraphics[width=\linewidth]{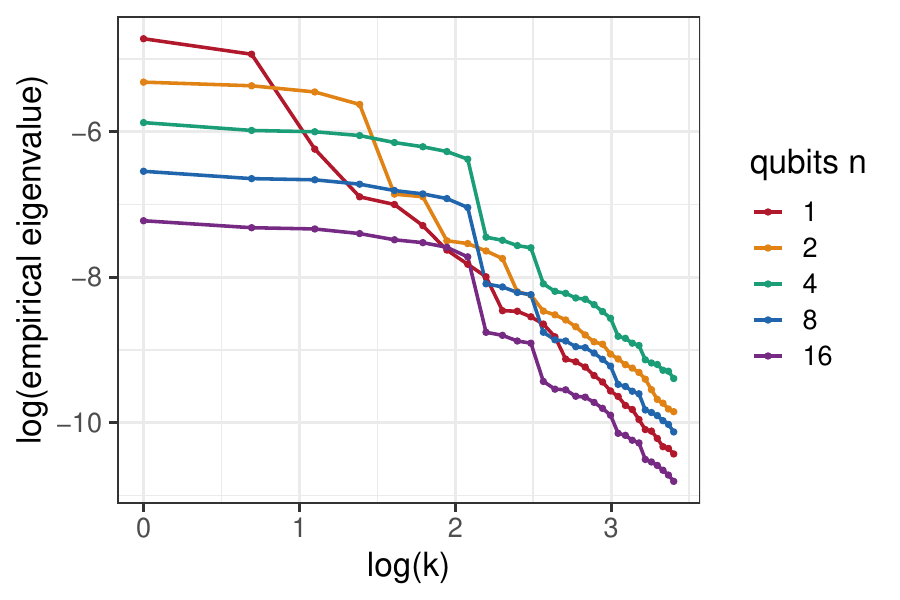}
\caption{$\varrho=0$}\end{subfigure}
\hfill
\begin{subfigure}[t]{0.32\textwidth}\centering
\includegraphics[width=\linewidth]{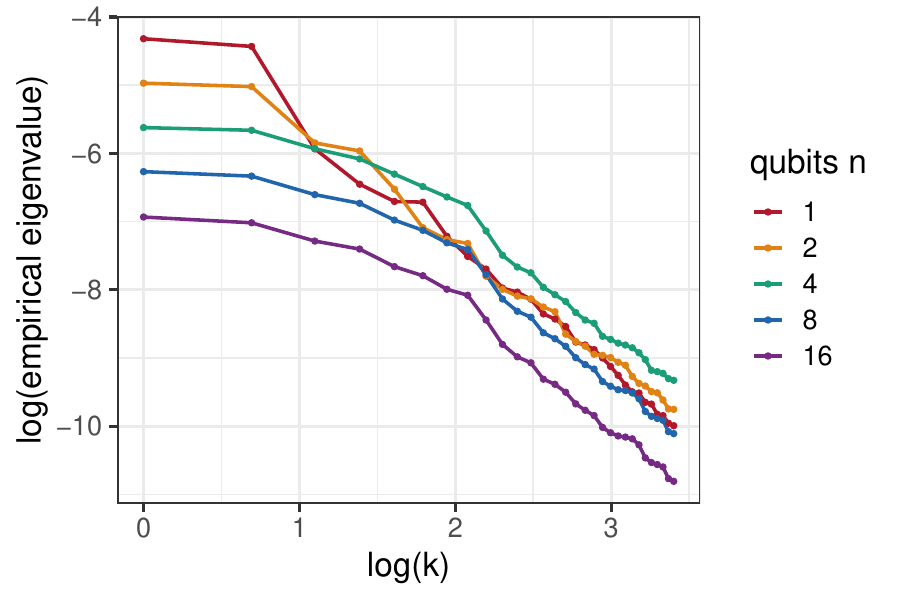}
\caption{$\varrho=0.3$}\end{subfigure}
\hfill
\begin{subfigure}[t]{0.32\textwidth}\centering
\includegraphics[width=\linewidth]{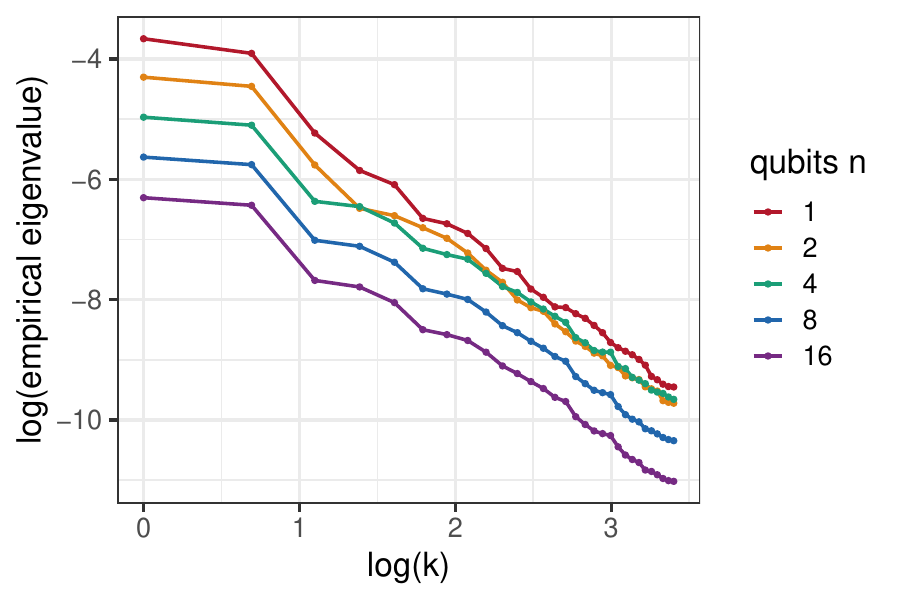}
\caption{$\varrho=0.75$}\end{subfigure}
\caption{Empirical covariance spectra of the phase-scaled E1$^{(a)}$ kernel. Each panel uses one common sample of $M_{\mathrm{spec}}=400$ curves and the first 30 positive eigenvalues at $n=1,2,4,8,16$. The axes are $\log k$ and $\log\hat s_{k,1,n}^{(a)}$. The input follows \eqref{eq:verified_step_input} with $r=1$; $a_n=1/n$.}
\label{fig:basic_spectrum}
\end{figure*}

\begin{figure*}[tbp]
\centering
\begin{subfigure}[t]{0.32\textwidth}\centering
\includegraphics[width=\linewidth]{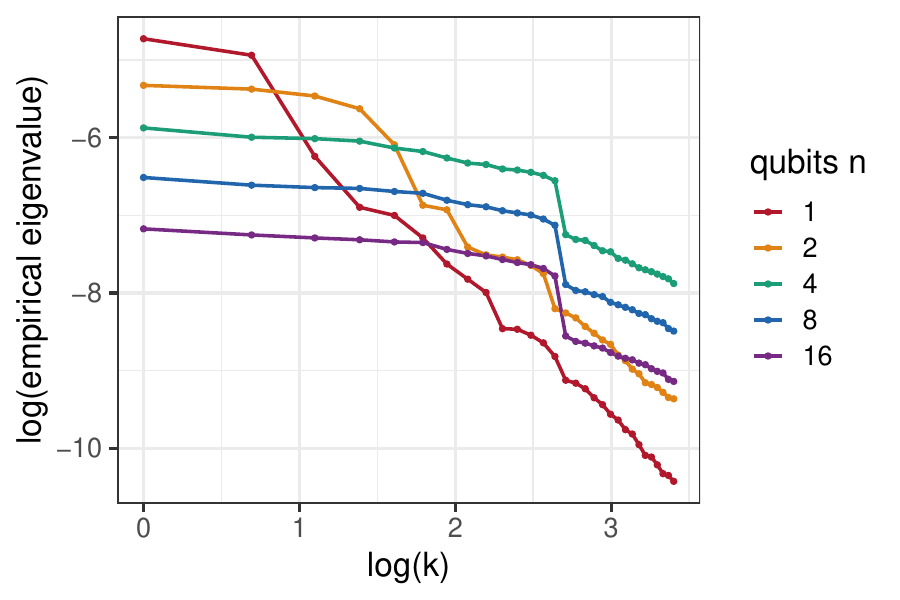}
\caption{$\varrho=0$}\end{subfigure}
\hfill
\begin{subfigure}[t]{0.32\textwidth}\centering
\includegraphics[width=\linewidth]{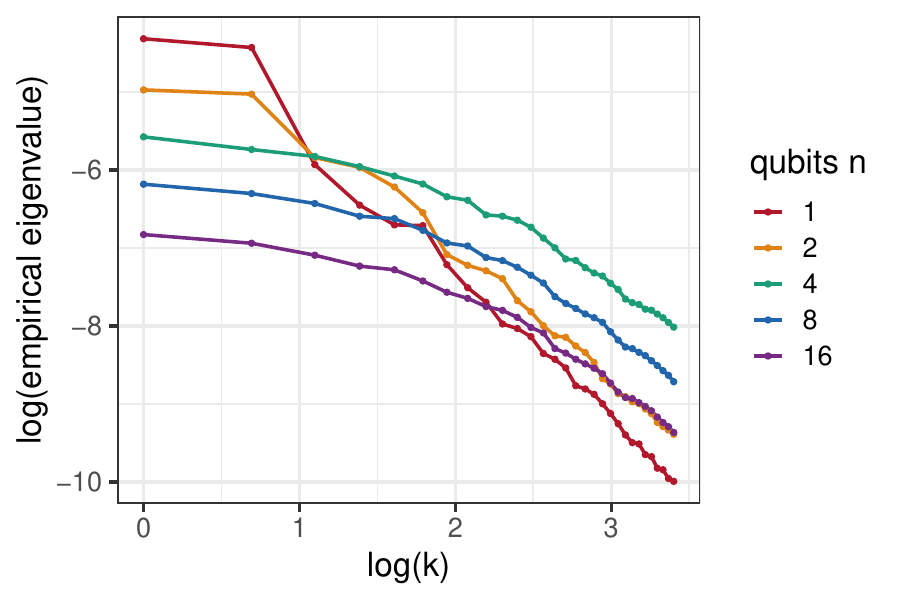}
\caption{$\varrho=0.3$}\end{subfigure}
\hfill
\begin{subfigure}[t]{0.32\textwidth}\centering
\includegraphics[width=\linewidth]{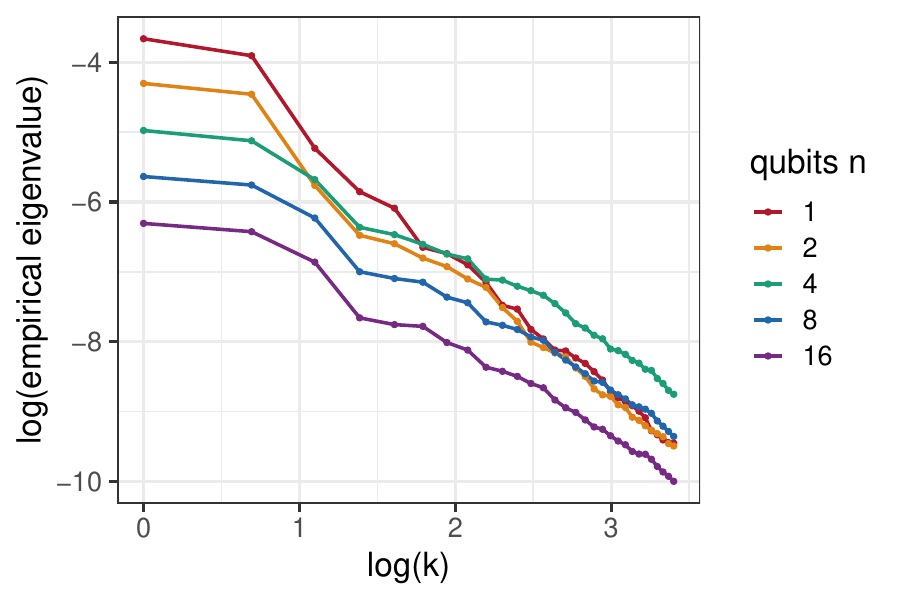}
\caption{$\varrho=0.75$}\end{subfigure}
\caption{Empirical covariance spectra of the phase-scaled E2$^{(a)}$ kernel with both the linear and pairwise phase strengths scaled by $t_n=(2\sqrt n)^{-1}$. The sample, interval rule, rank range, correlation settings, and axes are as in \cref{fig:basic_spectrum}.}
\label{fig:iqp_spectrum}
\end{figure*}

\paragraph{Empirical spectra.}
For each $\varrho\in\{0,0.3,0.75\}$, use
$M_{\mathrm{spec}}=400$ input functions shared across
the two encodings and $n\in\{1,2,4,8,16\}$.
Here $\hat s_{k,\mathsf{e},n}^{(a)}$ denotes the
$k$th largest positive empirical covariance eigenvalue,
computed from the centered Gram matrix divided by
$M_{\mathrm{spec}}$.
\Cref{fig:basic_spectrum,fig:iqp_spectrum} show the
first 30 positive eigenvalues.
Their scale decreases with $n$, consistently with
\cref{prop:phase_scaled_step_input}.

\paragraph{Targets and responses.}
Fix the nonzero reference
$\mathbf u=(0.6,0.6,0.6,0.6)^\top$ and define
\begin{equation}\label{eq:simulation_reference_u}
\begin{aligned}
A_{\mathsf{e},n}
&=\frac{\Phi_{\mathbf u,\mathsf{e}}^{(n,a)}
-\Phi_{-\mathbf u,\mathsf{e}}^{(n,a)}}
{\|\Phi_{\mathbf u,\mathsf{e}}^{(n,a)}
-\Phi_{-\mathbf u,\mathsf{e}}^{(n,a)}\|_{HS}},\\
\gamma_0(t)&=4\sum_{j\ge 1}\frac{(-1)^j}{j^2}\sqrt2\sin(j\pi t).
\end{aligned}
\end{equation}
The two reference states are distinct for every
$n\ge1$, and $\|A_{\mathsf{e},n}\|_{HS}=1$.
The function $\gamma_0$ specifies the measurement profile.
Specifically,
$\cM_{0,\mathsf{e},n}(t):=\gamma_0(t)A_{\mathsf{e},n}$ belongs to
$\cG_{{\rm Herm},n}$; replacing it by its feature-space
projection leaves every response unchanged. 
Thus, allowing the
full coefficient space requires no change to the simulation.
Using the inner-product definition of the functional
quantum model, the regression function is
\begin{equation}\label{eq:simulation_contrast_response}
\begin{aligned}
f_{\mathsf{e},n}^{(a)}(\bmx)
&:=\left\langle
\Phi_{\bmx,\mathsf{e}}^{(n,a)},
\cM_{0,\mathsf{e},n}
\right\rangle_{\cG_n}\\
&=\int_0^1
\left\langle
\Phi_{\bmx,\mathsf{e}}^{(n,a)}(t),
\cM_{0,\mathsf{e},n}(t)
\right\rangle_{HS}\,{\rm d}t\\
&=\int_0^1\gamma_0(t)
\operatorname{tr}\{\Phi_{\bmx,\mathsf{e}}^{(n,a)}(t)
A_{\mathsf{e},n}\}\,{\rm d}t\\
&=\sum_{k=1}^{\infty}G_k
\operatorname{tr}\{\Phi_{\mathbf x_k,\mathsf{e}}^{(n,a)}
A_{\mathsf{e},n}\}.
\end{aligned}
\end{equation}
Here, $G_k=\int_{\mathcal I_k}\gamma_0(t)\,{\rm d}t$,

and the last equality uses the constant feature on each $\mathcal I_k$ and the cancellation
\begin{equation}\label{eq:zero-region-target-cancellation}
\operatorname{tr}\!\left\{
\Phi_{\mathbf0,\mathsf e}^{(n,a)}A_{\mathsf e,n}
\right\}=0.
\end{equation}
For E1, this follows from the evenness of the cosine overlap. For E2, the uniform auxiliary sign vector satisfies $\mathbf S\overset d=-\mathbf S$, and
\[
\tilde h_{-\mathbf z}(\mathbf S)
=\tilde h_{\mathbf z}(-\mathbf S).
\]
Thus, the zero-input overlaps with the two reference states are equal. Their difference, and hence the contribution from the zero-input region, vanishes.

We set the data-generating intercept to zero.
The responses are generated by
\[
\begin{aligned}
Y_i^{(\mathsf{e},n)}
&=f_{\mathsf{e},n}^{(a)}(\bmX_i)+\varepsilon_i,\\
\varepsilon_i&\sim\cN(0,0.5^2).
\end{aligned}
\]
The population RKHS norm of $f_{\mathsf{e},n}^{(a)}$ is uniformly
bounded by
$4(\sum_{h=1}^{\infty}h^{-4})^{1/2}<5$.

\paragraph{Estimation and risk.}
For each target $(\mathsf{e},n,\varrho)$ fit both
phase-scaled kernel regressions, Gaussian functional
kernel ridge regression using the
$L_2$ distance, functional principal component regression
(FPCR), and a constant-only (intercept-only) benchmark.
The latter predicts the training response mean for
every input:
\[
\hat f_{\mathrm{const}}^{(\mathsf e,n)}(\bmx)
:=\bar Y_{\mathrm{train}}^{(\mathsf e,n)}
=\frac1M\sum_{i=1}^{M}Y_i^{(\mathsf e,n)}.
\]
All regressions have an unpenalized intercept.
Ridge penalties, Gaussian bandwidths, and FPCR component
counts are chosen
by five-fold cross-validation using training data
only; centering and FPCR preprocessing are refitted
within each fold.
The phase-scaled ridge grid scales with $a_n$.
The exact candidate grids are specified in the
Supplementary Material.

For each fitted method and target $(\mathsf e,n)$,
let $\hat f_{\mathsf e,n}$ denote the fitted regression
function, including its intercept.
Given $N_{\mathrm{test}}=100$ independent test inputs, put
$d_i^{(\mathsf e,n)}
=\hat f_{\mathsf e,n}(\mathbf X_i^*)
-f_{\mathsf e,n}^{(a)}(\mathbf X_i^*)$.
The empirical centered error is
\begin{equation}\label{eq:simulation_test_centered_risk}
\begin{aligned}
\hat{\cR}_{\mathrm c}(\hat f_{\mathsf e,n})
&=\frac1{N_{\mathrm{test}}}
\sum_{i=1}^{N_{\mathrm{test}}}
\bigl(d_i^{(\mathsf e,n)}-\bar d^{(\mathsf e,n)}\bigr)^2,\\
\bar d^{(\mathsf e,n)}
&=\frac1{N_{\mathrm{test}}}
\sum_{i=1}^{N_{\mathrm{test}}}d_i^{(\mathsf e,n)}.
\end{aligned}
\end{equation}
Centering removes any constant prediction offset.
To compare this risk with the constant-only benchmark,
define the empirical test-signal variance by
\begin{equation}\label{eq:simulation_test_signal_variance}
\begin{aligned}
\bar f_{\mathsf e,n}^*
&:=\frac1{N_{\mathrm{test}}}
\sum_{i=1}^{N_{\mathrm{test}}}
f_{\mathsf e,n}^{(a)}(\mathbf X_i^*),\\
\hat V_{\mathsf e,n,\mathrm{test}}
&:=\frac1{N_{\mathrm{test}}}
\sum_{i=1}^{N_{\mathrm{test}}}
\bigl(f_{\mathsf e,n}^{(a)}(\mathbf X_i^*)
-\bar f_{\mathsf e,n}^*\bigr)^2.
\end{aligned}
\end{equation}
The relative centered prediction risk is
\begin{equation}\label{eq:simulation_relative_centered_risk}
\hat{\cR}_{\mathrm{c,rel}}(\hat f_{\mathsf e,n})
:=\frac{\hat{\cR}_{\mathrm c}(\hat f_{\mathsf e,n})}
{\hat V_{\mathsf e,n,\mathrm{test}}},
\quad \hat V_{\mathsf e,n,\mathrm{test}}>0.
\end{equation}
For the constant-only benchmark,
$d_i^{(\mathsf e,n)}-\bar d^{(\mathsf e,n)}
=-\bigl(f_{\mathsf e,n}^{(a)}(\mathbf X_i^*)
-\bar f_{\mathsf e,n}^*\bigr)$, so
$\hat{\cR}_{\mathrm c}
(\hat f_{\mathrm{const}}^{(\mathsf e,n)})
=\hat V_{\mathsf e,n,\mathrm{test}}$
and its relative risk is one.
Values below one indicate lower centered risk than
this benchmark. Reported mean relative risks average
these ratios over repetitions.

\begin{figure*}[tbp]
\centering
\begin{subfigure}[t]{0.32\textwidth}\centering
\includegraphics[width=\linewidth]{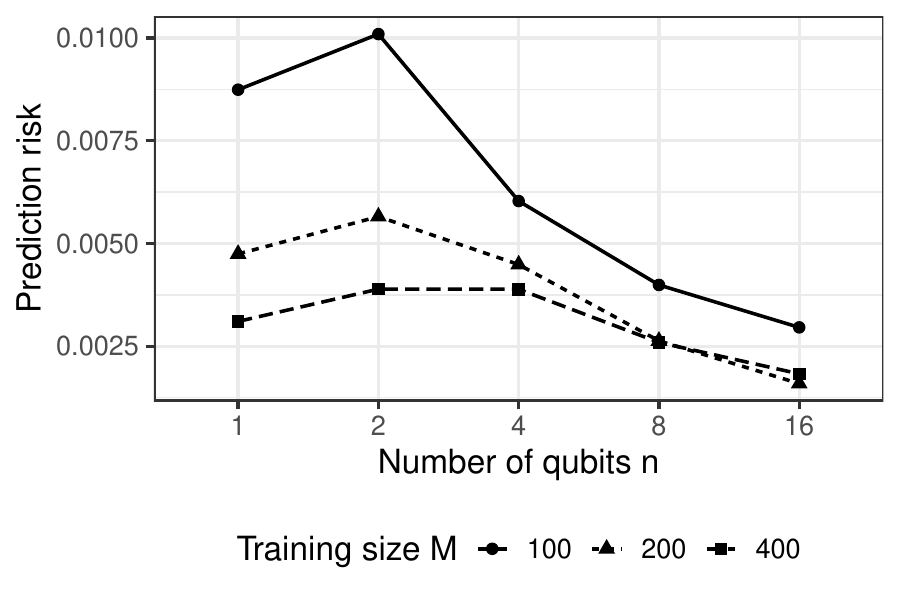}
\caption{$\varrho=0$}\end{subfigure}
\hfill
\begin{subfigure}[t]{0.32\textwidth}\centering
\includegraphics[width=\linewidth]{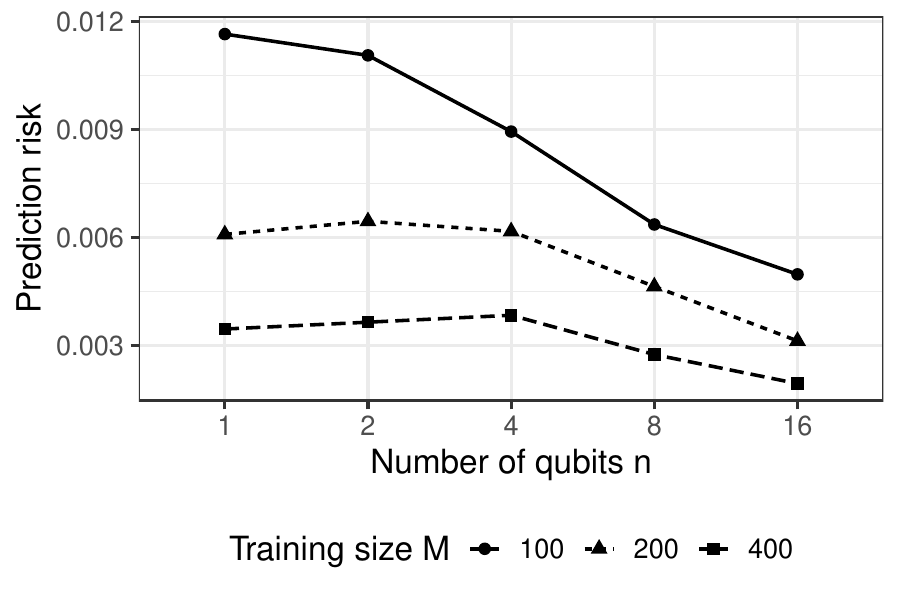}
\caption{$\varrho=0.3$}\end{subfigure}
\hfill
\begin{subfigure}[t]{0.32\textwidth}\centering
\includegraphics[width=\linewidth]{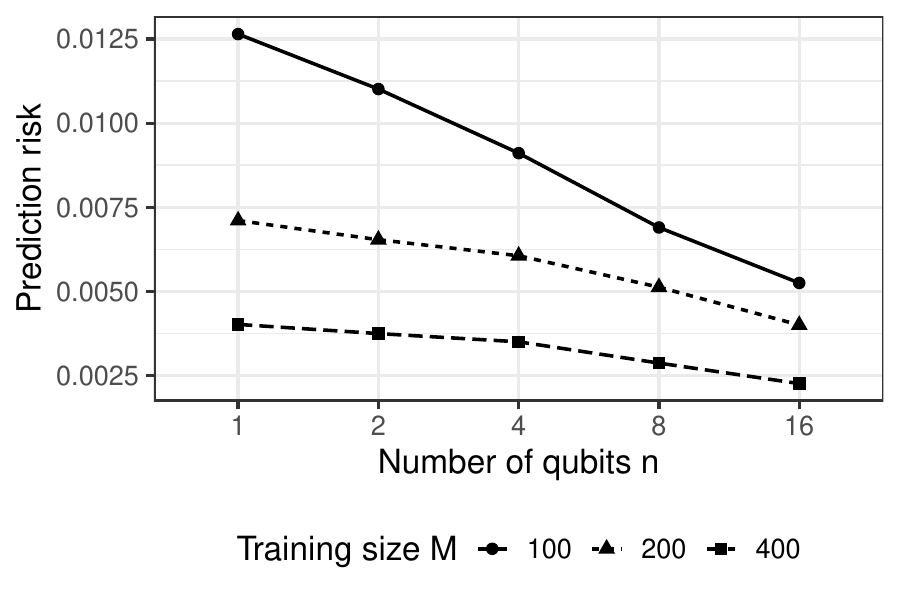}
\caption{$\varrho=0.75$}\end{subfigure}
\caption{Mean centered prediction risk for E1$^{(a)}$ fitted to its E1$^{(a)}$ target over 100 independent repetitions per $\varrho$. Lines and symbols indicate $M=100,200,400$; the horizontal axis is the number of qubits $n$. The target and its variance change with $n$.}
\label{fig:phase_scaled_risk_e1}
\end{figure*}

\begin{figure*}[tbp]
\centering
\begin{subfigure}[t]{0.32\textwidth}\centering
\includegraphics[width=\linewidth]{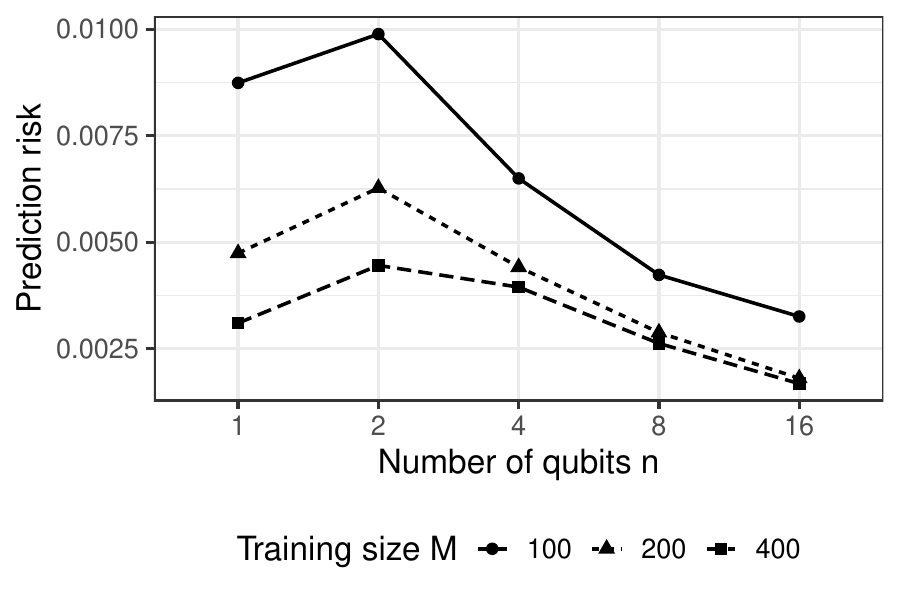}
\caption{$\varrho=0$}\end{subfigure}
\hfill
\begin{subfigure}[t]{0.32\textwidth}\centering
\includegraphics[width=\linewidth]{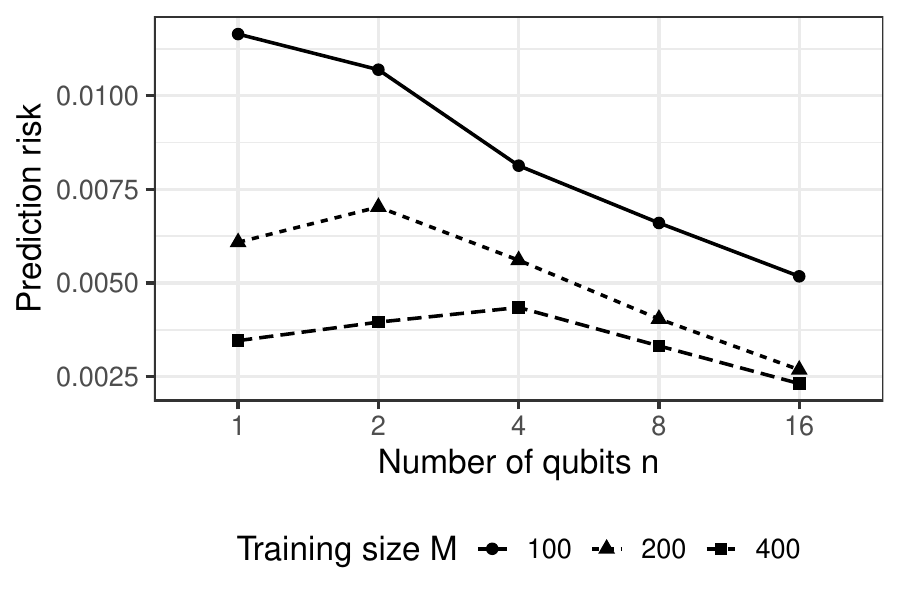}
\caption{$\varrho=0.3$}\end{subfigure}
\hfill
\begin{subfigure}[t]{0.32\textwidth}\centering
\includegraphics[width=\linewidth]{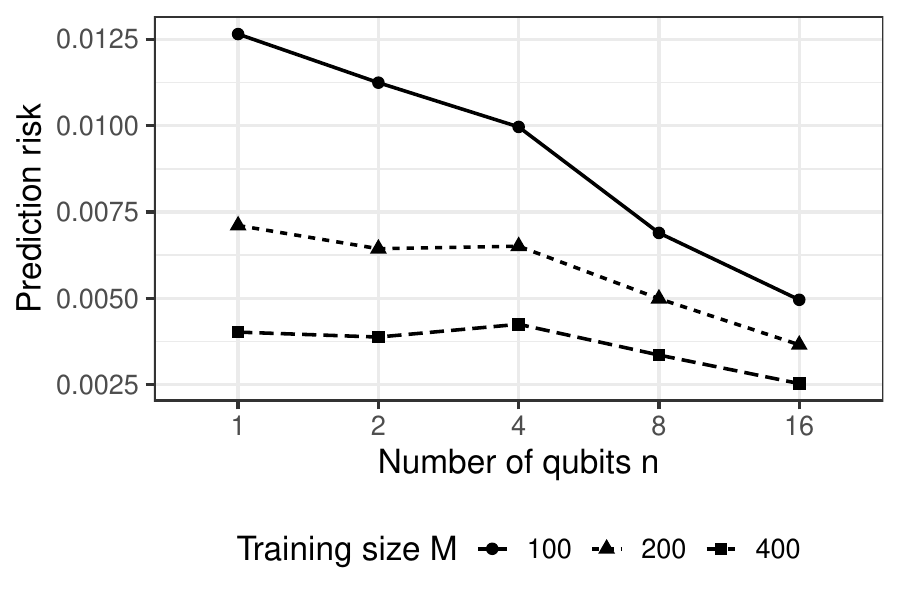}
\caption{$\varrho=0.75$}\end{subfigure}
\caption{Mean centered prediction risk for E2$^{(a)}$ fitted to its E2$^{(a)}$ target, under the same design as \cref{fig:phase_scaled_risk_e1}. The two phase strengths in E2$^{(a)}$ both equal $t_n$.}
\label{fig:phase_scaled_risk_e2}
\end{figure*}

\paragraph{Prediction-risk results.}
For $n\in\{1,2,4,8,16\}$,
$\varrho\in\{0,0.3,0.75\}$, and
$M\in\{100,200,400\}$, run 100 independent
repetitions per $\varrho$, each with 100 test
inputs. Within a repetition, estimators and
targets share the same inputs. 
The curves in
\cref{fig:phase_scaled_risk_e1,fig:phase_scaled_risk_e2}
show the mean empirical centered prediction risk
over 100 repetitions for the corresponding encoding.
Gaussian and FPCR comparisons appear in the
Supplementary Material.

\paragraph{Comparison and interpretation.}
On their respective synthetic targets,
E1$^{(a)}$ has lower mean centered risk than
Gaussian functional kernel ridge regression in
all 45 $(\varrho,M,n)$ settings, and E2$^{(a)}$
does so in 41 of 45. The decrease in absolute
risk with $n$ partly reflects the shrinking signal.
At $(\varrho,M,n)=(0,400,16)$, mean centered
risks on the E1$^{(a)}$ target for E1$^{(a)}$, Gaussian,
FPCR, and constant-only are respectively $1.826$,
$2.439$, $3.428$, and $1.390$
(all $\times10^{-3}$). 
At the same setting, the mean relative centered risks
defined in \eqref{eq:simulation_relative_centered_risk}
on the E1$^{(a)}$ target for E1$^{(a)}$, Gaussian,
FPCR, and constant-only are respectively
$1.324$, $1.764$, $2.514$, and $1$.
The target varies with $n$, and some selected ridge
penalties reach the tuning-grid boundary
(see Supplementary Material). These finite-sample
comparisons therefore do not isolate an effect
of qubit number at a fixed target or demonstrate
a computational quantum advantage; the kernels
were evaluated using classical formulas.

\subsection{Real data application}\label{sec:Real data application}
We apply the original fixed-strength E1 and E2
encodings, with $\gamma=\zeta=1$ (the $a_n=1$
theoretical construction in
\cref{prop:verified_step_input}),
to the Seoul Bike Sharing Demand
dataset, available from the UCI repository at
\url{https://archive.ics.uci.edu/dataset/560/seoul+bike+sharing+demand}.
The synthetic numerical study instead uses the
phase-scaled E1$^{(a)}$ and E2$^{(a)}$ variants.
Each day's hourly temperature, humidity, wind
speed, and solar radiation form four curves on
$[0,1]$; the response is the daily rental total.
Restricting to nonholiday weekdays, whose rental
pattern is more homogeneous, gives 238 days.

We compare both encodings at
$n\in\{1,2,4,8,16\}$ with Gaussian functional
kernel ridge regression (FKRR) and functional
principal-component regression (FPCR).

Let $\mathcal V_1,\ldots,\mathcal V_5$ be a partition
of the 238 days into five outer folds. For each
$v=1,\ldots,5$, fit the regression function
$\hat f^{(-v)}$ using only the days outside
$\mathcal V_v$, and define
\begin{equation}\label{eq:real_data_oof_prediction}
\hat Y_i^{\mathrm{OOF}}
=
\hat f^{(-v)}(\bmX_i),
\qquad i\in\mathcal V_v.
\end{equation}
Here $\bmX_i$ is the input function for day $i$.
Standardization and tuning use training folds only.
The Supplementary Material records the real-data
tuning grid.

\begin{figure}[tbp]
\centering
\includegraphics[width=\linewidth]{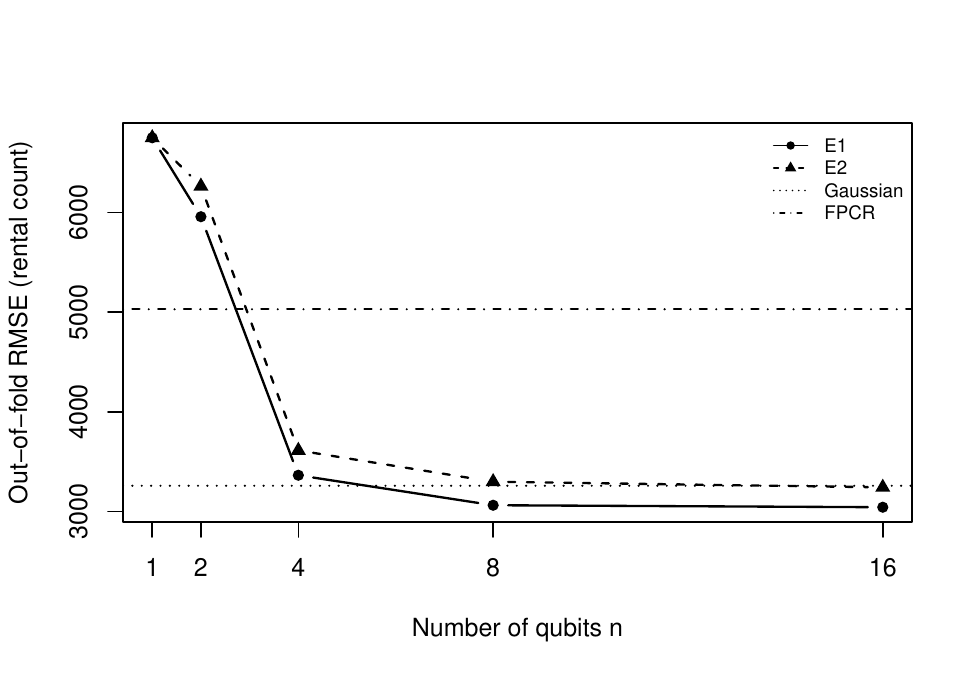}
\caption{Pooled five-fold out-of-fold $\sqrt{\rm MSPE}$
for fixed-strength E1 and E2 versus the number of
qubits. The horizontal lines show Gaussian FKRR and
FPCR on the same 238 days; lower values indicate
smaller prediction error.}
\label{fig:real_data_rmse_by_n}
\end{figure}

Writing $Y_i$ for the observed daily count, define
the pooled five-fold out-of-fold mean squared
prediction error by
\begin{equation}\label{eq:real_data_oof_mspe}
\widehat{\mathrm{MSPE}}_{\mathrm{OOF}}
=
\frac{1}{238}\sum_{i=1}^{238}
\bigl(Y_i-\hat Y_i^{\mathrm{OOF}}\bigr)^2.
\end{equation}
We report $\sqrt{\widehat{\mathrm{MSPE}}_{\mathrm{OOF}}}$
on the original daily-count scale in
\cref{tab:real_data_rmse}. Among the tested settings,
E1 at $n=16$ has the lowest observed error ($3044.7$),
followed by E1 at $n=8$ ($3064.6$); Gaussian FKRR
gives $3260.2$ and FPCR gives $5029.9$.
E2 at $n=16$ also falls slightly below Gaussian
FKRR ($3244.0$). As shown in
\cref{fig:real_data_rmse_by_n}, the observed E1 and E2
errors decrease over the tested qubit counts, with
the largest drop between $n=2$ and $n=4$.
The same responses and data partitions are used for
each $n$, so this comparison has a fixed prediction
target. The figure and table summarize one dataset
and do not establish an across-dataset gain from
increasing the qubit count. The (A1)--(A2)
verification in \cref{prop:verified_step_input}
applies to the constructed input distribution, not
to the empirical bike-sharing distribution.

\begin{figure}[t]
    \centering

    \begin{subfigure}{0.72\linewidth}
        \centering
        \includegraphics[width=\textwidth]{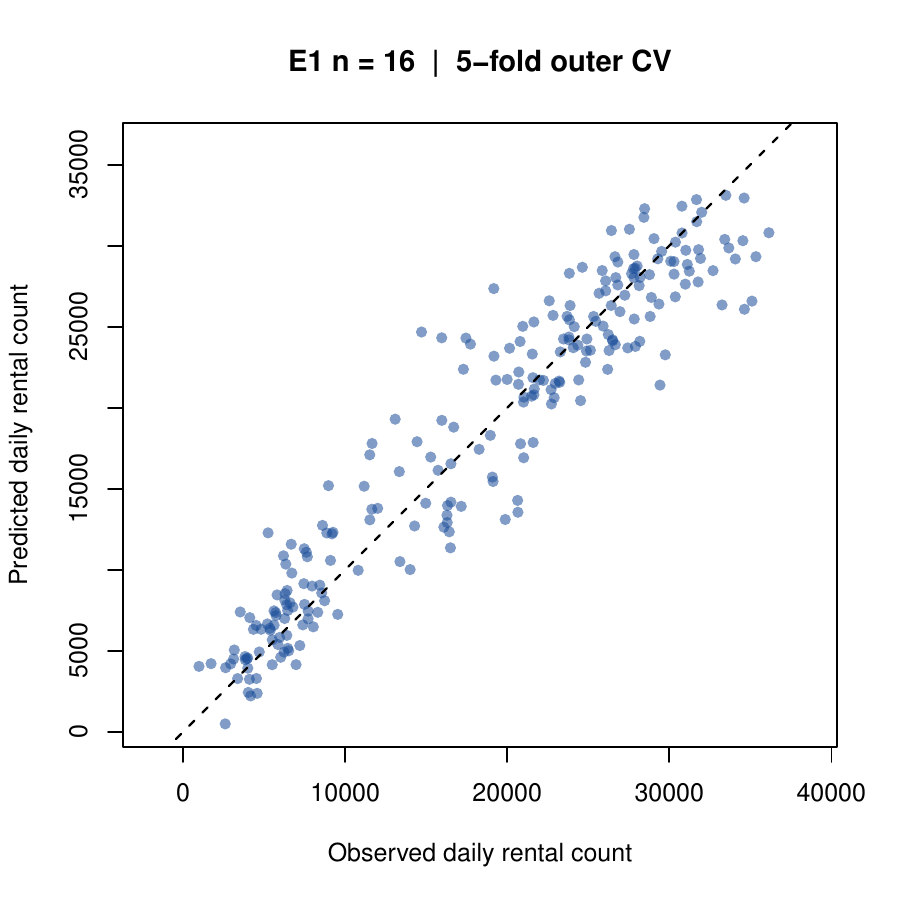}
        \caption{E1, $n=16$}
        \label{fig:pred_vs_real_E1_n16}
    \end{subfigure}
    \par\medskip
    \begin{subfigure}{0.72\linewidth}
        \centering
        \includegraphics[width=\textwidth]{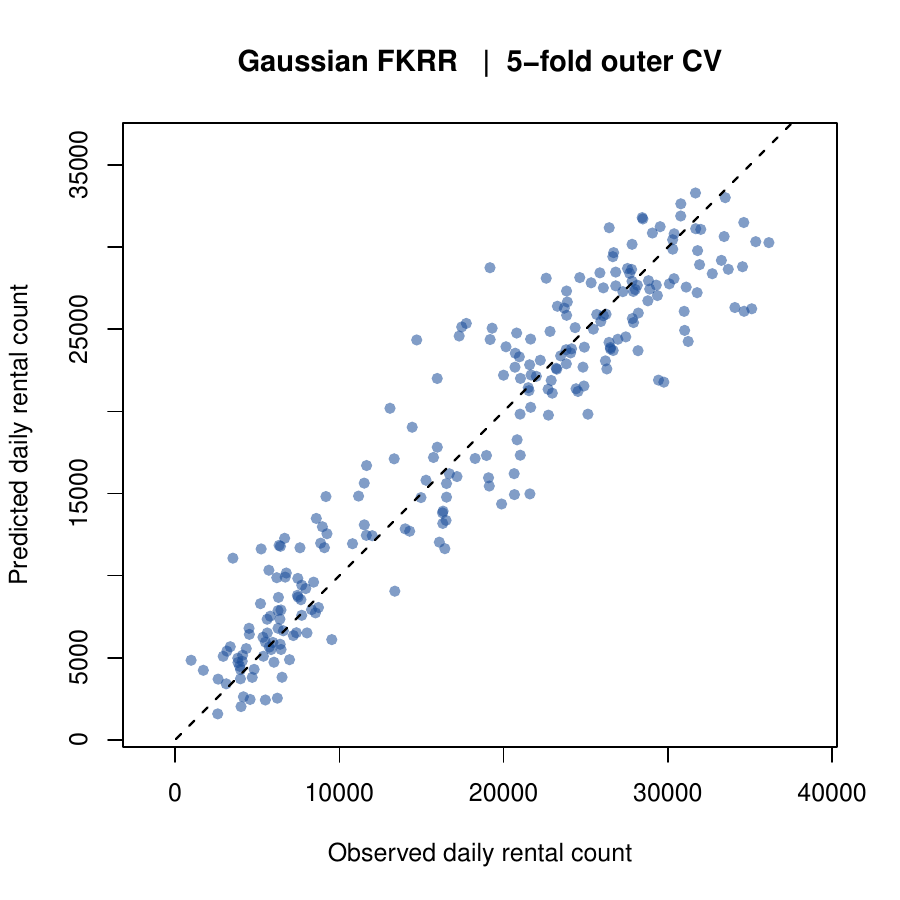}
        \caption{Gaussian FKRR}
        \label{fig:pred_vs_real_classical}
    \end{subfigure}

    \par\medskip
    \begin{subfigure}{0.72\linewidth}
        \centering
        \includegraphics[width=\textwidth]{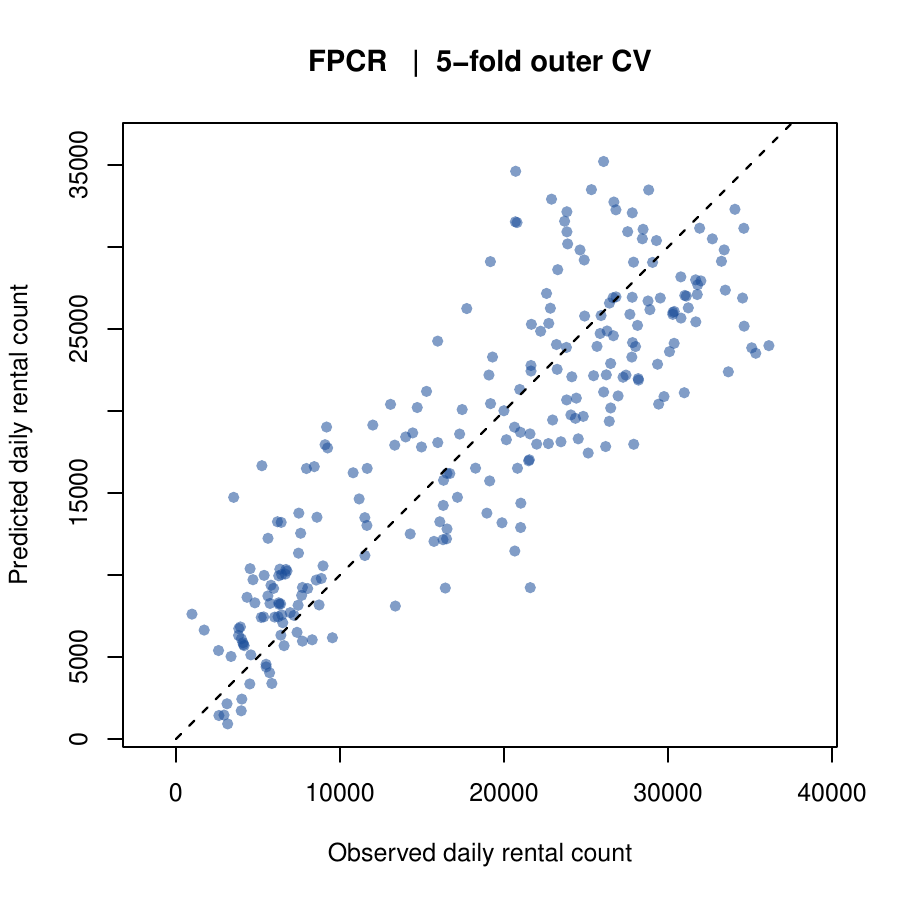}
        \caption{FPCR}
        \label{fig:pred_vs_real_FPCR}
    \end{subfigure}

    \caption{Five-fold out-of-fold predicted versus observed daily
    rental counts for (a) fixed-strength E1 at $n=16$,
    (b) Gaussian FKRR, and (c) FPCR on the same 238 days.
    The dashed lines indicate equality of prediction and observation.}
    \label{fig:pred_vs_real_real_data}
\end{figure}

\Cref{fig:pred_vs_real_real_data} compares the
out-of-fold predictions for E1 at $n=16$,
Gaussian FKRR, and FPCR.

\begin{table}[t]
\centering
\caption{Prediction performance on the Seoul bike sharing data.
E1 and E2 use fixed encoding strengths $\gamma=\zeta=1$.
The reported values are pooled five-fold out-of-fold
$\sqrt{\rm MSPE}$ on the original daily-count scale.}
\label{tab:real_data_rmse}
\begin{tabular}{lcc}
\hline
Method & Number of qubits $n$ & $\sqrt{\rm{MSPE}}$ \\
\hline
Gaussian FKRR & -- & 3260.2 \\
\hline
E1 & 1  & 6749.7 \\
E1 & 2  & 5958.2 \\
E1 & 4  & 3365.3 \\
E1 & 8  & 3064.6 \\
E1 & 16 & 3044.7 \\
\hline
E2 & 1  & 6749.7 \\
E2 & 2  & 6264.1 \\
E2 & 4  & 3614.1 \\
E2 & 8  & 3300.4 \\
E2 & 16 & 3244.0 \\
\hline
FPCR & -- & 5029.9 \\
\hline
\end{tabular}
\end{table}

% -----------------------------------------------------------
\section{Quantum implementation and finite-shot measurements}\label{sec:shot_error}
% -----------------------------------------------------------

The preceding analysis is formulated in terms of ideal quantum states, expectation values, and quantum kernels. We briefly describe how these quantities can be accessed on a quantum processor and distinguish finite-shot quantum measurement fluctuations from the statistical output noise considered in the regression setting. 
Although $\bmX\in\cX\subset L_2^p(\cT)$ is random in the statistical formulation, the quantum operations below are understood conditionally on realized input values $\bmX=\bmx$.

The pointwise kernels in the spectral illustration
are evaluated classically using the product formula
for E1 and exact block-state overlaps for E2,
followed by exact finite-interval integration.
A quantum processor provides an alternative implementation in which the encoding circuits are executed directly on $n$ qubits and the required expectation values or state overlaps are estimated from repeated measurements. 
We make no claim of quantum computational advantage; the discussion below concerns the measurement-level realization of the proposed framework.

% -----------------------------------------------------------
\subsection{Finite-shot measurements}
% -----------------------------------------------------------

Fix $\bmx\in\cX$ and $t\in\cT$, and let
\begin{equation*}
\rho_\bmx(t)=|\psi_\bmx(t)\rangle\langle\psi_\bmx(t)|.
\end{equation*}
For a specified Hermitian measurement operator $\cM(t)$, let
$\{|\mu_j(t)\rangle\}_{j=1}^{2^n}$ be an orthonormal eigenbasis
with corresponding eigenvalues
$\{\mu_j(t)\}_{j=1}^{2^n}$.
Then,
\begin{equation}
\cM(t)=\sum_{j=1}^{2^n}
\mu_j(t)|\mu_j(t)\rangle\langle\mu_j(t)|.
\end{equation}
For the $s$-th independent measurement shot, let $J_s(\bmx,t)$
denote an eigenbasis index and set
$Z_s(\bmx,t)=\mu_{J_s(\bmx,t)}(t)$.
By the Born rule,
\begin{equation}
\bbP\{J_s(\bmx,t)=j\}
=\pi_j(\bmx,t)
=|\langle\mu_j(t)|\psi_\bmx(t)\rangle|^2.
\label{Born probability}
\end{equation}
If several eigenvectors have the same eigenvalue, their
probabilities are summed to obtain the probability of
that measurement outcome. Hence,
\begin{equation}
\bbE\{Z_s(\bmx,t)\}
=\operatorname{tr}\{\rho_\bmx(t)\cM(t)\},
\end{equation}
and the corresponding $S$-shot estimator is
\begin{equation}
\hat m_S(\bmx,t)=\frac{1}{S}\sum_{s=1}^S Z_s(\bmx,t).
\label{shot estimator}
\end{equation}
Conditionally on $\bmx$ and $t$,
\begin{align}
\bbE\{\hat m_S(\bmx,t)\}
&=
\operatorname{tr}\{\rho_\bmx(t)\cM(t)\},
\\
\operatorname{Var}\{\hat m_S(\bmx,t)\}
&=
\frac{1}{S}
\Big[
\operatorname{tr}\{\rho_\bmx(t)\cM(t)^2\}
\notag\\
&\qquad
-
\left[
\operatorname{tr}\{\rho_\bmx(t)\cM(t)\}
\right]^2
\Big].
\end{align}
Thus, finite-shot fluctuations decrease with the number
of measurements.
As noted in \cite{Hu2023}, QML theory commonly adopts the
idealized limit $S\to\infty$, under which exact expectation
values are used.
The present work follows this ideal-value formulation,
whereas finite $S$ introduces measurement sampling
fluctuations.
The measurement operator $\cM(t)$ above is assumed to be
specified and does not imply direct knowledge or physical
realization of the unknown population measurement profile
$\cM_0$ introduced in the statistical setting.

% -----------------------------------------------------------
\subsection{Hybrid quantum--classical kernel implementation}
\label{sec:hybrid quantum classical implementation}
% -----------------------------------------------------------

The RKHS equivalence established in
\cref{sec:Training functional quantum models}
provides an alternative implementation in terms of
the induced quantum kernel, without requiring direct
physical realization of $\cM_0$.
For realized inputs $\bmx,\bmx'\in\cX$ and fixed
$t\in\cT$,
\begin{equation}
\kappa_n((\bmx,t),(\bmx',t))
=
\left|
\left\langle 0^{\otimes n}
\middle|
U_n(\bmx(t))^\dagger U_n(\bmx'(t))
\middle|
0^{\otimes n}
\right\rangle
\right|^2.
\label{kernel overlap circuit}
\end{equation}
Starting from $|0^{\otimes n}\rangle$, applying
$U_n(\bmx'(t))$ followed by $U_n(\bmx(t))^\dagger$
produces
\begin{equation}
|\chi_{\bmx,\bmx'}^{(n)}(t)\rangle
=
U_n(\bmx(t))^\dagger U_n(\bmx'(t))
|0^{\otimes n}\rangle.
\end{equation}
Define the projector associated with the all-zero
computational-basis outcome by
\begin{equation}
P_{0^n}
=
|0^{\otimes n}\rangle\langle0^{\otimes n}|.
\end{equation}
Let $B_s^{(n)}(\bmx,\bmx';t)\in\{0,1\}^n$
denote the bit string obtained in the $s$-th
computational-basis measurement after applying
$U_n(\bmx'(t))$ followed by $U_n(\bmx(t))^\dagger$
to $|0^{\otimes n}\rangle$.
A computational-basis measurement has projectors
$P_z=|z\rangle\langle z|$, $z\in\{0,1\}^n$.
Therefore, by the Born rule,
\begin{equation}
\begin{aligned}
\bbP\{B_s^{(n)}(\bmx,\bmx';t)=0^n\}
&=
\langle
\chi_{\bmx,\bmx'}^{(n)}(t)
|
P_{0^n}
|
\chi_{\bmx,\bmx'}^{(n)}(t)
\rangle
\\
&=
\left|
\left\langle 0^{\otimes n}
\middle|
U_n(\bmx(t))^\dagger U_n(\bmx'(t))
\middle|
0^{\otimes n}
\right\rangle
\right|^2
\\
&=
\kappa_n((\bmx,t),(\bmx',t)).
\end{aligned}
\label{all zero probability}
\end{equation}
Define the indicator of the all-zero measurement result by
\begin{equation}
I_s^{(n)}(\bmx,\bmx';t)
=
\mathbf{1}\!\left\{
B_s^{(n)}(\bmx,\bmx';t)=0^n
\right\}.
\label{kernel indicator}
\end{equation}
By \eqref{all zero probability},
\begin{equation}
I_s^{(n)}(\bmx,\bmx';t)
\sim
\operatorname{Bernoulli}\!\left(
\kappa_n((\bmx,t),(\bmx',t))
\right).
\label{kernel Bernoulli measurement}
\end{equation}
For $S$ independent shots, the pointwise kernel estimator is
\begin{equation}
\hat\kappa_{n,S}((\bmx,t),(\bmx',t))
=
\frac{1}{S}\sum_{s=1}^S
I_s^{(n)}(\bmx,\bmx';t).
\label{shot pointwise kernel}
\end{equation}

For quadrature points $t_1,\ldots,t_L$ with weights
$w_1,\ldots,w_L$, a finite-shot approximation to the
functional quantum kernel is
\begin{equation}\label{finite shot functional kernel}
\hat K_{n,L,S}(\bmx,\bmx')
=
\sum_{r=1}^L w_r
\hat\kappa_{n,S}((\bmx,t_r),(\bmx',t_r)).
\end{equation}
In the following stability calculation, the weights
are nonnegative and sum to $W=|\cT|$.
Here, $L$ controls the numerical approximation of the
functional integral, whereas $S$ controls the
finite-shot measurement accuracy.

For an observed training sample
$\{(\bmX_i,Y_i)\}_{i=1}^M$, the values $\bmX_i(t_r)$
are available as classical inputs to the encoding
circuits. Conditionally on the realized training
inputs, these values are treated as fixed, and the
remaining randomness in the pointwise kernel
estimates arises from the measurement shots.
For each pair $(\bmX_i,\bmX_j)$ and quadrature point
$t_r$, write
\begin{equation}\label{shot time point kernel}
\hat\kappa_{ij,r}
:=
\hat\kappa_{n,S}((\bmX_i,t_r),(\bmX_j,t_r))
=
\frac{1}{S}\sum_{s=1}^S
I_s^{(n)}(\bmX_i,\bmX_j;t_r).
\end{equation}
Estimate each unordered training pair once and copy
its result to the transposed entry. The diagonal
is exactly $W$ for the ideal pure-state circuits.
We retain the quadrature size $L$ and shot count $S$
in the notation for the estimated Gram matrix.
The resulting symmetric, finite-shot Gram matrix is
\begin{equation}\label{finite shot Gram}
\begin{aligned}
(\hat G_{L,S})_{ij}=(\hat G_{L,S})_{ji}
&=\sum_{r=1}^L w_r\hat\kappa_{ij,r}
\quad(i<j),\\
(\hat G_{L,S})_{ii}&=W.
\end{aligned}
\end{equation}
Even though the exact quadrature Gram matrix is
positive semidefinite for $w_r\ge0$, independent
entrywise shot estimates need not preserve this
property. 
Thus, the ideal-kernel RKHS results cannot
be applied directly to $\hat G_{L,S}$.
The exact quadrature Gram matrix is positive
semidefinite when $w_r\geq 0$. However, estimating
its entries with separate finite-shot measurements
can produce a matrix $\hat G_{L,S}$ with negative
eigenvalues. To obtain a positive semidefinite
matrix for ridge fitting, write the eigendecomposition
$\hat G_{L,S}=V\operatorname{diag}(d_1,\ldots,d_M)V^\top$, where $V$ is an orthogonal matrix,
and replace each negative eigenvalue by zero:
\[
\tilde G_{L,S}
=
V\operatorname{diag}
\bigl(\max\{d_1,0\},\ldots,\max\{d_M,0\}\bigr)V^\top.
\]
This gives the positive semidefinite matrix closest
to $\hat G_{L,S}$ in Frobenius norm. We use $\tilde G_{L,S}$
in place of $\hat G_{L,S}$ for finite-shot ridge fitting.

For a fixed test input $\bmx_*$, write $G$ for
the ideal $M\times M$ kernel Gram
matrix and $k_*$ for its test--training kernel
vector, with
$G_{ij}=K_n(\bmX_i,\bmX_j)$ and
$(k_*)_i=K_n(\bmX_i,\bmx_*)$.
Their exact $L$-point quadrature counterparts are
\begin{align*}
(G_L)_{ij}
&=\sum_{r=1}^L w_r
\kappa_n((\bmX_i,t_r),(\bmX_j,t_r)),\\
(k_{L,*})_i
&=\sum_{r=1}^L w_r
\kappa_n((\bmX_i,t_r),(\bmx_*,t_r)).
\end{align*}
Thus $G,k_*$ use the exact functional integral,
whereas $G_L,k_{L,*}$ use quadrature with exact
pointwise kernel values. Define the maximum
absolute quadrature error by
\begin{equation}\label{eq:shot-quadrature-error}
\begin{aligned}
\varepsilon_L=\max\!\bigl\{&
\max_{i,j}|(G_L-G)_{ij}|,\\
&\max_i|(k_{L,*}-k_*)_i|\bigr\}.
\end{aligned}
\end{equation}
The finite-shot estimate of $k_{L,*}$, denoted by
$\hat k_{L,S,*}$, has entries
\[
(\hat k_{L,S,*})_i
=\sum_{r=1}^L w_r
\hat\kappa_{n,S}((\bmX_i,t_r),(\bmx_*,t_r)).
\]
Let $\bm{1}\in\mathbb{R}^M$ denote the vector of
ones, and let
\[
H=I-\frac{\bm{1}\bm{1}^{\top}}{M},
\qquad
\bar Y=M^{-1}\sum_{i=1}^M Y_i,
\]
\[
y_c=H(Y_1,\ldots,Y_M)^{\top}.
\]
For $\lambda>0$, define the ideal and
finite-shot ridge coefficients by
\begin{equation}\label{eq:shot-ridge-coefficients}
\begin{aligned}
\alpha&=(HGH+M\lambda I)^{-1}y_c,\\
\tilde\alpha_{L,S}
&=(H\tilde G_{L,S} H+M\lambda I)^{-1}y_c,
\end{aligned}
\end{equation}
where $I$ is the $M\times M$ identity matrix.
The corresponding intercept-adjusted predictions are
\begin{equation}\label{eq:shot-intercept-predictions}
\begin{aligned}
\hat y_*
&=\bar Y+(k_*-G\mathbf1/M)^\top\alpha,\\
\tilde y_{L,S,*}
&=\bar Y+(\hat k_{L,S,*}-\tilde G_{L,S}\mathbf1/M)^\top
\tilde\alpha_{L,S}.
\end{aligned}
\end{equation}

\begin{proposition}[Finite-shot ridge stability]
\label{prop:finite-shot-stability}
Fix the training data, $\bmx_*$, $n$, and
$\lambda>0$, and use the notation above.
Suppose that each off-diagonal training pair and
each test--training pair uses $S$ independent
Bernoulli shots at every quadrature point,
independently across the quadrature points.
For $0<\delta<1$, set $N=M(M+1)/2$ and
\begin{equation}\label{eq:shot-concentration-radius}
d_{L,S,\delta}
=\varepsilon_L+
\left(\sum_{r=1}^Lw_r^2\right)^{1/2}
\sqrt{\frac{\log(2N/\delta)}{2S}}.
\end{equation}
Then, conditional on the data and $\bmx_*$,
with probability at least $1-\delta$ over the
measurement shots,
\begin{equation}\label{eq:shot-prediction-bound}
|\tilde y_{L,S,*}-\hat y_*|
\le\frac{\|y_c\|}{\sqrt M}
\left(\frac{2d_{L,S,\delta}}{\lambda}
+\frac{W d_{L,S,\delta}}{\lambda^2}\right).
\end{equation}
\end{proposition}

The bound allows arbitrary quadrature error
$\varepsilon_L$; the reported experiments use
ideal overlaps rather than sampled shots.

The probability statement is conditional on the fixed training data and a single fixed test input. It does not by itself establish a population prediction-risk rate for the finite-shot procedure. Without additional regularity of the inputs and encoding, no deterministic quadrature convergence rate is asserted.

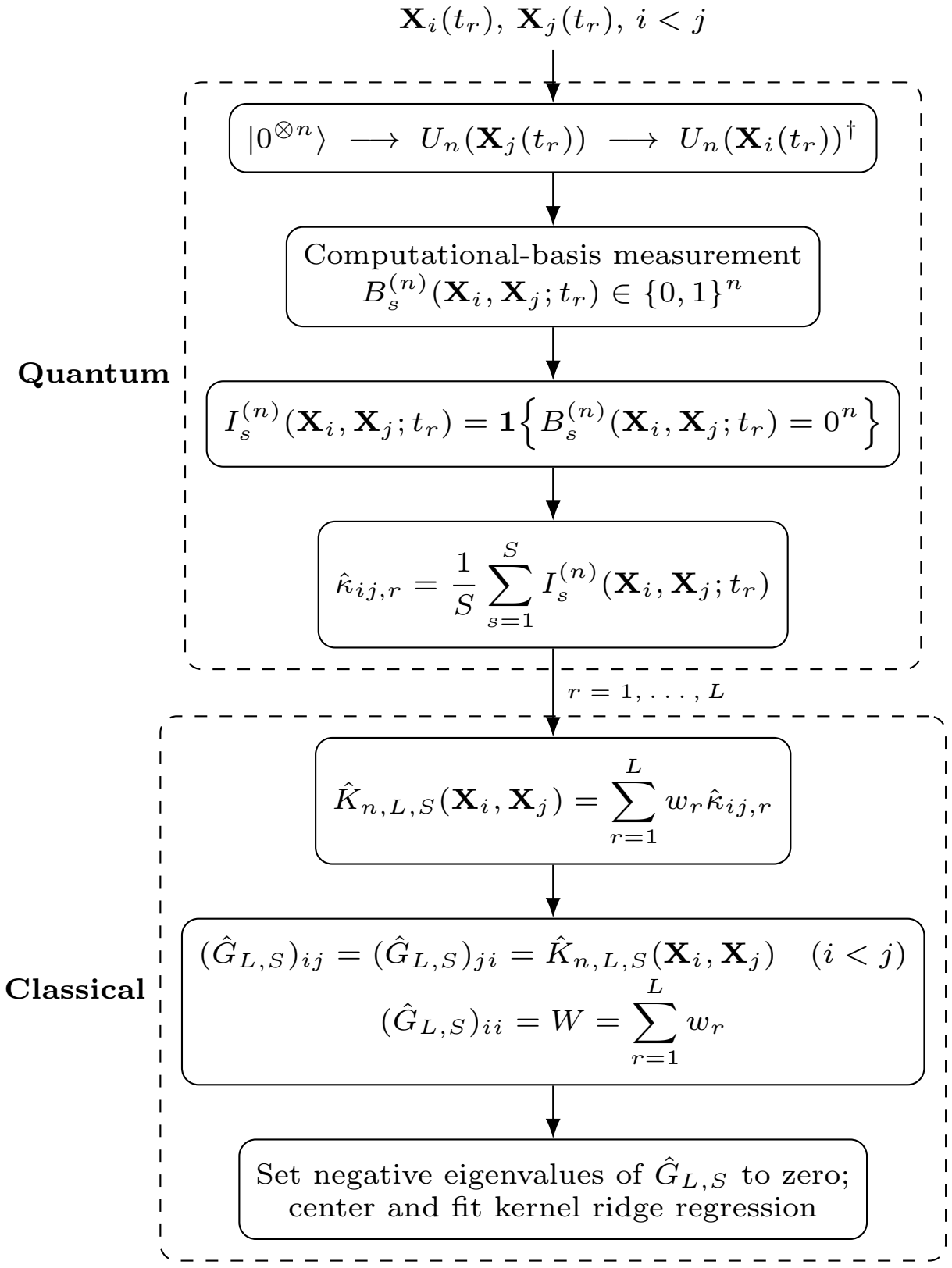
\begin{figure}[t]
\centering
\begin{tikzpicture}[
    >=Latex,
    node distance=0.45cm,
    every node/.style={font=\scriptsize},
    box/.style={
        draw,
        rounded corners,
        align=center,
        inner sep=4pt
    }
]

% Input: one unordered off-diagonal training pair
\node[align=center] (input)
{$\bmX_i(t_r),\,\bmX_j(t_r)$, $i<j$};

% Quantum part
\node[box, below=of input] (circuit)
{$|0^{\otimes n}\rangle
\;\longrightarrow\;
U_n(\bmX_j(t_r))
\;\longrightarrow\;
U_n(\bmX_i(t_r))^\dagger$};

\node[box, below=of circuit] (measure)
{Computational-basis measurement\\
$B_s^{(n)}(\bmX_i,\bmX_j;t_r)\in\{0,1\}^n$};

\node[box, below=of measure] (indicator)
{$\displaystyle
I_s^{(n)}(\bmX_i,\bmX_j;t_r)
=
\mathbf{1}\!
\left\{
B_s^{(n)}(\bmX_i,\bmX_j;t_r)=0^n
\right\}$};

\node[box, below=of indicator] (kappa)
{$\displaystyle
\hat\kappa_{ij,r}
=
\frac{1}{S}\sum_{s=1}^{S}
I_s^{(n)}(\bmX_i,\bmX_j;t_r)$};

\draw[->] (input) -- (circuit);
\draw[->] (circuit) -- (measure);
\draw[->] (measure) -- (indicator);
\draw[->] (indicator) -- (kappa);

\node[
    draw,
    dashed,
    rounded corners,
    fit=(circuit)(measure)(indicator)(kappa),
    inner sep=5pt,
    label={[font=\scriptsize]left:\textbf{Quantum}}
] {};

% Classical part
\node[box, below=0.75cm of kappa] (kernel)
{$\displaystyle
\hat K_{n,L,S}(\bmX_i,\bmX_j)
=
\sum_{r=1}^{L}w_r\hat\kappa_{ij,r}$};

\node[box, below=of kernel] (gram)
{$\displaystyle
(\hat G_{L,S})_{ij}
=
(\hat G_{L,S})_{ji}
=
\hat K_{n,L,S}(\bmX_i,\bmX_j)
\quad (i<j)$\\
$\displaystyle
(\hat G_{L,S})_{ii}=W=\sum_{r=1}^{L}w_r$};

\node[box, below=of gram] (regression)
{Set negative eigenvalues of $\hat G_{L,S}$ to zero;\\
center and fit kernel ridge regression};

\draw[->] (kappa) --
node[right, font=\tiny] {$r=1,\ldots,L$}
(kernel);

\draw[->] (kernel) -- (gram);
\draw[->] (gram) -- (regression);

\node[
    draw,
    dashed,
    rounded corners,
    fit=(kernel)(gram)(regression),
    inner sep=5pt,
    label={[font=\scriptsize]left:\textbf{Classical}}
] {};

\end{tikzpicture}

\caption{
Hybrid quantum--classical implementation of the functional quantum
kernel. For each unordered off-diagonal training pair
$(\bmX_i,\bmX_j)$ and quadrature point $t_r$, repeated
computational-basis measurements yield the all-zero indicators
$I_s^{(n)}$. Their average estimates the pointwise kernel.
Quadrature and symmetric Gram construction are performed
classically; the diagonal is set to $W$ without measurement.
Negative eigenvalues are then set to zero before ridge fitting.
}
\label{fig:hybrid-implementation}
\end{figure}

The hybrid scheme in \cref{fig:hybrid-implementation} illustrates a measurement-based quantum realization of the proposed kernel construction.
The displayed phase-scaled spectra and prediction
risks use ideal pointwise state overlaps and exact
interval integration. The measurement-profile
integral over each retained interval and the
zero-input remainder is analytic.
These block calculations avoid constructing the
full $n$-qubit density matrix.

% -----------------------------------------------------------
\section{Concluding remarks}\label{sec:Concluding remarks}
% -----------------------------------------------------------
% -----------------------------------------------------------

In this paper, we proposed a functional quantum-kernel regression framework for functional inputs. 
We introduced quantum encodings that map functional inputs into quantum states and defined the corresponding functional quantum kernels. 
The induced kernels were then used to construct RKHS representations, in which statistical estimation is carried out through finite kernel expansions of the estimators. 
Our framework combines pointwise quantum encodings of
functional inputs with operator-valued measurement profiles
and a statistical regression model with random output noise.

Under uniform spectral and fourth-moment assumptions,
we established prediction-risk upper and minimax
lower bounds in probability, expressed in terms of
the sample size $M$ and a qubit-dependent covariance
scale.
An independent-interval input distribution with coordinate
correlations $\varrho^{|j-\ell|}$ verifies both
assumptions uniformly for the original fixed-strength
E1 and E2 encodings and yields the classical polynomial
minimax rate with $a_n=1$ for that constructed
input distribution. The synthetic numerical study
instead uses phase-scaled encodings; the real-data
analysis uses the fixed-strength encodings without
asserting (A1) for the bike-sharing inputs.
For these original block encodings, we derived nonconstant large-$n$
kernel limits and positive limiting covariance traces
under nondegenerate input distributions.
For the phase-scaled E1 and E2 encodings with
$t_n=(2\sqrt n)^{-1}$ and the same input distribution,
we prove (A1)--(A2) uniformly with $a_n=1/n$.
This gives the minimax order $n^{-1/3}M^{-2/3}$
when $r=1$ and $M/n\to\infty$. The displayed
phase-scaled spectra illustrate the shrinking
covariance scale. In the 100-repetition experiment,
E1 has lower mean centered risk than Gaussian
on 45 of 45 tested parameter combinations for
its own target, and E2 on 41 of 45. For some
configurations, however, an intercept-only
benchmark has still lower risk. At $M=400$ and $n=16$,
both encoded methods also have lower mean centered risk
than FPCR on their respective targets at all three
correlation settings (see Supplementary Material).
Because the
signal and the target vary with $n$, falling
absolute risk does not by itself establish an
improvement from increasing the qubit number
or a computational quantum advantage.

For the Seoul Bike Sharing Demand data, the
fixed-strength E1 encoding achieves the lowest
pooled five-fold out-of-fold error among the tested
methods at $n=16$, with $\sqrt{\rm MSPE}=3044.7$
versus $3260.2$ for Gaussian FKRR. The observed
errors decrease across the tested qubit counts
for both E1 and E2 on this fixed prediction task.
This empirical comparison concerns one dataset
and does not establish a general predictive or
computational quantum advantage.

Several directions remain for future research.
The fixed block size used in the spectral
construction permits exact classical kernel evaluation
using blocks of at most four qubits.
Extensions with growing block sizes or interactions
between blocks would require a separate analysis
of their statistical and computational properties.

Second, the present paper focuses on pure-state representations.
A natural extension is to consider general mixed-state density operators. 
Such an extension would provide a more realistic framework for quantum feature representations affected by noise, decoherence, or imperfect state preparation.
It would also be interesting to study how mixed-state representations change the spectral properties of the induced functional quantum kernel and the resulting prediction risk.

Finally, another possible direction is to consider an errors-in-variables setting, where the functional inputs are observed with noise before being encoded into quantum states. 
This would allow the framework to study how input noise propagates through the functional quantum kernel and affects the resulting prediction risk.
% -----------------------------------------------------------
\section{Data Availability}
% -----------------------------------------------------------
% -----------------------------------------------------------
The real-data analysis in this work used the Seoul Bike Sharing Demand dataset, which is publicly available from the UCI Machine Learning Repository at
\url{https://archive.ics.uci.edu/dataset/560/seoul+bike+sharing+demand}.

\begin{acknowledgments}
%Kyujin Lee's research was supported by [grant information].
%Jisu Kim's research was supported by [grant information].
This work was supported in part by grants from the National Research Foundation of Korea funded by the Korean government (MSIT) (No. RS-2024-00353398).
\end{acknowledgments}

\FloatBarrier
%-----------------------------------------------------------

\bibliography{reference}

\clearpage
\onecolumngrid

\begin{center}
    {\large\bfseries
    Supplemental Material for
    ``Quantum Kernel Methods for Functional Data''}

    \vspace{0.8em}

    Kyujin Lee and Jisu Kim

    \vspace{0.3em}

    {\small
    Department of Statistics, Seoul National University,\\
    Seoul 08826, Republic of Korea}
\end{center}

\vspace{1.5em}

% Numbering for Supplemental Material
\counterwithout{equation}{section}
\renewcommand{\theequation}{S.\arabic{equation}}
\renewcommand{\thesection}{S.\arabic{section}}
\renewcommand{\thelemma}{S.\arabic{lemma}}
\renewcommand{\theproposition}{S.\arabic{proposition}}
\renewcommand{\theremark}{S.\arabic{remark}}
\renewcommand{\thetheorem}{S.\arabic{theorem}}
\renewcommand{\thetable}{S.\arabic{table}}
\renewcommand{\thefigure}{S.\arabic{figure}}

\setcounter{section}{0}
\setcounter{remark}{0}
\setcounter{equation}{0}
\setcounter{table}{0}
\setcounter{figure}{0}
% Supplemental counters restart; use distinct PDF hyperlink destinations.
\renewcommand{\theHsection}{S.\arabic{section}}
\renewcommand{\theHequation}{S.\arabic{equation}}
\renewcommand{\theHfigure}{S.\arabic{figure}}
\renewcommand{\theHtable}{S.\arabic{table}}
\renewcommand{\theHremark}{S.\arabic{remark}}

\section*{Notation used in the proofs}
% -----------------------------------------------------------
% -----------------------------------------------------------

For $x\in\mathbb R$, the floor and ceiling functions
are defined by
\[
\begin{aligned}
\lfloor x\rfloor
&:=\max\{m\in\mathbb Z:m\le x\},\\
\lceil x\rceil
&:=\min\{m\in\mathbb Z:m\ge x\}.
\end{aligned}
\]
For a Hermitian matrix or a bounded self-adjoint
operator $A$, we write $A\succeq0$ to mean that
$A$ is positive semidefinite, that is,
$\langle Av,v\rangle\ge0$ for every $v$
in the underlying Hilbert space.
For a positive semidefinite compact operator $A$,
let $\lambda_{\max}(A)$ denote its largest eigenvalue.
For nonnegative quantities $a$ and $b$, we write
$a\lesssim b$ if $a\le Cb$ for some constant $C>0$
independent of the sample size $M$, the number of
qubits $n$, and the regularization parameter $\lambda$,
unless otherwise stated.

\noindent\textbf{Measurability of the encoded feature.}
For a bounded Borel function $\mathfrak f:\bbR^p\to\bbR$,
define the superposition map
$\mathscr S_{\mathfrak f}:L_2^p(\cT)\to L_2(\cT)$ by
$\mathscr S_{\mathfrak f}(\bmx)
=[t\mapsto\mathfrak f(\bmx(t))]$.
If $\mathfrak f$ is bounded and continuous,
$\bmx_i\to\bmx$ in $L_2$ implies convergence
in measure of the inputs and of their compositions.
Uniform boundedness and $|\cT|<\infty$ then imply
\[
\|\mathscr S_{\mathfrak f}(\bmx_i)
-\mathscr S_{\mathfrak f}(\bmx)\|_2\to0.
\]
Thus, $\mathscr S_{\mathfrak f}$ is continuous for
bounded continuous $\mathfrak f$.

The collection of bounded Borel functions
$\mathfrak f$ for which $\mathscr S_{\mathfrak f}$
is Borel is a vector space containing the algebra
of bounded continuous functions.
To verify closure under uniformly bounded monotone
limits, let $\{\mathfrak f_i\}_{i\ge1}$ be a sequence
in this collection that converges pointwise
monotonically to $\mathfrak f$, and suppose that
\[
\sup_{i\ge1}\sup_{\mathbf v\in\bbR^p}
|\mathfrak f_i(\mathbf v)|\le B<\infty.
\]
Here, the input $\bmx$ is fixed while the functions
$\mathfrak f_i$ vary.
For each $\bmx\in L_2^p(\cT)$,
dominated convergence gives
\[
\begin{aligned}
&\|\mathscr S_{\mathfrak f_i}(\bmx)
-\mathscr S_{\mathfrak f}(\bmx)\|_2^2\\
&\quad=
\int_{\cT}
|\mathfrak f_i(\bmx(t))-\mathfrak f(\bmx(t))|^2
\,dt
\longrightarrow0,
\end{aligned}
\]
since the integrand converges to zero almost
everywhere and is bounded by $4B^2$.
Hence, $\mathscr S_{\mathfrak f}$ is Borel as
a pointwise limit of Borel maps into $L_2(\cT)$.
The collection is therefore closed under uniformly
bounded monotone limits.

The functional monotone-class theorem states that
such a vector space contains every bounded function
measurable for the sigma-field generated by that algebra.
On $\bbR^p$, this is the Borel sigma-field.
Hence, $\mathscr S_{\mathfrak f}$ is Borel for every
bounded Borel $\mathfrak f$.
Apply this to the real and imaginary matrix entries of
\[
\mathbf v\longmapsto
U(\mathbf v)|\psi_0\rangle\langle\psi_0|
U(\mathbf v)^\dagger.
\]
These entries are bounded Borel functions.
The finite collection of entrywise superposition maps
proves that $\bmx\mapsto\Phi_\bmx$ is Borel into
the separable Hilbert space $\cG$.
Therefore, $\Phi_\bmX$ is strongly measurable.
Since
\[
\bbE\|\Phi_\bmX^{(n)}\|_{\cG_n}^2=|\cT|,
\]
its Bochner mean and covariance are well defined;
bounded linear maps commute with these integrals.

\section{Proofs of Theorems} \label{sec:proof of Theorems}
% -----------------------------------------------------------
% -----------------------------------------------------------

For the proof of \cref{thm:RKHS_equivalence2}, define the dense feature span
\begin{equation}\label{cH_Phi,0}
\cH_{\Phi,0}=\operatorname{span}_\bbR\{\Phi_\bmx:\bmx\in\cX\}.
\end{equation}

% -----------------------------------------------------------
\subsection{\bf Proof of \cref{thm:RKHS_equivalence2}}\label{sec:proof_RKHS_equivalence2}

We first consider $\Psi$ on $\cH_{\Phi,0}$, where its image is a finite kernel expansion in $\cH_{K,0}$. We then extend it by continuity and verify that the extension agrees with the pointwise formula in \eqref{Psi_map}. Linearity of this formula follows from
\begin{equation}\label{linearity}
\begin{aligned}
\bigl(\Psi(c_1\cM+c_2{\cM}^{'})\bigr)(\bmx)
&=
\langle \Phi_\bmx, c_1\cM+c_2{\cM}^{'}\rangle_\cG\\
&=
c_1\langle \Phi_\bmx,\cM\rangle_{\cG}+c_2\langle \Phi_\bmx,{\cM}^{'}\rangle_\cG\\
&=
\bigl(c_1\Psi \cM+c_2\Psi {\cM}^{'}\bigr)(\bmx)
\end{aligned}
\end{equation}
for any $\cM,{\cM}^{'} \in \cH_\Phi$, $c_1,c_2 \in \bbR$, and $\bmx \in\cX$.

Next, we show that $\Psi$ is isometric. 
We take $\tilde{\cM},\tilde{{\cM}}^{'} \in \cH_{\Phi,0}$ of the form
\begin{equation*}
\tilde{\cM}=\sum_{i=1}^M \alpha_i \Phi_{\bmx_i},
\qquad
\tilde{{\cM}}^{'}=\sum_{j=1}^{M'} \beta_j \Phi_{\bmx_j},
\end{equation*}
where $\alpha_i,\beta_j \in \bbR$ and $M,M'\in\bbN$.
Then,
\begin{equation*}
(\Psi \tilde{\cM})(\cdot)=\sum_{i=1}^M \alpha_i K(\bmx_i,\cdot),
\qquad
(\Psi \tilde{{\cM}}^{'})(\cdot)=\sum_{j=1}^{M'} \beta_j K(\bmx_j,\cdot).
\end{equation*}
Note that
\begin{equation}\label{isometry_equation}
\begin{aligned}
\langle \Psi \tilde{\cM},\Psi \tilde{{\cM}}^{'}\rangle_{\cH_K}
&=
\left\langle
\sum_{i=1}^M \alpha_i K(\bmx_i,\cdot),
\sum_{j=1}^{M'} \beta_j K(\bmx_j,\cdot)
\right\rangle_{\cH_K} \\
&=
\sum_{i=1}^M\sum_{j=1}^{M'} \alpha_i\beta_j K(\bmx_i,\bmx_j)\\
&=\sum_{i=1}^M\sum_{j=1}^{M'} \alpha_i\beta_j \langle \Phi_{\bmx_i}, \Phi_{\bmx_j}\rangle_{\cG}\\
&=
\left\langle
\sum_{i=1}^M \alpha_i \Phi_{\bmx_i},
\sum_{j=1}^{M'} \beta_j \Phi_{\bmx_j}
\right\rangle_\cG \\
&=
\langle \tilde{\cM},\tilde{{\cM}}^{'}\rangle_\cG.
\end{aligned}
\end{equation}
This implies that $\Psi$ is isometric on $\cH_{\Phi,0}$, i.e.,
\begin{equation}\label{isometry_on_cH_Phi,0}
\|\Psi \tilde{\cM}\|_{\cH_K}=\|\tilde{\cM}\|_\cG
\qquad \text{for all } \tilde{\cM}\in \cH_{\Phi,0}.
\end{equation}
Let $\cM,{\cM}^{'}\in \cH_\Phi$. 
Since $\cH_{\Phi,0}$ is dense in $\cH_\Phi$, there exist sequences
$\{{\cM}_m\}_{m\ge 1},\{\cM_m^{'}\}_{m\ge 1}\subset \cH_{\Phi,0}$ such that
\begin{equation*}
\|{\cM}_m-\cM\|_\cG\to 0,\qquad \|\cM_m^{'}-{\cM}^{'}\|_\cG\to 0 \qquad \text{ as } m\to\infty.
\end{equation*}
Also, it holds that
\begin{equation}\label{sequence_equation}
\langle \Psi {\cM}_m,\Psi \cM_m^{'}\rangle_{\cH_K}=\langle \cM_m, \cM_m^{'}\rangle_\cG
\end{equation}
for each $m\in\bbN$ by \eqref{isometry_equation}.
Since $\Psi$ is isometric on $\cH_{\Phi,0}$, we substitute $\tilde{\cM}={\cM}_r-{\cM}_s\in\cH_{\Phi,0}$ in \eqref{isometry_on_cH_Phi,0}, yielding
\begin{equation}\label{Cauchy_equation}
\|\Psi {\cM}_r-\Psi {\cM}_s\|_{\cH_K}=\|{\cM}_r-{\cM}_s\|_\cG
\end{equation}
for $r,s\in\bbN$.
Since $\{\Psi\cM_m\}$ is Cauchy in $\cH_K$, there exists $h\in\cH_K$ such that
\begin{equation*}
\|\Psi\cM_m-h\|_{\cH_K}\to0.
\end{equation*}
By the reproducing property, this implies $(\Psi\cM_m)(\bmx)\to h(\bmx)$ for every $\bmx\in\cX$.
On the other hand, since $\cM_m\to\cM$ in $\cG$,
\begin{equation*}
(\Psi\cM_m)(\bmx)=\langle\Phi_\bmx,\cM_m\rangle_{\cG}
\to
\langle\Phi_\bmx,\cM\rangle_{\cG}=(\Psi\cM)(\bmx).
\end{equation*}
Hence $h(\bmx)=(\Psi\cM)(\bmx)$ for all $\bmx\in\cX$, and therefore $\Psi\cM=h\in\cH_K$.
In particular,
\begin{equation}\label{limit_equation1}
\|\Psi\cM_m-\Psi\cM\|_{\cH_K}\to0.
\end{equation}
The same argument gives
\begin{equation}\label{limit_equation2}
\|\Psi\cM_m^{'}-\Psi\cM^{'}\|_{\cH_K}\to0.
\end{equation}
Using \eqref{sequence_equation} and taking limits, we obtain
\begin{equation*}
\langle \Psi\cM,\Psi\cM^{'}\rangle_{\cH_K}
=
\lim_{m\to\infty}
\langle \Psi\cM_m,\Psi\cM_m^{'}\rangle_{\cH_K}
=
\lim_{m\to\infty}
\langle \cM_m,\cM_m^{'}\rangle_{\cG}
=
\langle \cM,\cM^{'}\rangle_{\cG}.
\end{equation*}
Thus, $\Psi$ is isometric on $\cH_\Phi$.

Next, we show that $\Psi$ is surjective. 
We observe that for each $\bmx \in \cX$,
\begin{equation*}
(\Psi \Phi_\bmx)(\bmx')=\langle \Phi_{\bmx'},\Phi_\bmx\rangle_\cG=K(\bmx', \bmx)=K(\bmx, \bmx'),
\qquad \bmx'\in\cX.
\end{equation*}
Then, we can write 
\begin{equation}
\Psi(\Phi_\bmx)=K(\bmx,\cdot), \qquad \bmx\in\cX.
\end{equation}
This implies $\cH_{K,0}=\operatorname{span}_\bbR\{K(\bmx,\cdot):\bmx\in\cX\}\subset \operatorname{Ran}(\Psi)$.
Since $\cH_{K,0}$ is dense in $\cH_K$ by definition, $\operatorname{Ran}(\Psi)$ is dense in $\cH_K$.
Moreover, since
\(\Psi\) is an isometry and \(\mathcal H_\Phi\) is complete,
\(\operatorname{Ran}(\Psi)\) is complete, and hence closed in \(\mathcal H_K\).
Thus,
\[
\operatorname{Ran}(\Psi)=\mathcal H_K,
\]
so \(\Psi\) is surjective.

Since $\Psi$ is an isometry, it is injective. 
Together with surjectivity, this shows that $\Psi$ is bijective.
The two representation statements follow immediately from the bijectivity of $\Psi$.
\qed
% ----------------------------------------------------------
\subsection{\bf Proof of \cref{thm:minimax upper bound}}\label{sec:proof of minimax upper bound }

The proof builds on the arguments developed in \cite{CaiYuan2012,GuoLiHsing2024}, adapted to the present $n$-dependent functional quantum-kernel setting.
The main modifications arise from the dependence of the covariance operators and their spectra on the number of qubits $n$.
We let 
\begin{equation}\label{independent expectation}
\bbE^*:=\bbE\bigl(\cdot \mid \{(\bmX_m,Y_m)\}_{m=1}^M\bigr),
\end{equation}
i.e., $\bbE^*$ denotes expectation with respect to $\bmX^*$, where $\bmX^*$ is independent of the sample $\{(\bmX_m,Y_m)\}_{m=1}^M$.
Since $\cM_{0,n}$ may lie in $\cG_{{\rm Herm},n}$, set
$\Delta_{\lambda,n}:=\hat{\cM}_{\lambda,n}-P_{\Phi,n}\cM_{0,n}
\in\cH_{\Phi,n}$. Orthogonality gives
$\langle\Phi_{\bmX^*}^{(n)}-\mu_{\Phi,n},
\hat{\cM}_{\lambda,n}-\cM_{0,n}\rangle_{\cG_n}
=\langle\Phi_{\bmX^*}^{(n)}-\mu_{\Phi,n},
\Delta_{\lambda,n}\rangle_{\cG_n}$.
Thus the prediction risk can be written as
\begin{equation}\label{prediction_risk1_operator_version}
\begin{aligned}
\cE_n(\hat{\cM}_{\lambda,n})
&=\bbE^*\bigl[
\langle\Phi_{\bmX^*}^{(n)}-\mu_{\Phi,n},
\Delta_{\lambda,n}\rangle_{\cG_n}^2\bigr]\\
&=\langle C_{\Phi,n}\Delta_{\lambda,n},
\Delta_{\lambda,n}\rangle_{\cG_n}\\
&=\|C_{\Phi,n}^{1/2}\Delta_{\lambda,n}\|_{\cG_n}^2\\
&=\|\Psi_n C_{\Phi,n}^{1/2}\Delta_{\lambda,n}\|_{\cH_{K,n}}^2\\
&=\|C_{K,n}^{1/2}\Psi_n\Delta_{\lambda,n}\|_{\cH_{K,n}}^2\\
&=\|C_{K,n}^{1/2}(\hat{f}_{\lambda,n} -f_{0,n})\|_{\cH_{K,n}}^2.
\end{aligned}
\end{equation}

To distinguish the centered loss from full excess prediction error, write
\[
\begin{aligned}
\hat m_n(\bmx)
&=\hat\alpha_{0,\lambda,n}
+\langle\Phi_\bmx^{(n)},\hat\cM_{\lambda,n}\rangle_{\cG_n},\\
m_{0,n}(\bmx)
&=\alpha_0+\langle\Phi_\bmx^{(n)},\cM_{0,n}\rangle_{\cG_n},\\
b_{\lambda,n}
&=\bar\varepsilon-
\langle\bar\Phi_\bmX^{(n)}-\mu_{\Phi,n},\Delta_{\lambda,n}\rangle_{\cG_n}.
\end{aligned}
\]
The intercept formula and the sample regression identity give
\[
\hat m_n(\bmX^*)-m_{0,n}(\bmX^*)
=\langle\Phi_{\bmX^*}^{(n)}-\mu_{\Phi,n},\Delta_{\lambda,n}\rangle_{\cG_n}
+b_{\lambda,n}.
\]
The first term has conditional test-input mean zero. Squaring and integrating over $\bmX^*$ yields
\begin{equation}\label{eq:full-risk-centered-decomposition}
\bbE^*\{\hat m_n(\bmX^*)-m_{0,n}(\bmX^*)\}^2
=\cE_n(\hat\cM_{\lambda,n})+b_{\lambda,n}^2.
\end{equation}
The theorem below controls the first term; no rate for the additional intercept-offset term is inferred from this identity alone.

Throughout  the proof of \cref{thm:minimax upper bound}, we use the equality 
\begin{equation*}
\cE_n(\hat{\cM}_{\lambda,n})=\|C_{K,n}^{1/2}(\hat{f}_{\lambda,n} -f_{0,n})\|_{\cH_{K,n}}^2.
\end{equation*}
Recall that 
\begin{equation*}
\hat f_{\lambda,n}=(\hat C_{K,n}+\lambda I_{{\cH}_{K,n}})^{-1}(\hat C_{K,n} f_{0,n}+\hat g_{K,n}),
\end{equation*}
as established in \eqref{hat_f_lambda} of \cref{prop:Optimal solutions on cH_Phi and cH_K}.
Similarly, define
\begin{equation}\label{f_lambda}
f_{\lambda,n}:=(C_{K,n}+\lambda I_{\cH_{K,n}})^{-1}C_{K,n} f_{0,n}.
\end{equation}
For the proof of \cref{thm:minimax upper bound}, we state some lemmas below.
%---------------------------------------------------------------------------------------%
\begin{lemma}\label{lemma:lemma1}
For each $n\in\bbN$ and $0<\nu<1$,
\begin{equation}\label{lemma1 eq1}
\| C_{K,n}^{\nu}(f_{\lambda,n}-f_{0,n})\|_{\cH_{K,n}}\le (1-\nu)^{1-\nu}\nu^{\nu}\lambda^{\nu}\| f_{0,n}\|_{\cH_{K,n}}.
\end{equation}
\end{lemma}
%---------------------------------------------------------------------------------------%

%---------------------------------------------------------------------------------------%

For $\nu>0$, define $C_{K,n}^{-\nu}$ as
the spectral generalized inverse, acting as
zero on $\cN_{K,n}$ and as the inverse
power on $\cH_{K,n}^{+}$:
\begin{equation*}
C_{K,n}^{-\nu}\!\left(f_n^0+
\sum_{k\ge 1} c_{k,n} \phi_{k,n}\right)
=\sum_{k\ge 1} s_{k,n}^{-\nu} c_{k,n} \phi_{k,n}
\end{equation*}
on the domain
\begin{equation}\label{domain D}
\begin{aligned}
\cD(C_{K,n}^{-\nu})
=\cN_{K,n}\oplus\Bigl\{\sum_{k\ge1}c_{k,n}\phi_{k,n}:
\sum_{k\ge1}s_{k,n}^{-2\nu}c_{k,n}^{2}<\infty\Bigr\}.
\end{aligned}
\end{equation}
The products in the next lemma are initially defined on this dense domain and then interpreted by their unique bounded extensions. Their existence is proved in \cref{sec:proof of lemma2}; the inverse power itself need not be bounded.

\begin{lemma}\label{lemma:lemma2}
Assume (A2) and the upper spectral inequality in (A1), with infinitely many positive eigenvalues and constants uniform in $n$ and $M$.
Let $n=n_M$ and $\lambda=\lambda_M$ depend on $M$.
Suppose additionally that $\lambda_M/a_{n_M}\to0$.
Inverse powers of $C_{K,n}$ below denote the
spectral generalized inverse, defined precisely
in \eqref{domain D}; the operator products are
taken in their bounded-extension sense.
Then, for any $\nu>0$ such that $0<\nu<1/2-1/(4r_1)$, 
\begin{equation*}
\begin{aligned}
\|C_{K,n}^\nu(C_{K,n}+\lambda I_{\cH_{K,n}})^{-1}(\hat{C}_{K,n}-C_{K,n})C_{K,n}^{-\nu}\|_{\rm{op}}&=O_p\left((M(\lambda/a_n)^{1-2\nu+1/(2r_1)})^{-1/2}\right)\\
\|C_{K,n}^{1/2}(C_{K,n}+\lambda I_{\cH_{K,n}})^{-1}(\hat{C}_{K,n}-C_{K,n})C_{K,n}^{-\nu}\|_{\rm{op}}&=O_p\left( (M(\lambda/a_n)^{1/(2r_1)}a_n^{-(1-2\nu)})^{-1/2}\right).
\end{aligned}
\end{equation*}
\end{lemma}

%---------------------------------------------------------------------------------------%

%---------------------------------------------------------------------------------------%

\begin{lemma}\label{lemma:lemma3}
Assume (A2) and the upper spectral inequality in (A1), with infinitely many positive eigenvalues and constants uniform in $n$ and $M$. 
Let $n=n_M$ and $\lambda=\lambda_M$ depend on $M$.
Suppose additionally that $\lambda_M/a_{n_M}\to0$.
Then, for any $0<\nu\le 1/2$,
\begin{equation*}
\|C_{K,n}^\nu (C_{K,n}+\lambda I_{\cH_{K,n}})^{-1}\hat{g}_{K,n} \|_{\cH_{K,n}}=O_p\left((M a_n^{1-2\nu}(\lambda/a_n)^{1-2\nu+1/(2r_1)})^{-1/2}\right).
\end{equation*}
\end{lemma}

%---------------------------------------------------------------------------------------%
\begin{proof}[Proof of \cref{thm:minimax upper bound}]

Put $q_M=\lambda_M/a_{n_M}$. The tuning choice gives
\begin{equation}\label{eq:upper-tuning-balance}
\begin{aligned}
q_M&\asymp(Ma_{n_M})^{-2r_1/(2r_1+1)}\to0,\\
Ma_{n_M}q_M^{1+1/(2r_1)}&\asymp1.
\end{aligned}
\end{equation}
Hence, \cref{lemma:lemma2,lemma:lemma3} apply. For the fixed $0<\nu<1/2-1/(4r_1)$ used below, their two relevant orders become
\begin{equation}\label{eq:upper-small-factor-and-noise}
\begin{aligned}
\{Mq_M^{1-2\nu+1/(2r_1)}\}^{-1/2}
&\asymp a_{n_M}^{1/2}q_M^\nu\to0,\\
\{Ma_{n_M}^{1-2\nu}q_M^{1-2\nu+1/(2r_1)}\}^{-1/2}
&\asymp\lambda_M^\nu.
\end{aligned}
\end{equation}

Note that
\begin{equation}\label{proof of minimax upper bound theorem decomp}
\begin{aligned}
\cE_n^{1/2}(\hat{\cM}_{\lambda,n})&=\|C_{K,n}^{1/2}(\hat{f}_{\lambda,n}-f_{0,n})\|_{\cH_{K,n}}\\
&\le \|C_{K,n}^{1/2}(f_{0,n}-f_{\lambda,n})\|_{\cH_{K,n}}+\|C_{K,n}^{1/2}(f_{\lambda,n}-\hat{f}_{\lambda,n})\|_{\cH_{K,n}}.
\end{aligned}
\end{equation}
We can bound the first term in \eqref{proof of minimax upper bound theorem decomp} easily. 
By taking $\nu=1/2$ into \cref{lemma:lemma1}, the first term in \eqref{proof of minimax upper bound theorem decomp} is bounded by $\frac{1}{2}\lambda^{1/2}\| f_{0,n}\|_{\cH_{K,n}}$.
Next, we bound the second term.
Note that 
\begin{equation*}
\begin{aligned}
f_{\lambda,n}-\hat{f}_{\lambda,n}&=(C_{K,n}+\lambda I_{\cH_{K,n}})^{-1}(\hat{C}_{K,n}+\lambda I_{\cH_{K,n}})(f_{\lambda,n}-\hat{f}_{\lambda,n})\\
&\quad +(C_{K,n}+\lambda I_{\cH_{K,n}})^{-1}(C_{K,n}-\hat{C}_{K,n})(f_{\lambda,n}-\hat{f}_{\lambda,n})\\
&=(C_{K,n}+\lambda I_{\cH_{K,n}})^{-1}(\hat{C}_{K,n}+\lambda I_{\cH_{K,n}})(f_{\lambda,n}-f_{0,n})\\
&\quad+(C_{K,n}+\lambda I_{\cH_{K,n}})^{-1}(\hat{C}_{K,n}+\lambda I_{\cH_{K,n}})(f_{0,n}-\hat{f}_{\lambda,n})\\
&\quad +(C_{K,n}+\lambda I_{\cH_{K,n}})^{-1}(C_{K,n}-\hat{C}_{K,n})(f_{\lambda,n}-\hat{f}_{\lambda,n})\\
&=(C_{K,n}+\lambda I_{\cH_{K,n}})^{-1}\hat{C}_{K,n}(f_{\lambda,n}-f_{0,n})+\lambda(C_{K,n}+\lambda I_{\cH_{K,n}})^{-1}f_{\lambda,n}\\
&\quad -(C_{K,n}+\lambda I_{\cH_{K,n}})^{-1}\hat{g}_{K,n}+(C_{K,n}+\lambda I_{\cH_{K,n}})^{-1}(C_{K,n}-\hat{C}_{K,n})(f_{\lambda,n}-\hat{f}_{\lambda,n})\\
&=(C_{K,n}+\lambda I_{\cH_{K,n}})^{-1}C_{K,n}(f_{\lambda,n}-f_{0,n})+(C_{K,n}+\lambda I_{\cH_{K,n}})^{-1}(\hat{C}_{K,n}-C_{K,n})(f_{\lambda,n}-f_{0,n})\\
&\quad+\lambda(C_{K,n}+\lambda I_{\cH_{K,n}})^{-2}C_{K,n} f_{0,n} -(C_{K,n}+\lambda I_{\cH_{K,n}})^{-1}\hat{g}_{K,n}\\
&\quad+(C_{K,n}+\lambda I_{\cH_{K,n}})^{-1}(C_{K,n}-\hat{C}_{K,n})(f_{\lambda,n}-\hat{f}_{\lambda,n}).
\end{aligned}
\end{equation*}

First, we bound $\|C_{K,n}^\nu (f_{\lambda,n}-\hat{f}_{\lambda,n})\|_{\cH_{K,n}}$ for some $0<\nu<1/2-1/(4r_1)$.
By triangular inequality,
\begin{equation}\label{proof of minimax upper bound eq1}
\begin{aligned}
&\|C_{K,n}^\nu (f_{\lambda,n}-\hat{f}_{\lambda,n})\|_{\cH_{K,n}}\\
&\le \|C_{K,n}^\nu(C_{K,n}+\lambda I_{\cH_{K,n}})^{-1}C_{K,n}(f_{\lambda,n}-f_{0,n})\|_{\cH_{K,n}}\\
&\quad + \|C_{K,n}^\nu(C_{K,n}+\lambda I_{\cH_{K,n}})^{-1}(C_{K,n}-\hat{C}_{K,n})(f_{\lambda,n}-f_{0,n})\|_{\cH_{K,n}}\\
&\quad +\|\lambda C_{K,n}^\nu (C_{K,n}+\lambda I_{\cH_{K,n}})^{-2}C_{K,n} f_{0,n} \|_{\cH_{K,n}}\\
&\quad +\|C_{K,n}^\nu(C_{K,n}+\lambda I_{\cH_{K,n}})^{-1}\hat{g}_{K,n}\|_{\cH_{K,n}}\\
&\quad +\|C_{K,n}^\nu (C_{K,n}+\lambda I_{\cH_{K,n}})^{-1}(C_{K,n}-\hat{C}_{K,n})(f_{\lambda,n}-\hat{f}_{\lambda,n})\|_{\cH_{K,n}}\\
&:=J_{1,n}(\nu)+J_{2,n}(\nu)+J_{3,n}(\nu)+J_{4,n}(\nu)+J_{5,n}(\nu).
\end{aligned}
\end{equation}
By \cref{lemma:lemma1},
\begin{equation}\label{proof of minimax upper bound J1}
\begin{aligned}
J_{1,n}(\nu)&=\|C_{K,n}^\nu(C_{K,n}+\lambda I_{\cH_{K,n}})^{-1}C_{K,n}(f_{\lambda,n}-f_{0,n})\|_{\cH_{K,n}}\\
&\le\|C_{K,n}^\nu(C_{K,n}+\lambda I_{\cH_{K,n}})^{-1}C_{K,n}^{1-\nu}\|_{\rm{op}} \|C_{K,n}^\nu(f_{\lambda,n}-f_{0,n})\|_{\cH_{K,n}}\\
&\le \|C_{K,n}^\nu(f_{\lambda,n}-f_{0,n})\|_{\cH_{K,n}}\\
&\le (1-\nu)^{1-\nu}\nu^\nu \lambda^\nu \|f_{0,n} \|_{\cH_{K,n}}.
\end{aligned}
\end{equation}
By \cref{lemma:lemma1} and \cref{lemma:lemma2},
\begin{equation}\label{proof of minimax upper bound J2}
\begin{aligned}
J_{2,n}(\nu)&=\| C_{K,n}^\nu(C_{K,n}+\lambda I_{\cH_{K,n}})^{-1}(C_{K,n}-\hat{C}_{K,n})(f_{\lambda,n}-f_{0,n})\|_{\cH_{K,n}}\\
&\le\|C_{K,n}^\nu(C_{K,n}+\lambda I_{\cH_{K,n}})^{-1}(C_{K,n}-\hat{C}_{K,n})C_{K,n}^{-\nu}\|_{\rm{op}}\|C_{K,n}^\nu (f_{\lambda,n}-f_{0,n})\|_{\cH_{K,n}}\\
&\le o_p(1)(1-\nu)^{1-\nu}\nu^\nu \lambda^\nu \|f_{0,n} \|_{\cH_{K,n}}.
\end{aligned}
\end{equation}
provided that $\lambda\ge d a_n M^{-2r_1/(2r_1+1)}$ for some constant $d>0$.
Also, we have
\begin{equation}\label{proof of minimax upper bound J3}
\begin{aligned}
J_{3,n}(\nu)&=\|\lambda C_{K,n}^\nu(C_{K,n}+\lambda I_{\cH_{K,n}})^{-2}C_{K,n} f_{0,n}\|_{\cH_{K,n}}\\
&\le \lambda\|C_{K,n}^\nu (C_{K,n}+\lambda I_{\cH_{K,n}})^{-1}\|_{\rm{op}} \|(C_{K,n}+\lambda I_{\cH_{K,n}})^{-1}C_{K,n} f_{0,n}\|_{\cH_{K,n}}\\
&\le \lambda \|C_{K,n}^\nu (C_{K,n}+\lambda I_{\cH_{K,n}})^{-1}\|_{\rm{op}} \|f_{0,n} \|_{\cH_{K,n}}\\
& \le (1-\nu)^{1-\nu}\nu^\nu\lambda^\nu \| f_{0,n}\|_{\cH_{K,n}},
\end{aligned}
\end{equation}
since $\|C_{K,n}^\nu(C_{K,n}+\lambda I_{\cH_{K,n}})^{-1}\|_{\rm{op}}=\sup_{k\ge 1}\frac{s_{k,n}^\nu}{s_{k,n}+\lambda}\le (1-\nu)^{1-\nu}\nu^\nu \lambda^{\nu-1}$ by Young's inequality: $\lambda+s_{k,n}\ge (1-\nu)^{-(1-\nu)}\nu^{-\nu}\lambda^{1-\nu}s_{k,n}^\nu$.
By \cref{lemma:lemma3},
\begin{equation}\label{proof of minimax upper bound J4}
J_{4,n}(\nu)=O_p\left((M a_n^{1-2\nu}(\lambda/a_n)^{1-2\nu+1/(2r_1)})^{-1/2}\right).
\end{equation}
By \cref{lemma:lemma2},
\begin{equation}\label{proof of minimax upper bound J5}
\begin{aligned}
J_{5,n}(\nu)&=\|C_{K,n}^\nu(C_{K,n}+\lambda I_{\cH_{K,n}})^{-1}(C_{K,n}-\hat{C}_{K,n})(f_{\lambda,n}-\hat{f}_{\lambda,n})\|_{\cH_{K,n}}\\
&\le\| C_{K,n}^\nu(C_{K,n}+\lambda I_{\cH_{K,n}})^{-1}(C_{K,n}-\hat{C}_{K,n})C_{K,n}^{-\nu}\|_{\rm{op}}\|C_{K,n}^\nu(f_{\lambda,n}-\hat{f}_{\lambda,n})\|_{\cH_{K,n}}\\
&=o_p(1)\|C_{K,n}^\nu(f_{\lambda,n}-\hat{f}_{\lambda,n})\|_{\cH_{K,n}}
\end{aligned}
\end{equation}
provided that $\lambda\ge d a_n M^{-2r_1/(2r_1+1)}$ for some constant $d>0$.

To make the absorption explicit, set
\[
\begin{aligned}
D_{\nu,M}&=\|C_{K,n}^\nu(f_{\lambda,n}-\hat f_{\lambda,n})\|_{\cH_{K,n}},\\
T_{\nu,M}&=\|C_{K,n}^\nu(C_{K,n}+\lambda I_{\cH_{K,n}})^{-1}
(C_{K,n}-\hat C_{K,n})C_{K,n}^{-\nu}\|_{\rm op},\\
c_\nu&=(1-\nu)^{1-\nu}\nu^\nu.
\end{aligned}
\]
The displayed bounds on $J_{1,n},\ldots,J_{5,n}$ give
\[
D_{\nu,M}\le c_\nu R(2+T_{\nu,M})\lambda^\nu
+J_{4,n}(\nu)+T_{\nu,M}D_{\nu,M}.
\]
By \eqref{eq:upper-small-factor-and-noise}, $T_{\nu,M}=o_p(1)$ uniformly over the stated model class. On the event
\begin{equation}\label{eq:upper-absorption-event}
\Omega_M=\{T_{\nu,M}\le1/2\},\qquad \bbP(\Omega_M)\to1,
\end{equation}
we have
\[
D_{\nu,M}\le5c_\nu R\lambda^\nu+2J_{4,n}(\nu).
\]
The noise order in \eqref{eq:upper-small-factor-and-noise} therefore yields
\begin{equation}\label{proof of minimax upper bound nu eq}
\|C_{K,n}^\nu(f_{\lambda,n}-\hat f_{\lambda,n})\|_{\cH_{K,n}}
=O_p(\lambda^\nu)
\end{equation}
under the tuning choice of the theorem.

Next, we bound $\|C_{K,n}^{1/2}(f_{\lambda,n}-\hat{f}_{\lambda,n})\|_{\cH_{K,n}}$.
By triangular inequality,
\begin{equation}\label{proof of minimax upper bound eq2}
\begin{aligned}
&\|C_{K,n}^{1/2} (f_{\lambda,n}-\hat{f}_{\lambda,n})\|_{\cH_{K,n}}\\
&\le \|C_{K,n}^{1/2}(C_{K,n}+\lambda I_{\cH_{K,n}})^{-1}C_{K,n}(f_{\lambda,n}-f_{0,n})\|_{\cH_{K,n}}\\
&\quad + \|C_{K,n}^{1/2}(C_{K,n}+\lambda I_{\cH_{K,n}})^{-1}(C_{K,n}-\hat{C}_{K,n})(f_{\lambda,n}-f_{0,n})\|_{\cH_{K,n}}\\
&\quad +\|\lambda C_{K,n}^{1/2} (C_{K,n}+\lambda I_{\cH_{K,n}})^{-2}C_{K,n} f_{0,n} \|_{\cH_{K,n}}\\
&\quad +\|C_{K,n}^{1/2}(C_{K,n}+\lambda I_{\cH_{K,n}})^{-1}\hat{g}_{K,n}\|_{\cH_{K,n}}\\
&\quad +\|C_{K,n}^{1/2} (C_{K,n}+\lambda I_{\cH_{K,n}})^{-1}(C_{K,n}-\hat{C}_{K,n})(f_{\lambda,n}-\hat{f}_{\lambda,n})\|_{\cH_{K,n}}\\
&:=\tilde{J}_{1,n}+\tilde{J}_{2,n}+\tilde{J}_{3,n}+\tilde{J}_{4,n}+\tilde{J}_{5,n}.
\end{aligned}
\end{equation}
By \cref{lemma:lemma1},
\begin{equation}\label{proof of minimax upper bound J1 tilde}
\begin{aligned}
\tilde{J}_{1,n}&=\|C_{K,n}^{1/2}(C_{K,n}+\lambda I_{\cH_{K,n}})^{-1}C_{K,n}(f_{\lambda,n}-f_{0,n})\|_{\cH_{K,n}}\\
&\le \| C_{K,n}^{1/2}(C_{K,n}+\lambda I_{\cH_{K,n}})^{-1}C_{K,n}^{1/2}\|_{\rm{op}}\|C_{K,n}^{1/2}(f_{\lambda,n}-f_{0,n})\|_{\cH_{K,n}}\\
&\le \frac{1}{2}\lambda^{1/2}\|f_{0,n}\|_{\cH_{K,n}}.
\end{aligned}
\end{equation}
By \cref{lemma:lemma1} and \cref{lemma:lemma2},
\begin{equation}\label{proof of minimax upper bound J2 tilde}
\begin{aligned}
\tilde{J}_{2,n}&=\|C_{K,n}^{1/2}(C_{K,n}+\lambda I_{\cH_{K,n}})^{-1}(C_{K,n}-\hat{C}_{K,n})(f_{\lambda,n}-f_{0,n})\|_{\cH_{K,n}}\\
&\le \|C_{K,n}^{1/2}(C_{K,n}+\lambda I_{\cH_{K,n}})^{-1}(C_{K,n}-\hat{C}_{K,n})C_{K,n}^{-\nu}\|_{\rm{op}}\|C_{K,n}^\nu(f_{\lambda,n}-f_{0,n})\|_{\cH_{K,n}}\\
&=O_p\left((M(\lambda/a_n)^{1/(2r_1)}a_n^{-(1-2\nu)})^{-1/2}\lambda^\nu\right)=o_p\left((M(\lambda/a_n)^{1/(2r_1)}a_n^{-(1-2\nu)})^{-1/2}\right).
\end{aligned}
\end{equation}
Also, we have
\begin{equation}\label{proof of minimax upper bound J3 tilde}
\begin{aligned}
\tilde{J}_{3,n}&=\|\lambda C_{K,n}^{1/2}(C_{K,n}+\lambda I_{\cH_{K,n}})^{-2}C_{K,n} f_{0,n})\|_{\cH_{K,n}}\\
&\le \lambda \|C_{K,n}^{1/2}(C_{K,n}+\lambda I_{\cH_{K,n}})^{-1}\|_{\rm{op}} \|(C_{K,n}+\lambda I_{\cH_{K,n}})^{-1}C_{K,n} f_{0,n}\|_{\cH_{K,n}}\\
& \le \lambda \|C_{K,n}^{1/2}(C_{K,n}+\lambda I_{\cH_{K,n}})^{-1}\|_{\rm{op}}\|f_{0,n}\|_{\cH_{K,n}}\\
& \le \frac{1}{2}\lambda^{1/2}\| f_{0,n}\|_{\cH_{K,n}},
\end{aligned}
\end{equation}
since $\|C_{K,n}^{1/2}(C_{K,n}+\lambda I_{\cH_{K,n}})^{-1}\|_{\rm{op}}=\sup_{k \ge 1}\frac{s_{k,n}^{1/2}}{s_{k,n}+\lambda}\le \frac{1}{2}\lambda^{-1/2}$.
By \cref{lemma:lemma3},
\begin{equation}\label{proof of minimax upper bound J4 tilde}
\begin{aligned}
\tilde{J}_{4,n}&=\|C_{K,n}^{1/2}(C_{K,n}+\lambda I_{\cH_{K,n}})^{-1}\hat{g}_{K,n}\|_{\cH_{K,n}}\\
&=O_p\left((M(\lambda/a_n)^{1/(2r_1)})^{-1/2}\right).
\end{aligned}
\end{equation}
By \cref{lemma:lemma2} and \eqref{proof of minimax upper bound nu eq}
\begin{equation}\label{proof of minimax upper bound J5 tilde}
\begin{aligned}
\tilde{J}_{5,n}&=\|C_{K,n}^{1/2} (C_{K,n}+\lambda I_{\cH_{K,n}})^{-1}(C_{K,n}-\hat{C}_{K,n})(f_{\lambda,n}-\hat{f}_{\lambda,n})\|_{\cH_{K,n}}\\
&\le \|C_{K,n}^{1/2}(C_{K,n}+\lambda I_{\cH_{K,n}})^{-1}(C_{K,n}-\hat{C}_{K,n})C_{K,n}^{-\nu} \|_{\rm{op}} \|C_{K,n}^\nu(f_{\lambda,n}-\hat{f}_{\lambda,n})\|_{\cH_{K,n}}\\
&=O_p\left((M(\lambda/a_n)^{1/(2r_1)}a_n^{-(1-2\nu)})^{-1/2}\lambda^\nu\right)=o_p\left((M(\lambda/a_n)^{1/(2r_1)}a_n^{-(1-2\nu)})^{-1/2}\right).
\end{aligned}
\end{equation}

Note that $\{a_n\}_{n\ge 1}$ is bounded.
Thus, by combining the preceding bounds for $\tilde{J}_{1,n}(\nu), \dots, \tilde{J}_{5,n}(\nu)$, we conclude that
\begin{equation}\label{proof of minimax upper bound half eq}
\|C_{K,n}^{1/2}(f_{\lambda,n}-\hat{f}_{\lambda,n})\|_{\cH_{K,n}}=O_p\left(\lambda^{1/2}+(M(\lambda/a_n)^{1/(2r_1)})^{-1/2} \right)=O_p(\lambda^{1/2})
\end{equation}
provided that $\lambda \ge d_2 a_n^{1/(2r_1+1)} M^{-2r_1/(2r_1+1)}$ for some constants $d_2>0$.
Therefore, by adding the first and second term of the right hand side of \eqref{proof of minimax upper bound theorem decomp}, we get $\cE_n(\hat{\cM}_{\lambda,n})=O_p(\lambda)$ provided that $\lambda \gtrsim a_n^{1/(2r_1+1)} M^{-\frac{2r_1}{2r_1+1}}$.

The probability bounds above hold uniformly over
$\cM_{0,n}\in\scrM_n(R)$, $\alpha_0\in\bbR$, and
$Q\in\mathcal Q_\tau$.
Indeed, the coefficient enters the deterministic bounds
only through $\|f_{0,n}\|_{\cH_{K,n}}\le R$,
whereas the covariance bounds depend only on the fixed
input distribution and the constants in (A1)--(A2).
The noise bounds use only
$\bbE_Q(\varepsilon\mid\bmX)=0$ and
$\bbE_Q(\varepsilon^2\mid\bmX)\le\tau^2$.
In particular,
$\bbE_Q(\bar\varepsilon^2)\le\tau^2/M$
uniformly over $Q\in\mathcal Q_\tau$.
Finally, empirical centering removes the intercept
$\alpha_0$.
Thus, with the stated tuning choice, the preceding
$O_p(\lambda)$ bound yields the uniform probability
statement in \cref{thm:minimax upper bound}.

\end{proof}
% -----------------------------------------------------------
\subsection{\bf Proof of \cref{thm:minimax lower bound}}\label{sec:proof of minimax lower bound }

The proof follows the Gaussian-submodel and packing method in
\cite{CaiYuan2012,GuoLiHsing2024}, with eigenvalue-weighted
coefficients. This weighting makes the Kullback--Leibler
divergence and separation calculations depend on the lower
spectral inequality alone.
For $f,g\in\cH_{K,n}$, define
\[
\cD_n(f,g)=\|C_{K,n}^{1/2}(f-g)\|_{\cH_{K,n}}.
\]
This is a pseudometric on $\cH_{K,n}$ and a metric on
$\cH_{K,n}^{+}$. Projecting an estimator onto
$\cH_{K,n}^{+}$ preserves this loss. We may therefore
apply metric lower bounds on that subspace.

We recall the finite-hypothesis bound used below
(Theorem 2.5 in \cite{Tsybakov2009}).
Suppose $P_0,\ldots,P_L$, $L\ge2$, correspond to parameters
separated by at least $2s$ in a metric, $P_j\ll P_0$, and
\[
\frac1L\sum_{j=1}^L\cK(P_j\mid P_0)
\le\alpha\log L,\qquad 0<\alpha<1/8.
\]
Here, $\cK$ denotes the Kullback--Leibler divergence,
defined for $P\ll Q$ by
\[
\cK(P\mid Q)=\int\log(dP/dQ)\,dP.
\]
The notation $P\ll Q$ means that $P$ is absolutely
continuous with respect to $Q$.
Then, every estimator satisfies
\begin{equation}\label{eq:finite-hypothesis-bound}
\sup_jP_j\{\text{estimation distance}\ge s\}
\ge\frac{\sqrt L}{1+\sqrt L}
\left(1-2\alpha-\sqrt{\frac{2\alpha}{\log L}}\right).
\end{equation}

Fix $0<\alpha<1/8$ and write $n=n_M$.
Define constants and the packing dimension by
\[
\begin{aligned}
L_R&=R^2c_1\,2^{-2r_2},\\
d&\ge\max\left\{1,
\left(\frac{4L_R}{\tau^2\log2}\right)^{1/(2r_2+1)}
\right\},\\
d_\alpha&=d\alpha^{-1/(2r_2+1)},\\
N&=\left\lceil
d_\alpha(Ma_n)^{1/(2r_2+1)}
\right\rceil,\\
u_N&=L_Ra_nN^{-2r_2}
=R^2c_1a_n(2N)^{-2r_2}.
\end{aligned}
\]
All constants here are independent of $M,n$.
Since $Ma_{n_M}\to\infty$, for every fixed $\alpha$
we have $N\ge8$ and
\[
N\le2d_\alpha(Ma_n)^{1/(2r_2+1)}
\]
for all sufficiently large $M$.
For $\bmtheta=(\theta_{N+1}, \ldots , \theta_{2N})\in\{0,1\}^N$,
indexed by $k=N+1,\ldots,2N$, set
\begin{equation}\label{proof of minimax lower bound f_theta}
\begin{aligned}
f_{\bmtheta,n}
&=\sqrt{\frac{u_N}{N}}
\sum_{k=N+1}^{2N}
\frac{\theta_k}{\sqrt{s_{k,n}}}\phi_{k,n},\\
\cM_{\bmtheta,n}&=\Psi_n^{-1}f_{\bmtheta,n}.
\end{aligned}
\end{equation}
For $N<k\le2N$, the lower spectral inequality gives
\[
s_{k,n}\ge c_1a_n(2N)^{-2r_2}=u_N/R^2.
\]
Consequently,
\[
\begin{aligned}
\|f_{\bmtheta,n}\|_{\cH_{K,n}}^2
&=\frac{u_N}{N}
\sum_{k=N+1}^{2N}\frac{\theta_k^2}{s_{k,n}}\\
&\le\frac{R^2}{N}\sum_{k=N+1}^{2N}\theta_k^2
\le R^2.
\end{aligned}
\]
Thus, $\cM_{\bmtheta,n}\in\scrM_n(R)$
for every fixed $R>0$.

The Varshamov--Gilbert bound
(Lemma 2.9 in \cite{Tsybakov2009}) provides a subset
$\bmTheta_0
=\{\bmtheta^{(0)},\ldots,\bmtheta^{(N')}\}
\subset\{0,1\}^N$ such that
\[
\bmtheta^{(0)}=(0, \ldots, 0)^\top,\qquad
d_H(\bmtheta,\bmtheta')\ge N/8
\quad(\bmtheta\ne\bmtheta'),
\qquad N'\ge2^{N/8},
\]
where
$d_H(\bmtheta,\bmtheta')
=\sum_{k=N+1}^{2N}
\mathbf1_{\{\theta_k\ne\theta_k'\}}$.

Let $Q_{\rm G}\in\mathcal Q_\tau$ denote the Gaussian
conditional probability kernel defined by
$Q_{\rm G}(\cdot\mid\bmx)=\mathcal N(0,\tau^2)$
for every $\bmx$, and choose
\[
\alpha_{\bmtheta,n}
=-\bbE f_{\bmtheta,n}(\bmX).
\]
Under
$P_{\bmtheta,n}
:=\bbP_{\alpha_{\bmtheta,n},\cM_{\bmtheta,n},Q_{\rm G}}$,
\[
Y=f_{\bmtheta,n}(\bmX)
-\bbE f_{\bmtheta,n}(\bmX)+\varepsilon,
\qquad
\varepsilon\sim\cN(0,\tau^2),
\]
where $\varepsilon$ is independent of $\bmX$.
All these sample laws have strictly positive Gaussian
conditional densities relative to the same product of
input measure and Lebesgue measure.
In particular
$P_{\bmtheta,n}\ll P_{\bmtheta^{(0)},n}$.
For $\bmtheta,\bmtheta'\in\bmTheta_0$,
orthonormality gives
\[
\begin{aligned}
\cD_n^2(f_{\bmtheta,n},f_{\bmtheta',n})
&=\frac{u_N}{N}
\sum_{k=N+1}^{2N}(\theta_k-\theta_k')^2\\
&=\frac{u_N}{N}d_H(\bmtheta,\bmtheta').
\end{aligned}
\]
The Gaussian Kullback--Leibler divergence calculation
is therefore
\[
\begin{aligned}
\cK(P_{\bmtheta,n}\mid P_{\bmtheta',n})
&=\frac{M}{2\tau^2}
\bbE\{\Delta f_n(\bmX)
-\bbE\Delta f_n(\bmX)\}^2\\
&=\frac{M}{2\tau^2}
\cD_n^2(f_{\bmtheta,n},f_{\bmtheta',n})\\
&\le\frac{Mu_N}{2\tau^2},
\end{aligned}
\]
where
$\Delta f_n=f_{\bmtheta,n}-f_{\bmtheta',n}$.
By the definition of $N$ and the choice of $d$,
\begin{equation}\label{proof of minimax lower bound eq1}
\begin{aligned}
\frac1{N'}\sum_{j=1}^{N'}
\cK(P_{\bmtheta^{(j)},n}\mid P_{\bmtheta^{(0)},n})
&\le\frac{L_RMa_n}{2\tau^2N^{2r_2}}\\
&\le\frac{\alpha L_R}{2\tau^2d^{2r_2+1}}N\\
&\le\alpha N\log2/8
\le\alpha\log N'.
\end{aligned}
\end{equation}

Define the new lower-bound order
\[
r^-_{M,n}
:=a_n(Ma_n)^{-2r_2/(2r_2+1)}
=a_n^{1/(2r_2+1)}M^{-2r_2/(2r_2+1)}.
\]
For distinct packing elements,
\begin{equation}\label{proof of minimax lower bound eq2}
\begin{aligned}
\cD_n^2(f_{\bmtheta,n},f_{\bmtheta',n})
&\ge u_N/8\\
&\ge\frac{L_R(2d)^{-2r_2}}8
\alpha^{2r_2/(2r_2+1)}r^-_{M,n}\\
&=4\eta_\alpha r^-_{M,n},
\end{aligned}
\end{equation}
where
$\eta_\alpha
=L_R(2d)^{-2r_2}\alpha^{2r_2/(2r_2+1)}/32>0$.
Apply \eqref{eq:finite-hypothesis-bound}
with $L=N'$ and $s^2=\eta_\alpha r^-_{M,n}$.
The Kullback--Leibler divergence and separation
conditions are exactly
\eqref{proof of minimax lower bound eq1} and
\eqref{proof of minimax lower bound eq2}.
Hence,
\[
\begin{aligned}
\inf_{\tilde f_n}
\sup_{\bmtheta\in\bmTheta_0}
P_{\bmtheta,n}
\{\cD_n^2(\tilde f_n,f_{\bmtheta,n})
\ge\eta_\alpha r^-_{M,n}\}
\ge\frac{\sqrt{N'}}{1+\sqrt{N'}}
\left(1-2\alpha-\sqrt{\frac{2\alpha}{\log N'}}\right).
\end{aligned}
\]
For an arbitrary measurable
$\cG_{{\rm Herm},n}$-valued estimator, use
$\tilde f_n
=\tilde\Psi_n(\tilde\cM_n)$
and its projection onto $\cH_{K,n}^{+}$.
Under each packing law,
\[
\cE_n(\tilde\cM_n)
=\cD_n^2(\tilde f_n,f_{\bmtheta,n}).
\]
The supremum over the full model class dominates
this Gaussian packing subclass.
For each fixed $\alpha$, $N'\to\infty$, so
\[
\begin{aligned}
&\liminf_{M\to\infty}\inf_{\tilde\cM_n}
\sup_{\substack{
\alpha_0\in\bbR,\ Q\in\mathcal Q_\tau\\
\cM_{0,n}\in\scrM_n(R)}}
\bbP_{\alpha_0,\cM_{0,n},Q}
\{\cE_n(\tilde\cM_n)
\ge\eta_\alpha r^-_{M,n}\}
\ge1-2\alpha.
\end{aligned}
\]
The same bound holds at every $0<\eta\le\eta_\alpha$.
Taking first the lower limit in $M$,
then $\eta\downarrow0$ and $\alpha\downarrow0$,
proves the stated limit equal to one.
The proof used no upper spectral inequality
and no fourth-moment assumption.
\qed

\section{Proofs of Propositions} \label{sec:proof_props}
% -----------------------------------------------------------
% -----------------------------------------------------------

% ----------------------------------------------------------
\subsection{\bf Proof of \cref{prop:cG_Herm_is_a_real_Hilbert_space}}\label{sec: proof of cG_Herm_is_a_real_Hilbert_space}

First, we show that $\cG_{\rm{Herm}}$ is a real linear subspace of $\cG$. 
Let $B,C\in \cG_{\rm{Herm}}$ and let $\alpha, \beta\in \bbR$. 
Then, for a.e. $t\in\cT$,
\begin{equation*}
(\alpha B+\beta C)(t)^\dagger
=
\alpha B(t)^\dagger+\beta C(t)^\dagger
=
\alpha B(t)+\beta C(t)
=
(\alpha B+\beta C)(t),
\end{equation*}
so $\alpha B+\beta C\in \cG_{\rm{Herm}}$. 
Hence $\cG_{\rm{Herm}}$ is a real linear subspace of $\cG$.

Next, we show that $\cG_{\rm{Herm}}$ is closed in $\cG$. 
To see this, define a conjugate-linear map $\cJ:\cG\to \cG$ by
\begin{equation*}
(\cJ B)(t):=B(t)^\dagger,\qquad \text{for a.e. } t\in \cT.
\end{equation*}
Since $\|B(t)^\dagger\|_{HS}=\|B(t)\|_{HS}$, it holds that
\begin{equation*}
\|\cJ B\|_{\cG}^2=\int_\cT \|B(t)^\dagger\|_{HS}^2 \,{\rm d}t=\int_\cT \| B(t)\|_{HS}^2=\| B\|_{\cG}^2,
\end{equation*}
hence the map $\cJ$ is an isometry on $\cG$.
Therefore, $\cJ$ is continuous on $\cG$. 
Moreover,
\begin{equation*}
\begin{aligned}
\cG_{\rm{Herm}}&=\{B\in \cG: \cJ B=B \quad \text{ in } \cG \}\\
&=\ker(\cJ-I_{\cG})\\
&=(\cJ-I_{\cG})^{-1}(\{0\}),
\end{aligned}
\end{equation*}

where $I_{\cG}$ is the identity operator on $\cG$.

Since $\cJ-I_{\cG}$ is continuous as a real-linear map and $\{0\}$ is closed in $\cG$, it follows that $\cG_{\rm Herm}$ is closed in $\cG$.

For Hermitian matrices $B(t),C(t)$, cyclicity of the trace gives
\[
\overline{\operatorname{tr}(B(t)C(t))}
=\operatorname{tr}(C(t)B(t))
=\operatorname{tr}(B(t)C(t)).
\]
Thus, the restricted inner product is real-valued. The established closedness, real linearity, and completeness then show that $\cG_{\rm Herm}$ is a real Hilbert space.

% ----------------------------------------------------------
\subsection{\bf Proof of \cref{prop:Measurement_family_can_be_represented_in_the_functional_data-encoding_feature_subspace}}\label{sec:proof of Measurement_family_can_be_represented_in_the_functional_data-encoding_feature_subspace}

Since $\cG_{\rm{Herm}}$ is a real Hilbert space by \cref{prop:cG_Herm_is_a_real_Hilbert_space}, and $\cH_\Phi$ is a closed real subspace of $\cG_{\rm{Herm}}$, every
$\cM \in \cG_{\rm{Herm}}$ can be decomposed as
\begin{equation*}
\cM=\cM_{\rm{eff}}+\cM_{\rm res},
\end{equation*}
where $\cM_{\rm{eff}}\in \cH_\Phi$ and $\cM_{\rm res}\in \cH_\Phi^\perp$.
For every $\bmx\in\cX$, we have $\Phi_\bmx\in \operatorname{span}_{\bbR}\{\Phi_\bmz:\bmz\in\cX\}\subset \cH_\Phi$. 
Hence,
\begin{equation*}
\langle \Phi_\bmx,\cM_{\rm res}\rangle_{\cG}=0
\qquad\text{for all } \bmx\in\cX.
\end{equation*}
Thus,
\begin{equation*}
f_{\cM}(\bmx)
=\langle \Phi_\bmx,\cM\rangle_{\cG}=\langle \Phi_\bmx,\cM_{\rm{eff}}+\cM_{\rm res}\rangle_{\cG}=\langle \Phi_\bmx,\cM_{\rm{eff}}\rangle_{\cG}=f_{\cM_{\rm{eff}}}(\bmx)
\end{equation*}
for all $\bmx\in\cX$, which completes the proof.

% ----------------------------------------------------------
\subsection{\bf Proof of \cref{prop:reproducing_property}}\label{sec:proof_reproducing_property}

Let $\cH_{K,0}:=\operatorname{span}_{\bbR}\{K(\bmx,\cdot):\bmx\in\cX\}$.
For any $g(\cdot)=\sum_{i=1}^M \alpha_i K(\bmx_i,\cdot)\in\cH_{K,0}$, we have
\begin{equation*}
g(x)=\sum_{i=1}^M \alpha_i K(\bmx_i,\bmx)
=
\left\langle
\sum_{i=1}^M \alpha_i K(\bmx_i,\cdot),\,K(\bmx,\cdot)
\right\rangle_{\cH_{K,0}}
=
\langle g,K(\bmx,\cdot)\rangle_{\cH_{K,0}}.
\end{equation*}
Moreover, $|g(\bmx)|\le \|g\|_{\cH_{K,0}}\,\|K(\bmx,\cdot)\|_{\cH_{K,0}}$, and $\|K(\bmx, \cdot) \|_{\cH_{K,0}}^2=K(\bmx,\bmx)<\infty$.
Thus, the evaluation functional at $\bmx$ is bounded on $\cH_{K,0}$. 
Now, let $f(\cdot)\in\cH_K$. 
Since $\cH_K$ is the completion of $\cH_{K,0}$, there exists a sequence $(f_m)_{m\ge1}\subset \cH_{K,0}$ such that
\begin{equation*}
\|f_m-f\|_{\cH_K}\to 0 \qquad \text{as } m\to\infty.
\end{equation*}
For each $m$, we have $f_m(\bmx)=\langle f_m,K(\bmx,\cdot)\rangle_{\cH_K}$.
By boundedness of the evaluation functional,
\begin{equation*}
f_m(\bmx)\to f(\bmx)\qquad \text{as } m\to\infty,
\end{equation*}
and by continuity of the inner product,
\begin{equation*}
\langle f_m,K(\bmx,\cdot)\rangle_{\cH_K}\to\langle f,K(\bmx,\cdot)\rangle_{\cH_K} \qquad \text{as } m\to\infty.
\end{equation*}
Therefore, $f(\bmx)=\langle f,K(\bmx,\cdot)\rangle_{\cH_K}$.
\qed

% ----------------------------------------------------------
\subsection{\bf Proof of \cref{prop:representer theorem}}\label{sec:proof of representer theorem}

First, existence can be checked directly.
The objective function in \eqref{minimization problem measurement} can be written as the quadratic functional
\[
\mathcal L_\lambda(\cM)
=
\left\langle
(\hat\Sigma_\Phi+\lambda I_{\cG_{\rm Herm}})\cM,
\cM
\right\rangle_\cG
-2\langle\hat g,\cM\rangle_\cG+c,
\]
where $c=M^{-1}\sum_{m=1}^{M}y_m^2$, and $\hat\Sigma_\Phi$ and $\hat g$ are defined in \eqref{operators}.
Since $\hat\Sigma_\Phi$ is positive semidefinite and $\lambda>0$, for every $\cM\in\cG_{\rm Herm}$,
\[
\left\langle
(\hat\Sigma_\Phi+\lambda I_{\cG_{\rm Herm}})\cM,
\cM
\right\rangle_\cG
\ge\lambda\|\cM\|_\cG^2.
\]
The operator $\hat\Sigma_\Phi+\lambda I_{\cG_{\rm Herm}}$ is bounded and self-adjoint, so this inequality implies that it has a bounded inverse satisfying
\[
\left\|
(\hat\Sigma_\Phi+\lambda I_{\cG_{\rm Herm}})^{-1}
\right\|_{\rm op}
\le\lambda^{-1}.
\]
Define
\[
\cM_*=
(\hat\Sigma_\Phi+\lambda I_{\cG_{\rm Herm}})^{-1}
\hat g.
\]
Expansion of the quadratic objective gives
\[
\begin{aligned}
\mathcal L_\lambda(\cM)
-\mathcal L_\lambda(\cM_*)
&=
\left\langle
(\hat\Sigma_\Phi+\lambda I_{\cG_{\rm Herm}})
(\cM-\cM_*),
\cM-\cM_*
\right\rangle_\cG\\
&\ge\lambda\|\cM-\cM_*\|_\cG^2.
\end{aligned}
\]
Therefore, $\cM_*$ is the unique minimizer.
We next establish its representer form.

Let $\cS_M=\operatorname{span}_{\bbR}\{\Phi_{\bmx_1},\dots,\Phi_{\bmx_M}\}$ be the finite-dimensional subspace of the real Hilbert space $\cG_{\rm{Herm}}$.
Since $\cS_M$ is finite-dimensional, it is closed. 
Hence, every minimizer $\tilde{\cM} \in \cG_{\rm{Herm}}$ can be decomposed as $\tilde{\cM}=\hat{\cM}+\cM_{\perp}$, where $\hat{\cM} \in \cS_M$ and $\cM_{\perp} \in {\cS_M}^{\perp}$.
Since $\langle \Phi_{\bmx_m}, \cM_{\perp}\rangle_{\cG}=0$ for all $m=1, \dots, M$,  we have $\langle \Phi_{\bmx_m}, \tilde{\cM} \rangle_{\cG}=\langle \Phi_{\bmx_m}, \hat{\cM} \rangle_{\cG}$.
Also, we have $\| \tilde{\cM}\|_{\cG}^2=\|\hat{\cM}\|_{\cG}^2+\|\cM_{\perp}\|_{\cG}^2$.
For $\tilde{\cM}$ to be the minimizer, $\cM_{\perp}$ should be $0$.
Therefore, $\tilde{\cM}=\hat{\cM} \in \cS_M$, and there exist coefficients $\alpha_1, \dots, \alpha_M \in \bbR$ such that 
\begin{equation*}
\hat{\cM}(t)=\sum_{m=1}^M \alpha_m \Phi_{\bmx_m}(t), \qquad t\in\cT.
\end{equation*}
\qed

% ----------------------------------------------------------
\subsection{\bf Proof of \cref{prop:operator estimator}}\label{sec:proof of operator estimator}

The objective function in \eqref{minimization problem measurement} can be written as the quadratic functional
\begin{equation*}
\mathcal L_\lambda(\cM)
=
\left\langle
(\hat\Sigma_\Phi+\lambda I_{\cG_{\rm Herm}})\cM,
\cM
\right\rangle_{\cG}
-2\langle\hat g,\cM\rangle_{\cG}+c,
\end{equation*}
where $c=M^{-1}\sum_{m=1}^M y_m^2$.
Its Fréchet derivative at $\cM\in\cG_{\rm Herm}$, evaluated in the direction $\cH\in\cG_{\rm Herm}$, is
\begin{equation*}
D\mathcal L_\lambda(\cM)[\cH]
=
2\left\langle
(\hat\Sigma_\Phi+\lambda I_{\cG_{\rm Herm}})\cM-\hat g,
\cH
\right\rangle_{\cG}.
\end{equation*}
Hence,
\begin{equation*}
\left\langle
(\hat\Sigma_\Phi+\lambda I_{\cG_{\rm Herm}})\cM_{\rm opt}
-\hat g,\cH
\right\rangle_{\cG}
=0
\qquad\text{for all }\cH\in\cG_{\rm Herm}.
\end{equation*}
Therefore,
$(\hat\Sigma_\Phi+\lambda I_{\cG_{\rm Herm}})
\cM_{\rm opt}=\hat g$,
which proves the proposition.
\qed

% ----------------------------------------------------------
\subsection{\bf Proof of \cref{prop:Representer form in the RKHS}}\label{sec:proof of Representer form in the RKHS}

By \cref{prop:representer theorem}, the minimizer $\cM_{\rm{opt}}$ of \eqref{minimization problem measurement} can be written as
\begin{equation}\label{cM_opt}
\cM_{\rm{opt}}(t)=\sum_{m=1}^M \alpha_m \Phi_{\bmx_m}(t),
\qquad t\in \cT,
\end{equation}
for some $\alpha_1,\dots,\alpha_M\in\bbR$. 
By \cref{thm:RKHS_equivalence2}, $\cM_{\rm opt}$ has the corresponding RKHS representative $f_{\rm opt}:=\Psi\cM_{\rm opt}\in\cH_K$.
Therefore, for any $\bmx\in\cX$,
\begin{equation}\label{f_opt representation proof}
\begin{aligned}
f_{\mathrm{opt}}(x)
&= \langle \Phi_\bmx,\cM_{\rm{opt}}\rangle_\cG \\
&= \left\langle \Phi_\bmx,\sum_{m=1}^M \alpha_m \Phi_{\bmx_m}\right\rangle_\cG \\
&= \sum_{m=1}^M \alpha_m \langle \Phi_\bmx,\Phi_{\bmx_m}\rangle_\cG \\
&= \sum_{m=1}^M \alpha_m K(\bmx, \bmx_m)\\
&= \sum_{m=1}^M \alpha_m K(\bmx_m, \bmx),
\end{aligned}
\end{equation}
where the last equality follows from the symmetry of $K$.
\qed

% ----------------------------------------------------------
\subsection{\bf Proof of \cref{prop:Covariance correspondence under Psi}}\label{sec:proof of Covariance correspondence under Psi}

Since $\Psi_n:\cH_{\Phi,n}\to \cH_{K,n}$ is linear and isometric for each $n$, it is bounded. 
Hence $\Psi_n$ can be interchanged with the Hilbert-space-valued expectation, and
\begin{equation*}
\mu_{K,n}=\bbE[K_{\bmX,n}]=\bbE[\Psi_n(\Phi_\bmX^{(n)})]=\Psi_n(\bbE[\Phi_\bmX^{(n)}])=\Psi_n(\mu_{\Phi,n}).
\end{equation*}

Next, let $f\in\cH_{K,n}$. 
Since $\Psi_n$ is bijective, there exists a unique $\cM\in \cH_{\Phi,n}$ such that $f=\Psi_n(\cM)$.
Using the isometric property of $\Psi_n$, we have
\begin{equation*}
\langle K_{\bmX,n}-\mu_{K,n}, f\rangle_{\cH_{K,n}}
=
\langle \Psi_n(\Phi_\bmX^{(n)}-\mu_{\Phi,n}), \Psi_n \cM\rangle_{\cH_{K,n}}
=
\langle \Phi_\bmX^{(n)}-\mu_{\Phi,n}, \cM\rangle_{\cG_n}.
\end{equation*}
Therefore,
\begin{equation}\label{Covariance correspondence under Psi C_kf eq}
\begin{aligned}
C_{K,n} f
&=
\bbE\Big[\langle K_{\bmX,n}-\mu_{K,n}, f\rangle_{\cH_{K,n}}\,(K_{\bmX,n}-\mu_{K,n})\Big] \\
&=
\bbE\Big[\langle \Phi_\bmX^{(n)}-\mu_{\Phi,n}, \cM\rangle_{\cG_n}\,\Psi_n(\Phi_\bmX^{(n)}-\mu_{\Phi,n})\Big] \\
&=
\Psi_n\Big(\bbE\big[\langle \Phi_\bmX^{(n)}-\mu_{\Phi,n}, \cM\rangle_{\cG_n}\,(\Phi_\bmX^{(n)}-\mu_{\Phi,n})\big]\Big) \\
&=
\Psi_n(C_{\Phi,n} \cM).
\end{aligned}
\end{equation}
Since $f=\Psi_n \cM$, \eqref{Covariance correspondence under Psi C_kf eq} implies that $C_{K,n} \Psi_n = \Psi_n C_{\Phi,n}$.
Because $\Psi_n$ is bijective, it follows that $C_{K,n} = \Psi_n\, C_{\Phi,n}\, \Psi_n^{-1}$.
\qed

% ----------------------------------------------------------
\subsection{\bf Proof of \cref{prop:Basic properties of the covariance operator C_Phi}}\label{sec:proof Basic properties of the covariance operator C_Phi}

We use standard properties of covariance operators for Hilbert-space-valued random elements; see, e.g., \cite{HsingEubank2015}.
For each $n$, let
$Z_n:=\Phi_\bmX^{(n)}-\mu_{\Phi,n}\in\cH_{\Phi,n}$.
Since $\sup_{n\ge1}\bbE\|\Phi_\bmX^{(n)}\|_{\cG_n}^2<\infty$, it follows that $\sup_{n\ge1}\bbE\|Z_n\|_{\cG_n}^2<\infty$.
We first show that $C_{\Phi,n}$ is bounded. 
For any $\cM\in\cH_{\Phi,n}$, we have
\begin{equation*}
\begin{aligned}
\|C_{\Phi,n}\cM\|_{\cG_n}
&=\left\|\bbE\left[\langle Z_n,\cM\rangle_{\cG_n}Z_n\right]\right\|_{\cG_n} \\
&\le\bbE\left[|\langle Z_n,\cM\rangle_{\cG_n}| \|Z_n\|_{\cG_n}\right] \\
&\le\bbE\|Z_n\|_{\cG_n}^2\|\cM\|_{\cG_n},
\end{aligned}
\end{equation*}
where the first inequality follows from the triangle inequality and the second from the Cauchy--Schwarz inequality.
Hence, for each $n$, $\|C_{\Phi,n}\|_{\rm{op}}\le\bbE\|Z_n\|_{\cG_n}^2<\infty$.

For any $\cM,\cM'\in\cH_{\Phi,n}$,
\begin{equation*}
\begin{aligned}
\langle C_{\Phi,n}\cM,\cM'\rangle_{\cG_n}&=\left\langle\bbE[\langle Z_n,\cM\rangle_{\cG_n}Z_n],\cM'\right\rangle_{\cG_n} \\
&=\bbE[\langle Z_n,\cM\rangle_{\cG_n}\langle Z_n,\cM'\rangle_{\cG_n}]\\
&=\bbE[\langle \cM,Z_n\rangle_{\cG_n}\langle Z_n,\cM'\rangle_{\cG_n}] \\
&=\langle \cM,C_{\Phi,n}\cM'\rangle_{\cG_n}.
\end{aligned}
\end{equation*}
Here, the second equality follows from the following standard fact. 
For fixed $\cM'\in\cH_{\Phi,n}$, the map
\begin{equation*}
T_{\cM'}:\cH_{\Phi,n}\to\bbR,\qquad
T_{\cM'}(w):=\langle w,\cM'\rangle_{\cG_n},
\end{equation*}
is a bounded linear functional. 
Hence, for any integrable $\cH_{\Phi,n}$-valued random element $W$, $T_{\cM'}(\bbE[W])=\bbE[T_{\cM'}(W)]$.
Applying this with $W=\langle Z_n,\cM\rangle_{\cG_n}Z_n$ gives the second equality. 
The third equality uses that $\cH_{\Phi,n}$ is a real Hilbert space, and the fourth equality follows by the same bounded-functional argument.
Moreover, $C_{\Phi,n}$ is positive semidefinite, since
\begin{equation*}
\langle C_{\Phi,n}\cM,\cM\rangle_{\cG_n}=\bbE\left[\langle Z_n,\cM\rangle_{\cG_n}^2\right]\ge 0
\end{equation*} for every $\cM\in\cH_{\Phi,n}$.

It remains to show that $C_{\Phi,n}$ is trace-class.
Let $\{\mathsf{e}_{j,n}\}_{j\in\mathcal I_n}$ be an
arbitrary orthonormal basis of the full space
$\cH_{\Phi,n}$; $\mathcal I_n$ may be finite or countable.
By the definition of $C_{\Phi,n}$,
$\langle C_{\Phi,n}\mathsf{e}_{j,n},\mathsf{e}_{j,n}\rangle_{\cG_n}
=\bbE[\langle Z_n,\mathsf{e}_{j,n}\rangle_{\cG_n}^2]$.
Hence, by Tonelli's theorem and Parseval's identity,
\begin{equation*}
\begin{aligned}
\sum_{j\in\mathcal I_n}\langle C_{\Phi,n}\mathsf{e}_{j,n},\mathsf{e}_{j,n}\rangle_{\cG_n}
&=\sum_{j\in\mathcal I_n}\bbE\left[\langle Z_n,\mathsf{e}_{j,n}\rangle_{\cG_n}^2\right] \\
&=\bbE\left[\sum_{j\in\mathcal I_n}\langle Z_n,\mathsf{e}_{j,n}\rangle_{\cG_n}^2\right] \\
&=\bbE\|Z_n\|_{\cG_n}^2<\infty.
\end{aligned}
\end{equation*}
Therefore, $\operatorname{tr}(C_{\Phi,n})<\infty$, so \(C_{\Phi,n}\) is trace-class.
Since every trace-class operator on a Hilbert space is compact, $C_{\Phi,n}$ is compact.
\qed

% ----------------------------------------------------------
\subsection{\bf Proof of \cref{prop:centering equivalence}}\label{sec:proof of centering equivalence}

We first minimize the objective with respect to the intercept while keeping $\cM$ arbitrary.
As a function of the intercept $\alpha$, the objective $\cL_{\lambda,n}(\alpha,\cM)$ is a quadratic polynomial. 
Differentiating with respect to $\alpha$ gives the unique minimizer
\begin{equation}\label{minimizer of l_1 wrt to alpha}
\alpha(\cM)=\bar Y-\langle\bar\Phi_\bmX^{(n)},\cM\rangle_{\cG_n}.
\end{equation}
Substituting this expression back into $\cL_{\lambda,n}$ yields, for every $\cM\in\cG_{{\rm Herm},n}$,
\begin{equation}\label{l_1 equals l_2}
\cL_{\lambda,n}(\alpha(\cM),\cM)=\cL_{\lambda,n}^{c}(\cM).
\end{equation}
Thus, the intercept-adjusted training problem reduces to minimizing the centered objective over $\cM$. 
Hence,
\begin{equation*}
\hat{\cM}_{\lambda,n}\in\argmin_{\cM\in\cG_{{\rm Herm},n}}\cL_{\lambda,n}^{c}(\cM).
\end{equation*}

To verify existence, project $\cM$ onto the finite-dimensional span of the centered training features. This preserves every fitted residual and does not increase $\|\cM\|_\cG^2$. On that span, the objective is continuous and coercive because $\lambda>0$, so it attains a minimum. The positive quadratic penalty makes the objective strictly convex, hence the minimizer is unique.

Therefore,
\begin{equation*}
\hat{\cM}_{\lambda,n}=\arg\min_{\cM\in\cG_{{\rm Herm},n}}\cL_{\lambda,n}^{c}(\cM).
\end{equation*}
Finally, substituting $\hat{\cM}_{\lambda,n}$ into \eqref{minimizer of l_1 wrt to alpha} gives $\hat{\alpha}_{0,\lambda,n}=\bar Y-\langle\bar\Phi_\bmX^{(n)},\hat{\cM}_{\lambda,n}\rangle_{\cG_n}$.
\qed

% ----------------------------------------------------------
\subsection{\bf Proof of \cref{prop:representer theorem for the centered problem}}\label{sec:proof of representer theorem for the centered problem}

The proof is the same orthogonal-projection argument as in the proof of \cref{prop:representer theorem}, applied to the centered training features. 
Let
\begin{equation*}
S_{M,c}^{(n)}:=\operatorname{span}_{\bbR}\{\Phi_{\bmX_1}^{(n)}-\bar\Phi_\bmX^{(n)},\ldots,\Phi_{\bmX_M}^{(n)}-\bar\Phi_\bmX^{(n)}\}
\end{equation*}
be the finite-dimensional subspace of the real Hilbert space $\cG_{{\rm Herm},n}$. 
Since $S_{M,c}^{(n)}$ is finite-dimensional, it is closed. 
Hence, every $\cM\in\cG_{{\rm Herm},n}$ admits the orthogonal decomposition
\begin{equation*}
\cM=\cM_S+\cM_\perp,\qquad\cM_S\in S_{M,c}^{(n)},\quad\cM_\perp\in (S_{M,c}^{(n)})^\perp .
\end{equation*}
For each $m=1,\ldots,M$, $\langle\Phi_{X_m}^{(n)}-\bar\Phi_\bmX^{(n)},\cM\rangle_{\cG_n}=\langle\Phi_{\bmX_m}^{(n)}-\bar\Phi_\bmX^{(n)},\cM_S\rangle_{\cG_n}$.
On the other hand, $\|\cM\|_{\cG_n}^2=\|\cM_S\|_{\cG_n}^2+\|\cM_\perp\|_{\cG_n}^2$.
Since $\lambda>0$, any nonzero $\cM_\perp$ increases the regularization term without changing the fitted values. 
Therefore, the minimizer must satisfy $\cM_\perp=0$, and hence $\hat{\cM}_{\lambda,n}\in S_{M,c}^{(n)}$.
The stated expansion follows from the definition of $S_{M,c}^{(n)}$.
\qed
% ----------------------------------------------------------
\subsection{\bf Proof of \cref{prop:Optimal solutions on cH_Phi and cH_K}}\label{sec:proof of Optimal solutions on cH_Phi and cH_K }

Fix $n$. 
By \cref{prop:centering equivalence}, it suffices to work with the centered regularized objective $\cL_{\lambda,n}^{c}$. 
By \cref{prop:representer theorem for the centered problem}, the minimizer belongs to $\cH_{\Phi,n}$. 
Thus, we restrict $\cL_{\lambda,n}^{c}$ to $\cH_{\Phi,n}$.
Since each centered training feature lies in $\cH_{\Phi,n}$,
the full coefficient can be replaced by $P_{\Phi,n}\cM_{0,n}$
inside its inner product. Write
$b_n:=\hat C_{\Phi,n}P_{\Phi,n}\cM_{0,n}+\hat g_{\Phi,n}
\in\cH_{\Phi,n}$. Using the centered regression identity
$Y_m-\bar Y=\langle\Phi_{\bmX_m}^{(n)}-\bar\Phi_\bmX^{(n)},
P_{\Phi,n}\cM_{0,n}\rangle_{\cG_n}
+(\varepsilon_m-\bar\varepsilon)$, the objective can be written,
up to a constant independent of $\cM$, as
\begin{equation*}
\begin{aligned}
\cL_{\lambda,n}^{c}(\cM)
&=\langle(\hat C_{\Phi,n}+\lambda I_{\cH_{\Phi,n}})
\cM,\cM\rangle_{\cG_n}\\
&\quad-2\langle b_n,\cM\rangle_{\cG_n}+c,
\end{aligned}
\end{equation*}
where $c=M^{-1}\sum_{m=1}^M (Y_m-\bar{Y})^2$.
Its Fréchet derivative at $\cM\in\cH_{\Phi,n}$, evaluated in the direction $\cH\in\cH_{\Phi,n}$, is
\begin{equation*}
D\cL_{\lambda,n}^{c}(\cM)[\cH]
=2\left\langle(\hat C_{\Phi,n}+\lambda I_{\cH_{\Phi,n}})
\cM-b_n,\cH\right\rangle_{\cG_n}.
\end{equation*}
Hence,
\begin{equation*}
\hat{\cM}_{\lambda,n}
=(\hat C_{\Phi,n}+\lambda I_{\cH_{\Phi,n}})^{-1}b_n.
\end{equation*}

Next, we show the RKHS identities. 
Since $\Psi_n(\Phi_\bmx^{(n)})=K_{\bmx,n}$, linearity gives
\begin{equation*}
\Psi_n(\bar\Phi_\bmX^{(n)})=\bar K_n,\qquad\Psi_n(\Phi_{\bmX_m}^{(n)}-\bar\Phi_\bmX^{(n)})=K_{\bmX_m,n}-\bar K_n.
\end{equation*}
Therefore,
\begin{equation*}
\Psi_n(\hat g_{\Phi,n})=\frac1M\sum_{m=1}^M(\varepsilon_m-\bar\varepsilon)(K_{\bmX_m,n}-\bar K_n)=\hat g_{K,n}.
\end{equation*}
Let $f\in \cH_{K,n}$ and write $\cM=\Psi_n^{-1}f\in \cH_{\Phi,n}$. 
Then,
\begin{equation}\label{proof of Optimal solutions on cH_Phi and cH_K eq1}
\begin{aligned}
(\Psi_n\hat C_{\Phi,n}\Psi_n^{-1})f
&=
\Psi_n(\hat C_{\Phi,n} \cM)\\
&=
\Psi_n\left(
\frac1M\sum_{m=1}^M
\langle \Phi_{\bmX_m}^{(n)}-\bar\Phi_\bmX^{(n)},\cM\rangle_{\cG_n}
(\Phi_{\bmX_m}^{(n)}-\bar\Phi_\bmX^{(n)})
\right)\\
&=
\frac1M\sum_{m=1}^M
\langle \Phi_{\bmX_m}^{(n)}-\bar\Phi_\bmX^{(n)},\cM\rangle_{\cG_n}
(K_{\bmX_m,n}-\bar{K}_n)\\
&=\frac1M\sum_{m=1}^M
\langle K_{\bmX_m,n}-\bar{K}_n,f\rangle_{\cH_{K,n}}(K_{\bmX_m,n}-\bar{K}_n)\\
&=\hat{C}_{K,n} f,
\end{aligned}
\end{equation}
where the fourth equality follows from the isometry of $\Psi_n$.
Since \eqref{proof of Optimal solutions on cH_Phi and cH_K eq1} holds for every $f\in \cH_{K,n}$, we obtain $\hat C_{K,n}=\Psi_n\hat{C}_{\Phi,n}\Psi_n^{-1}$.
Finally, $f_{0,n}=\tilde\Psi_n(\cM_{0,n})
=\Psi_n(P_{\Phi,n}\cM_{0,n})$. Therefore, applying $\Psi_n$
to \eqref{hat_cM_lambda} and using
\eqref{empirical operators transformation} gives \eqref{hat_f_lambda}.
\qed

% -----------------------------------------------------------
\subsection{\bf Proof of \cref{prop:verified_step_input}}
\label{sec:proof_verified_step_input}

Fix $\varrho\in[0,0.75]$, an integer $n\ge1$,
and $\mathsf{e}\in\{1,2\}$. 
Write $n_{\rm act}=qm$ and $\mathcal S=\{-1,1\}^{4}$.
The uniform distribution of the initial sign and
the Markov transitions in
\eqref{eq:verified_markov_transition} give
the following joint probability for each
$\mathbf w=(w_1,\ldots,w_4)^\top\in\mathcal S$:
\begin{equation}\label{eq:verified_sign_pattern_probability}
p_\varrho(\mathbf w)
=\frac12\prod_{j=1}^{3}
\frac{1+\varrho w_jw_{j+1}}{2}
\ge p_*:=\frac1{1024}.
\end{equation}
The sign vectors are independent across distinct
intervals. Each coordinate has a symmetric marginal
distribution, with $\bbE_\varrho W_{ikj}=0$ and
$\bbE_\varrho(W_{ikj}W_{ik\ell})
=\varrho^{|j-\ell|}$.

At a fixed interval $\mathcal{I}_k$, the input is constant and equal to
$\delta_k\mathbf{w}$ whenever the sign vector takes the value
$\mathbf{w}\in\mathcal{S}$. 
For a constant input $\mathbf v\in\mathbb R^4$, define the
active density operator for encoding $\mathsf e\in\{1,2\}$ by
\[
\begin{aligned}
\tilde\rho_{\mathsf e,n}(\mathbf v)
&:=
\left[u_{q,m}^{(\mathsf e)}(\mathbf A_q\mathbf v)\right]^{\otimes m}
\left(|0\rangle\langle0|\right)^{\otimes qm}
\left(
\left[u_{q,m}^{(\mathsf e)}(\mathbf A_q\mathbf v)\right]^{\otimes m}
\right)^\dagger\\
&=
\left[
u_{q,m}^{(\mathsf e)}(\mathbf A_q\mathbf v)
\left(|0\rangle\langle0|\right)^{\otimes q}
\left(u_{q,m}^{(\mathsf e)}(\mathbf A_q\mathbf v)\right)^\dagger
\right]^{\otimes m}.
\end{aligned}
\]
For each interval $\mathcal I_k$, write
\[
R_{\mathsf e,n,k}(\mathbf w)
:=
\tilde\rho_{\mathsf e,n}(\delta_k\mathbf w),
\qquad
\mathbf w\in\mathbb R^4.
\]
Thus, $R_{\mathsf e,n,k}(\mathbf w)$ acts only on the
$n_{\rm act}$ active qubits.
Set $P_{0,n}=\left(|0\rangle\langle0|\right)^{\otimes(n-n_{\rm act})}$, with $P_{0,n}=1$ when $n=n_{\rm act}$.
For $t\in\mathcal I_k$, the full feature satisfies $\Phi_{\mathbf X_i,\mathsf e}^{(n)}(t)=R_{\mathsf e,n,k}(\mathbf W_{ik})\otimes P_{0,n}$.
Since $\operatorname{tr}(P_{0,n}^2)=1$,
the map $A\mapsto A\otimes P_{0,n}$ preserves
Hilbert--Schmidt inner products and positive
covariance eigenvalues.
The expectation of the active density operator under the sign distribution is
\[
\mathbb{E}_{\varrho}
\left[
R_{\mathsf{e},n,k}(\mathbf{W}_{ik})
\right]
=
\sum_{\mathbf{w}\in\mathcal{S}}
p_{\varrho}(\mathbf{w})
R_{\mathsf{e},n,k}(\mathbf{w}).
\]

Let $\Gamma_{\mathsf{e},n,k,\varrho}$ be the covariance
operator of $R_{\mathsf{e},n,k}(\mathbf W_{ik})$ on the
real Hilbert space of Hermitian matrices on the active
qubits, equipped with the Hilbert--Schmidt inner product.
Let $\mathbf{1}_{\mathcal I_k}(t)$ denote the indicator
function of $\mathcal I_k$: it equals $1$ for
$t\in\mathcal I_k$ and $0$ otherwise.
Write
\[
\Delta R_{\mathsf e,n,i,k}
:=
R_{\mathsf{e},n,k}(\mathbf{W}_{ik})
-
\mathbb{E}_{\varrho}
\left[
R_{\mathsf{e},n,k}(\mathbf{W}_{ik})
\right].
\]
With
$\mu_{\Phi,\mathsf e,n}
=\mathbb E_\varrho\left[\Phi_{\mathbf X_i,\mathsf e}^{(n)}\right]$,
the full centered feature has the representation
\begin{equation}
\label{eq:verified_feature_decomposition}
\Phi_{\mathbf X_i,\mathsf e}^{(n)}
-\mu_{\Phi,\mathsf e,n}
=
\sum_{k\ge1}\mathbf{1}_{\mathcal I_k}
\left(\Delta R_{\mathsf e,n,i,k}\otimes P_{0,n}\right).
\end{equation}
The feature on the zero-input region is deterministic
and therefore vanishes after centering.
For a Hermitian matrix $A$ on the active qubits, define
$J_kA\in\mathcal G_{\mathrm{Herm},n}$ by
\[
(J_kA)(t)
:=
\ell_k^{-1/2}\mathbf{1}_{\mathcal I_k}(t)
\left(A\otimes P_{0,n}\right).
\]
Since $|\mathcal I_k|=\ell_k$ and
$\operatorname{tr}(P_{0,n}^2)=1$,
\[
\|J_kA\|_{\mathcal G_n}^{2}
=\|A\|_{HS}^{2}\operatorname{tr}(P_{0,n}^2)
=\|A\|_{HS}^{2}.
\]

More explicitly, disjointness and $\operatorname{tr}(P_{0,n}^2)=1$ give
\begin{equation}\label{eq:interval-isometries-orthogonality}
\langle J_kA,J_lB\rangle_{\cG_n}
=\mathbf1_{\{k=l\}}\langle A,B\rangle_{HS}.
\end{equation}
Thus, every $J_k$ is an isometry and the ranges are mutually orthogonal.

 Moreover,
\[
\mathbf{1}_{\mathcal I_k}
\left(\Delta R_{\mathsf e,n,i,k}\otimes P_{0,n}\right)
=
J_k\bigl(\sqrt{\ell_k}\,\Delta R_{\mathsf e,n,i,k}\bigr).
\]
Since the matrices $\Delta R_{\mathsf e,n,i,k}$ are centered and independent
across $k$, all cross-interval covariance terms vanish. 
The covariance of $\sqrt{\ell_k}\,\Delta R_{\mathsf e,n,i,k}$ is $\ell_k\Gamma_{\mathsf{e},n,k,\varrho}$.

For this decomposition, first regard the covariance as an operator $\tilde C_{\Phi,n}$ on all of $\cG_{{\rm Herm},n}$, extending $C_{\Phi,n}$ by zero on $\cH_{\Phi,n}^{\perp}$. 
Orthogonality and independence give
\[
\widetilde C_{\Phi,n}=\sum_{k\ge1}\ell_kJ_k\Gamma_{\mathsf e,n,k,\varrho}J_k^\dagger.
\]
Every encoded density is pure, and hence
\[
\begin{aligned}
\operatorname{tr}(\Gamma_{\mathsf e,n,k,\varrho})&=\bbE_\varrho\left[\left\|R_{\mathsf e,n,k}(\mathbf W_{ik})-\bbE_\varrho[R_{\mathsf{e},n,k}(\mathbf W_{ik})]\right\|_{HS}^{2}\right]\\
&\le\bbE_\varrho\left[\|R_{\mathsf e,n,k}(\mathbf W_{ik})\|_{HS}^{2}\right]=1.
\end{aligned}
\]
In particular, all eigenvalues of $\Gamma_{\mathsf e,n,k,\varrho}$ are at most one.
Since each $J_k$ is an isometry and $\sum_{k\ge1}\ell_k=1/2$, we have
\[
\sum_{k\ge1}\operatorname{tr}\left(\ell_kJ_k\Gamma_{\mathsf e,n,k,\varrho}J_k^\dagger\right)
=\sum_{k\ge1}\ell_k\operatorname{tr}(\Gamma_{\mathsf e,n,k,\varrho})\le\frac12.
\]
Thus, the operator series converges in trace norm.
Every eigenvector satisfies $v=s^{-1}\tilde C_{\Phi,n}v\in\cH_{\Phi,n}$ for its eigenvalue $s>0$. Thus, restriction to $\cH_{\Phi,n}$ preserves all positive eigenvalues, even though the full range of an individual $J_k$ need not lie in that subspace.

Thus, the positive eigenvalues of the feature covariance are
obtained by collecting the positive eigenvalues of
$\ell_k\Gamma_{\mathsf{e},n,k,\varrho}$ over $k\ge1$,
counting multiplicities.
The feature covariance and the covariance operator on the RKHS
$\mathcal{H}_{K,n}$ have the same positive eigenvalues.
Consequently, before ordering, the positive population covariance
eigenvalues form the multiset
\begin{equation}
\label{eq:verified_step_spectrum}
\left\{
\ell_k\lambda_a(\Gamma_{\mathsf{e},n,k,\varrho})
:
k\ge1,\quad
1\le a\le
\operatorname{rank}(\Gamma_{\mathsf{e},n,k,\varrho})
\right\}.
\end{equation}
The support has 16 patterns, so
$\operatorname{rank}(\Gamma_{\mathsf{e},n,k,\varrho})
\le15$.

The all-positive and all-negative patterns
each have probability
$p_+=p_-=(1+\varrho)^3/16\ge1/16$.
Let $\mathbf{1}_4=(1,1,1,1)^{\mathsf T}$ denote the all-positive sign vector. 
Let
\[
F_{\mathsf e,n,k}
:=
\operatorname{tr}\!\left\{
R_{\mathsf e,n,k}(\mathbf{1}_4)
R_{\mathsf e,n,k}(-\mathbf{1}_4)
\right\}.
\]
For an independent copy $\mathbf{W}_{ik}'$ of
$\mathbf{W}_{ik}$, we have
\[
\begin{aligned}
\operatorname{tr}(\Gamma_{\mathsf{e},n,k,\varrho})
&=
\frac{1}{2}
\mathbb{E}_{\varrho}
\left[
\left\|
R_{\mathsf{e},n,k}(\mathbf{W}_{ik})
-
R_{\mathsf{e},n,k}(\mathbf{W}_{ik}')
\right\|_{HS}^{2}
\right]\\
&\ge
p_+p_-
\Bigl\|R_{\mathsf e,n,k}(\mathbf{1}_4)-R_{\mathsf e,n,k}(-\mathbf{1}_4)
\Bigr\|_{HS}^{2}\\
&=
2p_+p_-
\left(1-F_{\mathsf e,n,k}\right).
\end{aligned}
\]
The all-positive and all-negative patterns alone provide a lower
bound for the variance, while the remaining $14$ patterns may
contribute additional nonzero directions.

Set $a=\delta_k\in\{1/2,1\}$. For the two
patterns above, the preprocessed inputs
are opposite: for $n_{\rm act}=1,2$ they are
$(\pm2a)$ and $(\pm2a,0)$, respectively,
and for $n_{\rm act}=4m$ they are
$(\pm a,\pm a,\pm a,\pm a)$.
The linear E1 and E2 phase differences
are identical for this pair. In E2, each
quadratic pair product is the same for
the two opposite inputs and therefore
cancels from their phase difference.
For $\gamma=1$, both block encodings therefore give
\begin{equation}\label{eq:verified_fidelity_formula}
F_{\mathsf{e},n,k}=
\begin{cases}
\cos^2(2a),&n_{\rm act}=1,2,\\
\cos^{8m}(a/\sqrt m),&n_{\rm act}=4m.
\end{cases}
\end{equation}
Both $\cos^2(1)$ and $\cos^2(2)$ are less
than $e^{-1}$. 
Moreover,
$\cos x\le e^{-x^2/2}$ for $0\le x\le1$,
so the second line is at most
$e^{-4a^2}\le e^{-1}$. 
Thus,
$1-F_{\mathsf{e},n,k}\ge 1-e^{-1}$ uniformly in $\mathsf{e},n,k,\varrho$.
Using $p_+p_-\ge1/256$ and
$\operatorname{rank}(\Gamma_{\mathsf{e},n,k,\varrho})\le15$ gives
\begin{equation}\label{eq:verified_uniform_fidelity_bound}
\lambda_{\max}(\Gamma_{\mathsf{e},n,k,\varrho})
\ge\frac{\operatorname{tr}(\Gamma_{\mathsf{e},n,k,\varrho})}{15}
\ge\frac{1-e^{-1}}{1920}=:d_->0.
\end{equation}

At least one eigenvalue from each of the
first $j$ intervals is at least
$d_-\ell_j$, giving
$s_{j,\mathsf{e},n,\varrho}\ge d_-\ell_j$.
For each interval $\mathcal{I}_k$, the block
$\ell_k\Gamma_{\mathsf{e},n,k,\varrho}$ has at most $15$
positive eigenvalues, each bounded above by $\ell_k$.
Thus, with $\eta_j=\lceil j/15\rceil$, only the first $\eta_j-1$
intervals can contribute eigenvalues exceeding $\ell_{\eta_j}$.
They contribute at most $15(\eta_j-1)<j$ eigenvalues, so
\[
s_{j,\mathsf{e},n,\varrho}
\le \ell_{\lceil j/15\rceil}
\le 15^{2r}\ell_j.
\]
Thus, the constants in \cref{prop:verified_step_input}
may be chosen as $c_-=d_-=(1-e^{-1})/1920$
and $c_+=15^{2r}$.
Since $\ell_j=j^{-2r}/(2\sum_{h\ge1}h^{-2r})$,
the positive spectrum is infinite and
(A1) holds with $r_1=r_2=r$ and $a_n=1$
for the original fixed-strength encodings. The
phase-scaled $a_n=1/n$ construction is verified
separately in the main text.

For (A2), fix an element $f$ of the RKHS
$\mathcal H_{K,n}$, and let $G_f\in\cG_{\rm Herm,n}$
be a feature-space representative such that
\[
f(\mathbf x)
=
\left\langle
G_f,\Phi_{\mathbf x,\mathsf e}^{(n)}
\right\rangle_{\mathcal G_n}.
\]
For $\mathbf w\in\mathcal S$, define
\[
h_k(\mathbf w)
:=
\int_{\mathcal{I}_k}
\left\langle
G_f(t),
R_{\mathsf e,n,k}(\mathbf w)\otimes P_{0,n}
\right\rangle_{HS}\,dt,
\qquad
Z_k
:=
h_k(\mathbf W_{ik})
-
\mathbb E_\varrho[h_k(\mathbf W_{ik})].
\]
The feature on the zero-input region is deterministic and
therefore vanishes after centering. 
Hence,
\[
f(\mathbf X_i)-\mathbb E_\varrho[f(\mathbf X_i)]
=
\sum_{k\ge1}Z_k.
\]
The variables $Z_k$ are independent across $k$ and have
mean zero.
By \eqref{eq:verified_sign_pattern_probability}, every
$\mathbf w\in\mathcal S$ has probability at least $p_*$.
Consequently, for any mean-zero real-valued function $Z$
on $\mathcal S$,
\[
|Z(\mathbf w)|^2
\le
\frac{\mathbb E_\varrho[Z^2]}{p_*}
\quad\text{for every }\mathbf w\in\mathcal S,
\qquad
\mathbb E_\varrho[Z^4]
\le
p_*^{-1}
\bigl(\mathbb E_\varrho[Z^2]\bigr)^2.
\]
For a finite partial sum $T_N=\sum_{k=1}^N Z_k$,
independence and $\mathbb E_\varrho[Z_k]=0$ yield
\[
\begin{aligned}
\mathbb E_\varrho[T_N^4]
&=
\sum_{k=1}^N\mathbb E_\varrho[Z_k^4]
+
6\sum_{k<l}
\mathbb E_\varrho[Z_k^2]\,
\mathbb E_\varrho[Z_l^2]\\
&\le
\max\{3,p_*^{-1}\}
\bigl(\mathbb E_\varrho[T_N^2]\bigr)^2\\
&=
1024\bigl(\mathbb E_\varrho[T_N^2]\bigr)^2.
\end{aligned}
\]
The centered feature is square-integrable, so $T_N$ converges in
$L_2$. Applying the same fourth-moment bound to
$T_L-T_N$, for $L>N$, shows that $(T_N)_{N\ge1}$ is Cauchy in
$L_4$. Passing to the limit proves (A2), uniformly in
$\mathsf{e}$, $n$, $\varrho$, and $f$.
\qed

% ----------------------------------------------------------
\subsection{\bf Proof of \cref{prop:phase_scaled_step_input}}
\label{sec:proof_phase_scaled_step_input}

Fix $\varrho\in[0,0.75]$, $n\ge1$, and
$\mathsf e\in\{1,2\}$. Write $n_{\rm act}=qm$ and
$\mathcal S=\{-1,1\}^{4}$. Recall that
$a_n=n^{-1}$ and $t_n=(2\sqrt n)^{-1}$, so
$t_n^2=a_n/4$.
For $\mathbf z=(z_1,\ldots,z_q)^{\mathsf T}$,
the phase-scaled block operators are
\begin{equation}\label{eq:scaled_block_operators_proof}
\begin{aligned}
D_{q,m}^{(a)}(\mathbf z)
&:=\exp\Biggl\{\frac{it_n}{2\sqrt m}
\Biggl[\sum_{j=1}^{q}z_j\sigma_z^{(j)}\\
&\qquad+\sum_{1\le j<l\le q}
z_jz_l\sigma_z^{(j)}\sigma_z^{(l)}
\Biggr]\Biggr\},\\
u_{q,m}^{(1,a)}(\mathbf z)
&:=\bigotimes_{j=1}^{q}
R_Y\!\left(\frac{t_nz_j}{\sqrt m}\right),\\
u_{q,m}^{(2,a)}(\mathbf z)
&:=D_{q,m}^{(a)}(\mathbf z)H^{\otimes q}.
\end{aligned}
\end{equation}
In particular, the full encoding unitary is
\begin{equation}\label{eq:scaled_full_unitary_proof}
U_n^{(\mathsf e,a)}(\mathbf v)=\left[u_{q,m}^{(\mathsf e,a)}(\mathbf A_q\mathbf v)\right]^{\otimes m}\otimes I_2^{\otimes(n-n_{\rm act})}.
\end{equation}
To work on the active qubits, define the block
density operator and the interval density operator by
\[
\begin{aligned}
B_{\mathsf e,\mathbf z}
&:=u_{q,m}^{(\mathsf e,a)}(\mathbf z)
(|0\rangle\langle0|)^{\otimes q}
\bigl(u_{q,m}^{(\mathsf e,a)}(\mathbf z)\bigr)^\dagger,\\
R_{\mathsf e,n,k}^{(a)}(\mathbf w)
&:=\bigl[B_{\mathsf e,\mathbf A_q(\delta_k\mathbf w)}\bigr]^{\otimes m},
\qquad \mathbf w\in\mathbb R^4.
\end{aligned}
\]
Thus, $R_{\mathsf e,n,k}^{(a)}(\mathbf w)$ acts on
the $n_{\rm act}$ active qubits. 
Here and below, $\mathbf0$ denotes the zero vector
of the dimension required by its argument:
$\mathbf0\in\mathbb R^q$ in $B_{\mathsf e,\mathbf0}$
and $\mathbf0\in\mathbb R^4$ in
$R_{\mathsf e,n,k}^{(a)}(\mathbf0)$.
With $P_{0,n}$ as
in the proof of \cref{prop:verified_step_input},
for $t\in\mathcal I_k$ we have
$\Phi_{\mathbf X_i,\mathsf e}^{(n,a)}(t)
=R_{\mathsf e,n,k}^{(a)}(\mathbf W_{ik})\otimes P_{0,n}$.

Let $\Gamma_{\mathsf e,n,k,\varrho}^{(a)}$ be the
covariance operator of
$R_{\mathsf e,n,k}^{(a)}(\mathbf W_{ik})$ on the
real Hilbert space of Hermitian matrices on the active
qubits, with its Hilbert--Schmidt inner product.
The sign vectors are independent across $k$;
by \eqref{eq:verified_sign_pattern_probability},
every $\mathbf w\in\mathcal S$ has probability at
least $p_*=1/1024$.
Writing
\[
\Delta R_{\mathsf e,n,i,k}^{(a)}
:=R_{\mathsf e,n,k}^{(a)}(\mathbf W_{ik})
-\mathbb E_\varrho\left[
R_{\mathsf e,n,k}^{(a)}(\mathbf W_{ik})\right],
\]
the centered feature on $\mathcal I_k$ equals
$\mathbf{1}_{\mathcal I_k}
(\Delta R_{\mathsf e,n,i,k}^{(a)}\otimes P_{0,n})$;
it vanishes after centering on the zero-input region.
The isometries $J_k$ from the proof of
\cref{prop:verified_step_input} give
\[
\mathbf{1}_{\mathcal I_k}
(\Delta R_{\mathsf e,n,i,k}^{(a)}\otimes P_{0,n})
=J_k(\sqrt{\ell_k}\,\Delta R_{\mathsf e,n,i,k}^{(a)}).
\]
Their ranges are mutually orthogonal, and independence
eliminates cross-interval covariance terms. As in that
proof, the positive population covariance eigenvalues,
before ordering, form the multiset
\begin{equation}\label{eq:scaled_interval_spectrum_proof}
\left\{
\ell_k\lambda_a(\Gamma_{\mathsf e,n,k,\varrho}^{(a)}):
k\ge1,\quad
1\le a\le\operatorname{rank}(\Gamma_{\mathsf e,n,k,\varrho}^{(a)})
\right\}.
\end{equation}
The $16$ possible sign patterns imply
$\operatorname{rank}(\Gamma_{\mathsf e,n,k,\varrho}^{(a)})\le15$.

We bound the interval covariance from above.
For $\mathbf w\in\mathcal S$, set
$\mathbf z=\mathbf A_q(\delta_k\mathbf w)
=(z_1,\ldots,z_q)^{\mathsf T}$.
The preprocessing matrices yield $|z_j|\le2$
for $q=1,2$ and $|z_j|\le1$ for $q=4$.
Let $\mathbf S=(S_1,\ldots,S_q)^{\mathsf T}$
have independent uniform signs, and let $\mathbf S'$
be an independent copy. These auxiliary signs are
distinct from the input signs $\mathbf W_{ik}$.
For E2$^{(a)}$, recall the phase polynomial
\[
\tilde h_{\mathbf z}(\mathbf s)
=\sum_{j=1}^qz_js_j
+\sum_{1\le j<l\le q}z_jz_ls_js_l.
\]
Distinct sign monomials are orthogonal in
$L_2$ under the uniform distribution. Hence,
\[
\begin{aligned}
\mathbb E_{\mathbf S}\tilde h_{\mathbf z}(\mathbf S)&=0,\\
\operatorname{Var}_{\mathbf S}
\{\tilde h_{\mathbf z}(\mathbf S)\}
&=\sum_{j=1}^qz_j^2
+\sum_{1\le j<l\le q}z_j^2z_l^2\le24.
\end{aligned}
\]
Indeed, the corresponding bounds are $4$, $24$,
and $10$ for $q=1,2,4$, respectively.

We now identify the block overlap appearing in this
variance calculation. Label each computational basis
vector by its $\sigma_z$ eigenvalues:
$\sigma_z^{(j)}|\mathbf s\rangle
=s_j|\mathbf s\rangle$, with
$\mathbf s\in\{-1,1\}^q$.
Since $H^{\otimes q}|0\rangle^{\otimes q}
=2^{-q/2}\sum_{\mathbf s}|\mathbf s\rangle$,
\eqref{eq:scaled_block_operators_proof} gives
\[
\begin{aligned}
|\psi_{\mathbf z}\rangle
&:=u_{q,m}^{(2,a)}(\mathbf z)|0\rangle^{\otimes q}\\
&=2^{-q/2}\sum_{\mathbf s\in\{-1,1\}^q}
\exp\left\{
\frac{it_n\tilde h_{\mathbf z}(\mathbf s)}{2\sqrt m}
\right\}|\mathbf s\rangle,\\
|\psi_{\mathbf0}\rangle
&=2^{-q/2}\sum_{\mathbf s\in\{-1,1\}^q}
|\mathbf s\rangle.
\end{aligned}
\]
The second identity uses $\tilde h_{\mathbf0}=0$.
Orthonormality of the basis now yields
\begin{equation}\label{eq:scaled_E2_block_amplitude_proof}
\begin{aligned}
\langle\psi_{\mathbf0}|\psi_{\mathbf z}\rangle
&=2^{-q}\sum_{\mathbf s\in\{-1,1\}^q}
\exp\left\{
\frac{it_n\tilde h_{\mathbf z}(\mathbf s)}{2\sqrt m}
\right\}\\
&=\mathbb E_{\mathbf S}
\exp\left\{
\frac{it_n\tilde h_{\mathbf z}(\mathbf S)}{2\sqrt m}
\right\}.
\end{aligned}
\end{equation}
Because $B_{2,\mathbf z}
=|\psi_{\mathbf z}\rangle\langle\psi_{\mathbf z}|$,
\[
\begin{aligned}
\operatorname{tr}(B_{2,\mathbf z}B_{2,\mathbf0})
&=\operatorname{tr}\!\left(
|\psi_{\mathbf z}\rangle
\langle\psi_{\mathbf z}|\psi_{\mathbf0}\rangle
\langle\psi_{\mathbf0}|
\right)\\
&=|\langle\psi_{\mathbf0}|\psi_{\mathbf z}\rangle|^2.
\end{aligned}
\]
Thus the squared modulus of the expectation in
\eqref{eq:scaled_E2_block_amplitude_proof} is exactly
the overlap of one block. Denote it by
$u_{\mathbf z}:=\operatorname{tr}
(B_{2,\mathbf z}B_{2,\mathbf0})\in[0,1]$.

Independence of $\mathbf S$ and $\mathbf S'$ and
$1-\cos x\le x^2/2$ give
\begin{equation}\label{eq:scaled_E2_block_overlap_bound_proof}
\begin{aligned}
1-u_{\mathbf z}
&=\mathbb E_{\mathbf S,\mathbf S'}
\Biggl[1-\cos\Biggl\{\frac{t_n}{2\sqrt m}\times\bigl[
\tilde h_{\mathbf z}(\mathbf S)
-\tilde h_{\mathbf z}(\mathbf S')\bigr]
\Biggr\}\Biggr]\\
&\le\frac{t_n^2}{8m}
\mathbb E_{\mathbf S,\mathbf S'}
\bigl[\tilde h_{\mathbf z}(\mathbf S)
-\tilde h_{\mathbf z}(\mathbf S')\bigr]^2\\
&=\frac{t_n^2}{4m}
\operatorname{Var}_{\mathbf S}
\{\tilde h_{\mathbf z}(\mathbf S)\}
\le\frac{6t_n^2}{m}.
\end{aligned}
\end{equation}
Since the active density operators have $m$ identical
blocks, their overlap is
\begin{equation}\label{eq:scaled_E2_active_overlap_proof}
\begin{aligned}
&\operatorname{tr}\!\left\{
R_{2,n,k}^{(a)}(\mathbf w)
R_{2,n,k}^{(a)}(\mathbf0)\right\}\\
&\quad=\operatorname{tr}\!\left\{
(B_{2,\mathbf z}B_{2,\mathbf0})^{\otimes m}
\right\}\\
&\quad=\bigl[\operatorname{tr}
(B_{2,\mathbf z}B_{2,\mathbf0})\bigr]^m
=u_{\mathbf z}^m.
\end{aligned}
\end{equation}
Using $1-u^m\le m(1-u)$ for $0\le u\le1$ in
\eqref{eq:scaled_E2_block_overlap_bound_proof} gives
\[
1-\operatorname{tr}\!\left\{
R_{2,n,k}^{(a)}(\mathbf w)
R_{2,n,k}^{(a)}(\mathbf0)\right\}
\le6t_n^2.
\]
For E1$^{(a)}$, the block amplitude against zero input is
\begin{equation*}
\prod_{j=1}^{q}
\cos\left(\frac{t_nz_j}{2\sqrt m}\right)=
\mathbb E_{\mathbf S}
\exp\left\{
\frac{it_n}{2\sqrt m}
\sum_{j=1}^{q}z_jS_j
\right\}.
\end{equation*}
Replacing $\tilde h_{\mathbf z}(\mathbf S)$ by
$\sum_{j=1}^{q}z_jS_j$ in the preceding argument
gives the same bound, since $\sum_{j=1}^{q}z_j^2\le24$.

For pure density operators $R$ and $R_0$,
$\|R-R_0\|_{HS}^2
=2\{1-\operatorname{tr}(RR_0)\}$.
Also, the mean minimizes expected squared distance.
Consequently, for both encodings,
\begin{equation}\label{eq:scaled_interval_trace_upper_proof}
\begin{aligned}
\operatorname{tr}(\Gamma_{\mathsf e,n,k,\varrho}^{(a)})
&\le\mathbb E_\varrho\left[
\left\|R_{\mathsf e,n,k}^{(a)}(\mathbf W_{ik})
-R_{\mathsf e,n,k}^{(a)}(\mathbf0)
\right\|_{HS}^2\right]\\
&\le12t_n^2=3a_n.
\end{aligned}
\end{equation}
Every eigenvalue of the positive operator
$\Gamma_{\mathsf e,n,k,\varrho}^{(a)}$ is therefore
at most $3a_n$.

For the lower bound, consider the opposite sign patterns
$\pm\mathbf1_4$, where
$\mathbf1_4=(1,1,1,1)^{\mathsf T}$.
By \eqref{eq:verified_sign_pattern_probability},
each has probability
$p_+=p_-=(1+\varrho)^3/16\ge1/16$.
Set $d=\delta_k\in\{1/2,1\}$ and
\[
F_{\mathsf e,n,k}^{(a)}
:=\operatorname{tr}\!\left\{
R_{\mathsf e,n,k}^{(a)}(\mathbf1_4)
R_{\mathsf e,n,k}^{(a)}(-\mathbf1_4)
\right\}.
\]
The preprocessed inputs are opposite. Their E2$^{(a)}$
quadratic phases agree and cancel in the overlap;
the E1$^{(a)}$ linear phases give the same expression.
The calculation in \eqref{eq:verified_fidelity_formula},
with the linear strength replaced by $t_n$, yields
\begin{equation}\label{eq:scaled_opposite_fidelity_proof}
F_{\mathsf e,n,k}^{(a)}
=\begin{cases}
\cos^2(2dt_n),&n_{\rm act}=1,2,\\
\cos^{8m}(dt_n/\sqrt m),&n_{\rm act}=4m.
\end{cases}
\end{equation}
As $2dt_n\le1$ and $dt_n/\sqrt m\le1$,
$\cos x\le e^{-x^2/2}$ implies
$F_{\mathsf e,n,k}^{(a)}\le e^{-4d^2t_n^2}
\le e^{-t_n^2}$.
Since $t_n^2\le1$,
\[
1-F_{\mathsf e,n,k}^{(a)}
\ge1-e^{-t_n^2}
\ge(1-e^{-1})t_n^2.
\]
The two-copy covariance identity from the proof of
\cref{prop:verified_step_input} and the rank bound give
\[
\begin{aligned}
\operatorname{tr}(\Gamma_{\mathsf e,n,k,\varrho}^{(a)})
&\ge2p_+p_-
(1-F_{\mathsf e,n,k}^{(a)})\\
&\ge\frac{1-e^{-1}}{128}\,t_n^2,\\
\lambda_{\max}(\Gamma_{\mathsf e,n,k,\varrho}^{(a)})
&\ge\frac{\operatorname{tr}
(\Gamma_{\mathsf e,n,k,\varrho}^{(a)})}{15}
\ge\frac{1-e^{-1}}{7680}\,a_n.
\end{aligned}
\]

By \eqref{eq:scaled_interval_spectrum_proof}, at least
one eigenvalue from each of the first $j$ intervals is
at least $d_-a_n\ell_j$, with
$d_-=(1-e^{-1})/7680$.
For the upper bound, each interval contributes at
most $15$ eigenvalues, each at most $3a_n\ell_k$.
The counting argument in the proof of
\cref{prop:verified_step_input}, with
$\eta_j=\lceil j/15\rceil$, therefore yields
\[
d_-a_n\ell_j
\le s_{j,\mathsf e,n,\varrho}^{(a)}
\le3a_n\ell_{\lceil j/15\rceil}
\le3\cdot15^{2r}a_n\ell_j.
\]
Thus, (A1) holds with $r_1=r_2=r$ and $a_n=n^{-1}$.

For (A2), choose a feature-space representative
$G_f\in\mathcal G_{\mathrm{Herm},n}$ for an RKHS element
$f$, so that
$f(\mathbf x)=\langle G_f,
\Phi_{\mathbf x,\mathsf e}^{(n,a)}\rangle_{\mathcal G_n}$.
As in the proof of \cref{prop:verified_step_input},
put
\[
\begin{aligned}
h_k(\mathbf w)
&:=\int_{\mathcal I_k}
\langle G_f(t),
R_{\mathsf e,n,k}^{(a)}(\mathbf w)\otimes P_{0,n}
\rangle_{HS}\,dt,\\
Z_k&:=h_k(\mathbf W_{ik})
-\mathbb E_\varrho[h_k(\mathbf W_{ik})].
\end{aligned}
\]
Then, $f(\mathbf X_i)-\mathbb E_\varrho f(\mathbf X_i)
=\sum_{k\ge1}Z_k$ in $L_2$, and the $Z_k$ are
independent and centered. The finite-support
fourth-moment argument in that proof applies here
unchanged because $p_*=1/1024$: for
$T_N=\sum_{k=1}^{N}Z_k$,
\[
\mathbb E_\varrho[T_N^4]
\le1024\bigl(\mathbb E_\varrho[T_N^2]\bigr)^2.
\]
The same bound for $T_L-T_N$ gives $L_4$
convergence from $L_2$ convergence. Passing to the
limit proves (A2) with $c_0=1024$, uniformly in
$\mathsf e,n,\varrho$, and $f$.
\qed
% ----------------------------------------------------------
\subsection{\bf Proof of \cref{prop:finite-shot-stability}}
\label{sec:finite-shot-stability-proof}
% -----------------------------------------------------------
Fix one measured pair $(\bmx,\bmx')$, either an
off-diagonal training pair or a test--training pair.
All probabilities below are conditional on the
observed data and $\bmx_*$. At each quadrature
point $t_r$, the $S$ indicators
$I_s^{(n)}(\bmx,\bmx';t_r)$ take values in $[0,1]$
and have expectation
$\kappa_n((\bmx,t_r),(\bmx',t_r))$.
The indicators are independent across shots and
quadrature points. By the definition of the
finite-shot kernel,
\begin{equation*}
\hat K_{n,L,S}(\bmx,\bmx')
=\sum_{r=1}^{L}\sum_{s=1}^{S}
\frac{w_r}{S}I_s^{(n)}(\bmx,\bmx';t_r).
\end{equation*}
The weights $w_r$ are nonnegative. For each $r,s$,
the weighted indicator takes values in an interval
of length $w_r/S$. The sum of the squared interval
lengths in Hoeffding's inequality is therefore
\begin{equation*}
\sum_{r=1}^{L}\sum_{s=1}^{S}
\left(\frac{w_r}{S}\right)^2
=\sum_{r=1}^{L}S\left(\frac{w_r}{S}\right)^2
=\frac{1}{S}\sum_{r=1}^{L}w_r^2.
\end{equation*}
It follows that, for every $u>0$,
\begin{equation}\label{eq:shot-weighted-hoeffding}
\begin{aligned}
&\bbP\!\left(
\left|
\hat K_{n,L,S}(\bmx,\bmx')
-\sum_{r=1}^L w_r
\kappa_n((\bmx,t_r),(\bmx',t_r))
\right|>u
\right)\\
&\qquad\le
2\exp\!\left(
-\frac{2Su^2}{\sum_{r=1}^Lw_r^2}
\right).
\end{aligned}
\end{equation}
The sum inside the probability is the exact
$L$-point quadrature value for this pair, so the
inequality bounds measurement error alone.

Set
\[
b_{L,S,\delta}
=\left(\sum_{r=1}^Lw_r^2\right)^{1/2}
\sqrt{\frac{\log(2N/\delta)}{2S}},
\qquad
d_{L,S,\delta}=\varepsilon_L+b_{L,S,\delta},
\]
where $N=M(M+1)/2$ as in the proposition.
Substitution of $u=b_{L,S,\delta}$ into the
preceding inequality gives, for each measured pair,
\begin{equation*}
2\exp\!\left(
-\frac{2S b_{L,S,\delta}^{2}}
{\sum_{r=1}^{L}w_r^2}
\right)
=2\exp\!\left(-\log\frac{2N}{\delta}\right)
=\frac{\delta}{N}.
\end{equation*}
There are $M(M-1)/2$ unordered off-diagonal
training pairs and $M$ test--training pairs.
Thus, the number of measured pairs is at most
$M(M-1)/2+M=N$; the training diagonal does not
require shot estimates.
To make the simultaneous event explicit, for
$i<j$ and $i=1,\ldots,M$, respectively, define
\begin{equation*}
\begin{aligned}
A_{ij}&=\left\{
|(\hat G_{L,S})_{ij}-(G_L)_{ij}|
>b_{L,S,\delta}\right\},\\
C_i&=\left\{
|(\hat k_{L,S,*}-k_{L,*})_i|
>b_{L,S,\delta}\right\}.
\end{aligned}
\end{equation*}
Each of these events has probability at most
$\delta/N$. The union bound gives
\begin{equation}\label{eq:shot-union-bound}
\begin{aligned}
\bbP\!\left(
\bigcup_{i<j}A_{ij}\;\cup\;
\bigcup_{i=1}^{M}C_i\right)
&\le\sum_{i<j}\bbP(A_{ij})
+\sum_{i=1}^{M}\bbP(C_i)\\
&\le\left\{\frac{M(M-1)}{2}+M\right\}
\frac{\delta}{N}=\delta.
\end{aligned}
\end{equation}
Consequently, the complementary event
$\bigcap_{i<j}A_{ij}^{c}\cap
\bigcap_{i=1}^{M}C_i^{c}$ has probability at
least $1-\delta$. On this event, every measured
entry obeys its error bound; equivalently,
\begin{equation}\label{eq:shot-simultaneous-quadrature}
\begin{aligned}
\max_{i<j}\left|(\hat G_{L,S})_{ij}-(G_L)_{ij}\right|
&\le b_{L,S,\delta},\\
\max_i\left|(\hat k_{L,S,*}-k_{L,*})_i\right|
&\le b_{L,S,\delta}.
\end{aligned}
\end{equation}
These inequalities compare shot estimates to
exact quadrature values. By definition of
$\varepsilon_L$, the differences between the
exact quadrature values and the ideal integrals
are at most $\varepsilon_L$. Hence, for $i<j$,
the triangle inequality gives
\begin{equation*}
\begin{aligned}
\left|(\hat G_{L,S})_{ij}-G_{ij}\right|
&\le
\left|(\hat G_{L,S})_{ij}-(G_L)_{ij}\right|
+\left|(G_L)_{ij}-G_{ij}\right|\\
&\le b_{L,S,\delta}+\varepsilon_L
=d_{L,S,\delta}.
\end{aligned}
\end{equation*}
Likewise, for every test--training entry,
\begin{equation*}
\begin{aligned}
\left|(\hat k_{L,S,*}-k_*)_i\right|
&\le\left|(\hat k_{L,S,*}-k_{L,*})_i\right|
+\left|(k_{L,*}-k_*)_i\right|\\
&\le b_{L,S,\delta}+\varepsilon_L
=d_{L,S,\delta}.
\end{aligned}
\end{equation*}
The training Gram matrix is symmetric, so the
off-diagonal bound also holds for $i>j$.
Its diagonal has no error:
$(\hat G_{L,S})_{ii}=(G_L)_{ii}=G_{ii}=W$
for the ideal pure-state circuits, since
$\sum_{r=1}^{L}w_r=|\cT|=W$.
Consequently, on the same event,
\begin{equation}\label{eq:shot-simultaneous-ideal}
\max_{i,j}|(\hat G_{L,S})_{ij}-G_{ij}|
\le d_{L,S,\delta},\qquad
\max_i|(\hat k_{L,S,*}-k_*)_i|
\le d_{L,S,\delta}.
\end{equation}
The exact Gram matrix $G$ is positive semidefinite.
Recall that $\tilde G_{L,S}$ is obtained from
$\hat G_{L,S}$ by setting its negative eigenvalues
to zero.

To verify the distance inequality, write $\hat G_{L,S}=V\operatorname{diag}(d_i)V^\top$ and $B=V^\top GV\succeq0$. Then,
\[
\begin{aligned}
&\|\hat G_{L,S}-G\|_F^2
-\|\tilde G_{L,S}-G\|_F^2\\
&\qquad=\sum_{d_i<0}(d_i^2-2d_iB_{ii})\ge0.
\end{aligned}
\]
Consequently,

\begin{equation*}
\|\tilde G_{L,S}-G\|_{\mathrm{op}}
\le\|\tilde G_{L,S}-G\|_F
\le\|\hat G_{L,S}-G\|_F
\le M d_{L,S,\delta}.
\end{equation*}
Both $HGH+M\lambda I$ and
$H\tilde G_{L,S} H+M\lambda I$ have inverse
operator norm at most $(M\lambda)^{-1}$:
indeed, $G$ and $\tilde G_{L,S}$ are positive
semidefinite, so the smallest eigenvalue of
each ridge matrix is at least $M\lambda$.
For clarity, write
$A=HGH+M\lambda I$ and
$\tilde A=H\tilde G_{L,S}H+M\lambda I$.
By the definitions of the ridge coefficients,
$\alpha=A^{-1}y_c$ and
$\tilde\alpha_{L,S}=\tilde A^{-1}y_c$.
The inverse-matrix identity gives
\begin{equation*}
\begin{aligned}
\tilde\alpha_{L,S}-\alpha
&=(\tilde A^{-1}-A^{-1})y_c\\
&=\tilde A^{-1}(A-\tilde A)A^{-1}y_c\\
&=\tilde A^{-1}H(G-\tilde G_{L,S})
HA^{-1}y_c.
\end{aligned}
\end{equation*}
Since $H$ is an orthogonal projection,
$\|H\|_{\mathrm{op}}\le1$. Applying the
operator-norm inequality to this product and
the Gram bound above yields
\begin{equation*}
\begin{aligned}
\|\tilde\alpha_{L,S}-\alpha\|
&\le\|\tilde A^{-1}\|_{\mathrm{op}}
\|H\|_{\mathrm{op}}^2
\|G-\tilde G_{L,S}\|_{\mathrm{op}}\\
&\quad\times
\|A^{-1}\|_{\mathrm{op}}\|y_c\|\\
&\le\frac{1}{M\lambda}\,
Md_{L,S,\delta}\,
\frac{1}{M\lambda}\|y_c\|\\
&=\frac{d_{L,S,\delta}}{M\lambda^2}\|y_c\|.
\end{aligned}
\end{equation*}
Thus, the intermediate bounds are
\begin{equation}\label{eq:shot-gram-ridge-bounds}
\begin{aligned}
\|\tilde G_{L,S}-G\|_{\mathrm{op}}
&\le Md_{L,S,\delta},\\
\|\tilde\alpha_{L,S}-\alpha\|
&\le\frac{d_{L,S,\delta}}{M\lambda^2}\|y_c\|.
\end{aligned}
\end{equation}
Put $v_*=k_*-G\mathbf1/M$ and
$\tilde v_{L,S,*}
=\hat k_{L,S,*}-\tilde G_{L,S}\mathbf1/M$.
Since $0\le K_n(\bmx,\bmx')\le W$,
every coordinate of $v_*$ has absolute value
at most $W$, and $\|v_*\|\le W\sqrt M$.
Moreover,
the entrywise bound in
\eqref{eq:shot-simultaneous-ideal} implies
$\|\hat k_{L,S,*}-k_*\|
\le\sqrt M\,d_{L,S,\delta}$.
Then, the triangle inequality gives
\begin{equation*}
\begin{aligned}
\|\tilde v_{L,S,*}-v_*\|
&\le\|\hat k_{L,S,*}-k_*\|
+\|(\tilde G_{L,S}-G)\mathbf1/M\|\\
&\le2\sqrt M d_{L,S,\delta},
\end{aligned}
\end{equation*}
Also, since
$\tilde\alpha_{L,S}=\tilde A^{-1}y_c$,
\begin{equation*}
\|\tilde\alpha_{L,S}\|
\le\|\tilde A^{-1}\|_{\mathrm{op}}\|y_c\|
\le\frac{\|y_c\|}{M\lambda}.
\end{equation*}
Subtracting the two intercept-adjusted
prediction formulas gives
\begin{equation*}
\tilde y_{L,S,*}-\hat y_*
=(\tilde v_{L,S,*}-v_*)^\top\tilde\alpha_{L,S}
+v_*^\top(\tilde\alpha_{L,S}-\alpha).
\end{equation*}
By the triangle inequality and Cauchy--Schwarz,
\begin{equation*}
\begin{aligned}
|\tilde y_{L,S,*}-\hat y_*|
&\le\|\tilde v_{L,S,*}-v_*\|
\|\tilde\alpha_{L,S}\|\\
&\quad+\|v_*\|
\|\tilde\alpha_{L,S}-\alpha\|\\
&\le(2\sqrt M\,d_{L,S,\delta})
\frac{\|y_c\|}{M\lambda}\\
&\quad+(W\sqrt M)
\frac{d_{L,S,\delta}\|y_c\|}{M\lambda^2}\\
&=\frac{\|y_c\|}{\sqrt M}
\left(\frac{2d_{L,S,\delta}}{\lambda}
+\frac{Wd_{L,S,\delta}}{\lambda^2}\right),
\end{aligned}
\end{equation*}
which is \eqref{eq:shot-prediction-bound}.
\qed

\section{Proofs of Lemmas} \label{sec:proof of Lemmas}
% -----------------------------------------------------------
% -----------------------------------------------------------
\subsection{\bf Proof of \cref{lemma:E1_large_n}}\label{sec:proof of E1_large_n}

Fix
\[
\mathbf v=(v_1,\ldots,v_4)^\top,
\qquad
\mathbf v'=(v_1',\ldots,v_4')^\top
\in\bbR^4,
\]
and define
\[
\delta_j:=v_j-v_j',
\qquad j=1,\ldots,4.
\]
For $n\ge4$, we have $q=4$ and
\[
n_{\rm act}
=
4\left\lfloor\frac n4\right\rfloor,
\qquad
m=\frac{n_{\rm act}}4
=\left\lfloor\frac n4\right\rfloor.
\]
Since $\bmA_4=I_4$, the preprocessed input satisfies $\bmA_4\mathbf v=\mathbf v$.
Following the notation in \eqref{unitary evolutions2}, define
the density-operator feature associated with the E1 encoding by
\[
\rho_{1,n}(\mathbf v)
=
|\psi_{\mathbf v,1}^{(n)}\rangle
\langle\psi_{\mathbf v,1}^{(n)}|,
\qquad
|\psi_{\mathbf v,1}^{(n)}\rangle
=
U_n^{(1)}(\mathbf v)|0\rangle^{\otimes n}.
\]
The remaining $n-n_{\rm act}$ identity qubits do not affect the Hilbert--Schmidt overlap.
Using the separable E1 block structure in \eqref{unitary evolutions2},
we obtain
\[
\operatorname{tr}\!\left\{
\rho_{1,n}(\mathbf v)\rho_{1,n}(\mathbf v')
\right\}
=
\left[
\prod_{j=1}^4
\cos^2\left(
\frac{\gamma\delta_j}{2\sqrt m}
\right)
\right]^m.
\]
For sufficiently large $m$, all factors are positive. Using
\[
\log\cos^2 u=-u^2+O(u^4)
\qquad\text{as }u\to0,
\]
we obtain
\[
\begin{aligned}
\log\operatorname{tr}\!\left\{
\rho_{1,n}(\mathbf v)\rho_{1,n}(\mathbf v')
\right\}
&=
m\sum_{j=1}^4
\log\cos^2\left(
\frac{\gamma\delta_j}{2\sqrt m}
\right)\\
&=
-\frac{\gamma^2}{4}
\|\mathbf v-\mathbf v'\|^2
+O(m^{-1}).
\end{aligned}
\]
The remainder constant may depend on the fixed pair
$(\mathbf v,\mathbf v')$. Hence,
\[
\operatorname{tr}\!\left\{
\rho_{1,n}(\mathbf v)\rho_{1,n}(\mathbf v')
\right\}
\longrightarrow
\exp\left\{
-\frac{\gamma^2}{4}
\|\mathbf v-\mathbf v'\|^2
\right\}.
\]
For $\bmx,\bmx'\in L_2^4([0,1])$, this convergence applies
pointwise for almost every $t$, with
$\mathbf v=\bmx(t)$ and $\mathbf v'=\bmx'(t)$.
Moreover, all finite-$n$ kernel integrands lie in $[0,1]$.
Therefore, dominated convergence in $t$ proves
\eqref{E1_kernel_limit}.
\qed

% ----------------------------------------------------------
\subsection{\bf Proof of \cref{lemma:E2_large_n}}\label{sec:proof of E2_large_n}

Fix $\mathbf v,\mathbf v'\in\mathbb R^4$, and let
$\mathbf S=(S_1,\ldots,S_4)^\top$ have independent uniform signs.
Define
\[
\begin{aligned}
W
&=h_{\mathbf v}(\mathbf S)-h_{\mathbf v'}(\mathbf S)\\
&=\gamma\sum_{j=1}^4(v_j-v_j')S_j
+\zeta\sum_{1\le j<k\le4}
(v_jv_k-v_j'v_k')S_jS_k.
\end{aligned}
\]
The functions $S_j$ and $S_jS_k$, $j<k$, have
zero means and are orthonormal under the uniform
sign distribution. 
Therefore,
\[
\bbE W=0,\qquad
\bbE W^2=d_2^2(\mathbf v,\mathbf v').
\]
Let $W'$ be an independent copy of $W$.
For every $n\ge4$, put $m=\lfloor n/4\rfloor$.
The squared block overlap is
\[
\begin{aligned}
|b_{4,m}(\mathbf v,\mathbf v')|^2
&=\left|\bbE\exp\left(\frac{iW}{2\sqrt m}\right)\right|^2\\
&=\bbE\cos\left(\frac{W-W'}{2\sqrt m}\right)\\
&=1-\frac{\bbE(W-W')^2}{8m}+O(m^{-2})\\
&=1-\frac{d_2^2(\mathbf v,\mathbf v')}{4m}
+O(m^{-2}).
\end{aligned}
\]
For each fixed input pair, $W$ has finite support,
so the Taylor remainder above is valid.
Since $m=\lfloor n/4\rfloor$, we have $m\to\infty$
as $n\to\infty$. Consequently,
\[
|b_{4,m}(\mathbf v,\mathbf v')|^{2m}
\longrightarrow
\exp\left\{
-\frac{d_2^2(\mathbf v,\mathbf v')}{4}
\right\}.
\]
The integrands are bounded by one.
The coordinate values of
$\mathbf{x},\mathbf{x}'\in L_2^4([0,1])$ and their pairwise
products are finite almost everywhere.
Dominated convergence proves
\eqref{E2_kernel_limit}.

For either encoding $\mathsf{e}\in\{1,2\}$,
$K_{\mathsf{e},n}(\bmx,\bmx)=1$.
Let $\mu_{\Phi,n}^{(\mathsf{e})}=\bbE\Phi_{\bmX,\mathsf{e}}^{(n)}$.
Independence of $\bmX$ and $\bmX'$ gives
\[
\begin{aligned}
\operatorname{tr}(C_{\Phi,n}^{(\mathsf{e})})
&=\bbE\|\Phi_{\bmX,\mathsf{e}}^{(n)}
-\mu_{\Phi,n}^{(\mathsf{e})}\|_{\cG_n}^2\\
&=\bbE K_{\mathsf{e},n}(\bmX,\bmX)
-\bbE K_{\mathsf{e},n}(\bmX,\bmX')\\
&=1-\bbE K_{\mathsf{e},n}(\bmX,\bmX').
\end{aligned}
\]
The kernel limits and bounded convergence under
the product input distribution prove \eqref{eq:block_trace_limit}.

For every pair of input functions
$\mathbf{x},\mathbf{x}'\in L_2^4([0,1])$, $K_{\mathsf{e},\infty}(\mathbf{x},\mathbf{x}')>0$.
If $\mathbf{x}$ and $\mathbf{x}'$ are distinct as elements of
$L_2^4([0,1])$, then they differ on a set of positive Lebesgue
measure. 
Since $\gamma>0$, this implies $K_{\mathsf{e},\infty}(\mathbf{x},\mathbf{x}')<1$ for both encodings. 
If the input distribution is not concentrated
at a single element of $L_2^4([0,1])$, independent copies
$\mathbf{X}$ and $\mathbf{X}'$ differ with positive probability.
Thus, $0<\mathbb{E}K_{\mathsf{e},\infty}(\mathbf{X},\mathbf{X}')<1$,
which proves $0<v_{\mathsf{e}}<1$.

\qed

% ----------------------------------------------------------
% ----------------------------------------------------------
In the proofs of \cref{lemma:lemma1,lemma:lemma2,lemma:lemma3}, we write $n=n_M$ and $\lambda=\lambda_M$, but suppress their dependence on $M$ for notational simplicity.
% ----------------------------------------------------------
\subsection{\bf Proof of \cref{lemma:lemma1}}\label{sec:proof of lemma1}

We give the spectral calculation, following Lemma 1 of \cite{CaiYuan2012}. By \eqref{f_lambda},
\[
f_{\lambda,n}-f_{0,n}=-\lambda(C_{K,n}+\lambda I_{\cH_{K,n}})^{-1}f_{0,n}.
\]
Functional calculus, including the zero eigenspace, yields
\[
\begin{aligned}
\|C_{K,n}^\nu(f_{\lambda,n}-f_{0,n})\|_{\cH_{K,n}}&\le\lambda\sup_{k\ge1}\frac{s_{k,n}^\nu}{s_{k,n}+\lambda}\|f_{0,n}\|_{\cH_{K,n}}\\
&\le\lambda^\nu\sup_{u\ge0}\frac{u^\nu}{1+u}\|f_{0,n}\|_{\cH_{K,n}}.
\end{aligned}
\]
Here, $s_{k,n}$ are the positive eigenvalues of $C_{K,n}$.
The second inequality follows by setting $u=s_{k,n}/\lambda$ and taking the supremum over all $u\ge0$.
For $u>0$,
\[
\frac{d}{du}\left(\frac{u^\nu}{1+u}\right)=\frac{u^{\nu-1}\{\nu-(1-\nu)u\}}{(1+u)^2}.
\]
For $0<\nu<1$, the maximum occurs at $u=\nu/(1-\nu)$, with value $\nu^\nu(1-\nu)^{1-\nu}$.
This proves \eqref{lemma1 eq1}.
\qed

% ----------------------------------------------------------
\subsection{\bf Proof of \cref{lemma:lemma2}}\label{sec:proof of lemma2}

Using the positive spectral decomposition, write
$C_{K,n}=\sum_{k\ge1}s_{k,n}\phi_{k,n}\otimes\phi_{k,n}$,

where $\{\phi_{k,n}\}_{k\ge1}$ is an
orthonormal basis of $\cH_{K,n}^{+}$.
For arbitrary $g_n\in\cH_{K,n}$ and
$h_n\in\cD(C_{K,n}^{-\nu})$, with the domain
defined in \eqref{domain D}, write
$g_n=g_n^0+\sum_{k\ge1}g_{k,n}\phi_{k,n}$ and
$h_n=h_n^0+\sum_{k\ge1}h_{k,n}\phi_{k,n}$,
where $g_n^0,h_n^0\in\cN_{K,n}$.
The null-space terms do not contribute to any
of the operator products below.
Then, we have 
\begin{equation}\label{proof of lemma2 eq1}
\begin{aligned}
&\left\langle (C_{K,n}+\lambda I_{\cH_{K,n}})^{-1}C_{K,n}^\nu g_n, (\hat{C}_{K,n}-C_{K,n})C_{K,n}^{-\nu}h_n\right\rangle_{\cH_{K,n}}\\
&=\left\langle \sum_{k\ge 1} s_{k,n}^\nu g_{k,n} (C_{K,n}+\lambda I_{\cH_{K,n}})^{-1}\phi_{k,n}, \sum_{\ell \ge 1}s_{\ell,n}^{-\nu} h_{\ell,n} (\hat{C}_{K,n}-C_{K,n})\phi_{\ell,n}\right\rangle_{\cH_{K,n}}\\
&=\sum_{k,\ell\ge 1}s_{k,n}^\nu s_{\ell,n}^{-\nu}g_{k,n} h_{\ell,n} \left\langle (C_{K,n}+\lambda I_{\cH_{K,n}})^{-1}\phi_{k,n}, (\hat{C}_{K,n}-C_{K,n})\phi_{\ell,n} \right\rangle_{\cH_{K,n}}.
\end{aligned}
\end{equation}

We use the generalized inverse and its domain from \eqref{domain D}.

Let $P_{+,K,n}$ denote the orthogonal projection
from $\cH_{K,n}$ onto
$\cH_{K,n}^{+}=\cN_{K,n}^{\perp}$, namely,
\[
P_{+,K,n}f_n
:=\sum_{k\ge1}\langle f_n,\phi_{k,n}\rangle_{\cH_{K,n}}
\phi_{k,n},
\qquad f_n\in\cH_{K,n}.
\]
Thus, $P_{+,K,n}$ removes the component in
$\cN_{K,n}$. In particular,
$C_{K,n}^{-\nu}C_{K,n}^{\nu}=P_{+,K,n}$.
The centered features $K_{\bmX_m,n}-\mu_{K,n}$
belong to $\cH_{K,n}^{+}$ almost surely: their
projections onto $\cN_{K,n}$ have zero covariance
and hence zero expected squared norm.
Since $\hat C_{K,n}$ is formed from sample-centered
features, $\hat C_{K,n}-C_{K,n}$ therefore annihilates
$\cN_{K,n}$ almost surely, and we also have
\begin{equation*}
(\hat C_{K,n}-C_{K,n})C_{K,n}^{-\nu}C_{K,n}^{\nu}
=(\hat C_{K,n}-C_{K,n})P_{+,K,n}
=\hat C_{K,n}-C_{K,n}.
\end{equation*}
All products involving $C_{K,n}^{-\nu}$
are first understood on this dense domain.
In the suprema below, $h_n$ is initially restricted
to $\cD(C_{K,n}^{-\nu})$. The existence of unique
bounded extensions to $\cH_{K,n}$ is justified
by the moment and spectral bounds below.
These extensions vanish on $\cN_{K,n}$.
Thus,
\begin{equation*}
\begin{aligned}
&\|C_{K,n}^\nu(C_{K,n}+\lambda I_{\cH_{K,n}})^{-1}(\hat{C}_{K,n}-C_{K,n})C_{K,n}^{-\nu}\|_{\rm{op}}\\
&=\sup_{\|g_n\|_{\cH_{K,n}} \le 1, \| h_n\|_{\cH_{K,n}}\le 1}\left|\left\langle g_n, C_{K,n}^\nu(C_{K,n}+\lambda I_{\cH_{K,n}})^{-1}(\hat{C}_{K,n}-C_{K,n})C_{K,n}^{-\nu}h_n \right\rangle_{\cH_{K,n}}\right|\\
&=\sup_{\|g_n\|_{\cH_{K,n}} \le 1, \| h_n\|_{\cH_{K,n}}\le 1}\left|\left\langle (C_{K,n}+\lambda I_{\cH_{K,n}})^{-1}C_{K,n}^\nu g_n, (\hat{C}_{K,n}-C_{K,n})C_{K,n}^{-\nu}h_n\right\rangle_{\cH_{K,n}}\right|\\
&=\sup_{\|g_n\|_{\cH_{K,n}} \le 1, \| h_n\|_{\cH_{K,n}}\le 1}\left|\left\langle \sum_{k\ge 1}\frac{s_{k,n}^\nu g_{k,n}}{s_{k,n}+\lambda}\phi_{k,n}, \sum_{\ell\ge 1} s_{\ell,n}^{-\nu}h_{\ell,n} (\hat{C}_{K,n}-C_{K,n})\phi_{\ell,n} \right\rangle_{\cH_{K,n}}\right|\\
&=\sup_{\|g_n\|_{\cH_{K,n}} \le 1, \| h_n\|_{\cH_{K,n}}\le 1}\left|\sum_{k,\ell\ge 1} \frac{s_{k,n}^\nu s_{\ell,n}^{-\nu}g_{k,n} h_{\ell,n}}{s_{k,n}+\lambda} \left\langle\phi_{k,n}, (\hat{C}_{K,n}-C_{K,n})\phi_{\ell,n}\right\rangle_{\cH_{K,n}} \right|\\
&\le \sup_{\|g_n\|_{\cH_{K,n}} \le 1, \| h_n\|_{\cH_{K,n}}\le 1} \left| \sum_{k,\ell \ge 1}g_{k,n}^2 h_{\ell,n}^2 \right|^{1/2} \left|\sum_{k,\ell \ge 1} \frac{s_{k,n}^{2\nu} s_{\ell,n}^{-2\nu}}{(s_{k,n}+\lambda)^2}\left\langle\phi_{k,n}, (\hat{C}_{K,n}-C_{K,n})\phi_{\ell,n}\right\rangle_{\cH_{K,n}}^2 \right|^{1/2}\\
&\le \left|\sum_{k,\ell \ge 1}\frac{s_{k,n}^{2\nu}s_{\ell,n}^{-2\nu}}{(s_{k,n}+\lambda)^2}\left\langle\phi_{k,n}, (\hat{C}_{K,n}-C_{K,n})\phi_{\ell,n}\right\rangle_{\cH_{K,n}}^2 \right|^{1/2}.
\end{aligned}
\end{equation*}
We consider taking the expectation on the right hand side of the last inequality.
By Jensen's inequality and Tonelli's theorem,
\begin{equation}\label{proof of lemma2 expectation inequality}
\begin{aligned}
&\bbE\left|\sum_{k,\ell\ge 1}\frac{s_{k,n}^{2\nu}s_{\ell,n}^{-2\nu}}{(s_{k,n}+\lambda)^2}\left\langle\phi_{k,n}, (\hat{C}_{K,n}-C_{K,n})\phi_{\ell,n}\right\rangle_{\cH_{K,n}}^2 \right|^{1/2}\\
&\le\left|\sum_{k,\ell\ge 1}\frac{s_{k,n}^{2\nu}s_{\ell,n}^{-2\nu}}{(s_{k,n}+\lambda)^2}\bbE\left\langle \phi_{k,n}, (\hat{C}_{K,n}-C_{K,n})\phi_{\ell,n} \right\rangle_{\cH_{K,n}}^2 \right|^{1/2}.
\end{aligned}
\end{equation}
Let
\begin{equation}\label{C_K tilde}
\tilde C_{K,n}:=\frac{1}{M}\sum_{m=1}^M (K_{\bmX_m,n}-\mu_{K,n})\otimes (K_{\bmX_m,n}-\mu_{K,n}).
\end{equation}
Then, we get the decomposition 
\begin{equation}\label{C_K hat-C_K decomposition}
\hat C_{K,n}-C_{K,n}=(\hat C_{K,n}-\tilde C_{K,n})+(\tilde C_{K,n}-C_{K,n}).
\end{equation}
Moreover, writing $\Delta_{m,n}:=K_{\bmX_m,n}-\mu_{K,n}$ and $\bar{\Delta}_n:=\bar{K}_n-\mu_{K,n}$, we have
\begin{equation*}
\hat C_{K,n}=\frac{1}{M}\sum_{m=1}^M (\Delta_{m,n}-\bar{\Delta}_n)\otimes (\Delta_{m,n}-\bar{\Delta}_n)
=\frac{1}{M}\sum_{m=1}^M \Delta_{m,n}\otimes \Delta_{m,n}-\bar{\Delta}_n\otimes \bar{\Delta}_n
=\tilde C_{K,n}-\bar{\Delta}_n\otimes \bar{\Delta}_n,
\end{equation*}
yielding that
\begin{equation}\label{C_K hat-C_K tilde decomposition}
\hat C_{K,n}-\tilde C_{K,n}=-(\bar{K}_n-\mu_{K,n})\otimes(\bar{K}_n-\mu_{K,n}).
\end{equation}

We decompose
\begin{equation}\label{proof of lemma2 eq2}
\begin{aligned}
&\bbE\left\langle \phi_{k,n}, (\hat{C}_{K,n}-C_{K,n})\phi_{\ell,n} \right\rangle_{\cH_{K,n}}^2\\
&\le 2\bbE\left\langle \phi_{k,n}, (\bar{\Delta}_n\otimes\bar{\Delta}_n)\phi_{\ell,n} \right\rangle_{\cH_{K,n}}^2+2\bbE\left\langle \phi_{k,n}, (\tilde{C}_{K,n}-C_{K,n})\phi_{\ell,n}\right\rangle_{\cH_{K,n}}^2\\
&:=2J_{1,n}^{(k,\ell)}+2J_{2,n}^{(k,\ell)} 
\end{aligned}
\end{equation}
for each $k,\ell\ge 1$.
For fixed $k$ and $n$, let $Z_m^{(k,n)}:=\langle \phi_{k,n}, \Delta_{m,n}\rangle_{\cH_{K,n}}$, then $Z_m^{(k,n)}$ are i.i.d with $\bbE(Z_m^{(k,n)})=0$.

Note that 
\begin{equation*}
\begin{aligned}
\bbE[(Z_1^{(k,n)})^2]&=\bbE\langle \phi_{k,n}, \Delta_{1,n} \rangle_{\cH_{K,n}}^2\\
&=\bbE\left[\langle \phi_{k,n}, \Delta_{1,n}\rangle_{\cH_{K,n}} \langle \Delta_{1,n}, \phi_{k,n}\rangle_{\cH_{K,n}} \right]\\
&=\langle \phi_{k,n}, \bbE\left[(\Delta_{1,n}\otimes \Delta_{1,n})\phi_{k,n} \right] \rangle_{\cH_{K,n}}\\
&=\langle \phi_{k,n}, C_{K,n}\phi_{k,n}\rangle_{\cH_{K,n}}\\
&=s_{k,n}.
\end{aligned}
\end{equation*}
Also, since $Z_m^{(k,n)}$ are centered i.i.d random variables for fixed $k$ and $n$,
\begin{equation*}
\begin{aligned}
\bbE\left(\sum_{m=1}^M Z_m^{(k,n)} \right)^4&=M\bbE[(Z_1^{(k,n)})^4]+\binom{4}{2}\binom{M}{2}\left(\bbE[(Z_1^{(k,n)})^2]\right)^2\\
&=M\bbE[(Z_1^{(k,n)})^4]+3M(M-1)\left(\bbE[(Z_1^{(k,n)})^2]\right)^2.
\end{aligned}
\end{equation*}
Then, we have
\begin{equation}\label{proof of lemma2 eq3}
\begin{aligned}
\bbE\left(M^{-1}\sum_{m=1}^M Z_m^{(k,n)} \right)^4&=\frac{1}{M^3}\bbE[(Z_1^{(k,n)})^4]+\frac{3(M-1)}{M^3}\left(\bbE[(Z_1^{(k,n)})^2] \right)^2\\
&\le \left(\frac{c_0+3(M-1)}{M^3} \right)\left(\bbE[(Z_1^{(k,n)})^2]\right)^2\\
&=\left(\frac{c_0+3(M-1)}{M^3} \right)s_{k,n}^2,
\end{aligned}
\end{equation}
where the first inequality follows from the moment assumption (A2), which states that $\bbE[(Z_1^{(k,n)})^4]\le c_0\left(\bbE[(Z_1^{(k,n)})^2]\right)^2$.

First, we compute $J_{1,n}^{(k,\ell)}$ for each $k,\ell\ge 1$.
Note that
\begin{equation}\label{proof of lemma2 J1}
\begin{aligned}
J_{1,n}^{(k,\ell)}&=\bbE\left\langle \phi_{k,n}, (\bar{\Delta}_n\otimes \bar{\Delta}_n)\phi_{\ell,n} \right\rangle_{\cH_{K,n}}^2\\
&=\bbE\left[\langle \phi_{k,n}, \bar{\Delta}_n \rangle_{\cH_{K,n}}^2\langle \phi_{\ell,n}, \bar{\Delta}_n\rangle_{\cH_{K,n}}^2 \right]\\
&\le \bbE^{1/2}\langle \phi_{k,n}, \bar{\Delta}_n\rangle_{\cH_{K,n}}^4 \bbE^{1/2}\langle \phi_{\ell,n}, \bar{\Delta}_n \rangle_{\cH_{K,n}}^4\\
&\le \left(\frac{c_0+3(M-1)}{M^3}\right)s_{k,n} s_{\ell,n},
\end{aligned}
\end{equation}
where the last inequality follows from the fact that 
\begin{equation*}
\bbE\langle \phi_{k,n}, \bar{\Delta}_n\rangle_{\cH_{K,n}}^4=\bbE\left(\frac{1}{M}\sum_{m=1}^M \langle \phi_{k,n}, \Delta_{m,n}\rangle_{\cH_{K,n}} \right)^4=\bbE\left(\frac{1}{M}\sum_{m=1}^M Z_m^{(k,n)} \right)^4.
\end{equation*}

Next, we compute $J_{2,n}^{(k,\ell)}$ for each $k,\ell\ge 1$.
From the fact that $\bbE\langle \phi_{k,n}, \Delta_{1,n} \rangle_{\cH_{K,n}}^4=\bbE[(Z_1^{(k,n)})^4]\le c_0\left(\bbE[(Z_1^{(k,n)})^2]\right)^2=c_0 s_{k,n}^2$, we get that 
\begin{equation}\label{proof of lemma2 J2}
\begin{aligned}
J_{2,n}^{(k,\ell)}&=\bbE\big\langle \phi_{k,n},(\tilde C_{K,n}-C_{K,n})\phi_{\ell,n}\big\rangle_{\cH_{K,n}}^2\\
&=
\bbE\left(
\frac{1}{M}\sum_{m=1}^M
\big\langle \phi_{k,n},(\Delta_{m,n}\otimes \Delta_{m,n}-C_{K,n})\phi_{\ell,n}\big\rangle_{\cH_{K,n}}\right)^2 \\
&=
\frac{1}{M}
\bbE\big\langle \phi_{k,n},(\Delta_{1,n}\otimes \Delta_{1,n}-C_{K,n})\phi_{\ell,n}\big\rangle_{\cH_{K,n}}^2 \\
&\le
\frac{1}{M}\bbE\big\langle \phi_{k,n},(\Delta_{1,n}\otimes \Delta_{1,n})\phi_{\ell,n}\big\rangle_{\cH_{K,n}}^2 \\
&=
\frac{1}{M}\bbE\Big[\langle \phi_{k,n},\Delta_{1,n}\rangle_{\cH_{K,n}}^2\langle \phi_{\ell,n},\Delta_{1,n}\rangle_{\cH_{K,n}}^2\Big] \\
&\le
\frac{1}{M}\bbE^{1/2}\langle \phi_{k,n},\Delta_{1,n}\rangle_{\cH_{K,n}}^4\,\bbE^{1/2}\langle \phi_{\ell,n},\Delta_{1,n}\rangle_{\cH_{K,n}}^4\\
&\le
 \frac{c_0}{M}s_{k,n} s_{\ell,n}.
\end{aligned}
\end{equation}

By combining \eqref{proof of lemma2 J1} and \eqref{proof of lemma2 J2}, we have
\begin{equation}\label{proof of lemma2 eq4}
\begin{aligned}
\bbE\left\langle \phi_{k,n}, (\hat{C}_{K,n}-C_{K,n})\phi_{\ell,n} \right\rangle_{\cH_{K,n}}^2& \le 2J_{1,n}^{(k,\ell)}+2J_{2,n}^{(k,\ell)}\\
&\le 2\left(\frac{c_0}{M}+\frac{c_0+3(M-1)}{M^3}\right)s_{k,n} s_{\ell,n}\\
&\lesssim \frac{s_{k,n} s_{\ell,n}}{M}.
\end{aligned}
\end{equation}
Therefore, by \eqref{proof of lemma2 expectation inequality},
\begin{equation}\label{proof of lemma2 eq5}
\begin{aligned}
&\bbE\|C_{K,n}^\nu(C_{K,n}+\lambda I_{\cH_{K,n}})^{-1}(\hat{C}_{K,n}-C_{K,n})C_{K,n}^{-\nu}\|_{\rm{op}}\\
&\lesssim \left(\frac{1}{M}\sum_{k \ge 1}\frac{s_{k,n}^{1+2\nu}}{(s_{k,n}+\lambda)^2}\sum_{\ell \ge 1}s_{\ell,n}^{1-2\nu} \right)^{1/2}.
\end{aligned}
\end{equation}
By (A1) and the fact that $(1-2\nu)(2r_1)>1$, there exists a constant $d_1>0$ such that 
\begin{equation*}
\sum_{\ell \ge 1}s_{\ell,n}^{1-2\nu} \le c_2^{1-2\nu}{a_n}^{1-2\nu}\sum_{\ell \ge 1}\ell^{-2r_1(1-2\nu)} \le d_1 a_n^{1-2\nu}
\end{equation*}

The following spectral-sum calculation uses only the upper inequality in (A1) and is valid for every $0<\nu\le1/2$. Since $x\mapsto x/(x+\lambda)$ is increasing on $[0,\infty)$,
\begin{equation}\label{eq:weighted-spectral-sum}
\begin{aligned}
\sum_{k\ge 1}\frac{s_{k,n}^{1+2\nu}}{(s_{k,n}+\lambda)^2}&\le \frac{1}{\lambda^{1-2\nu}}\sum_{k \ge 1}\left(\frac{s_{k,n}}{s_{k,n}+\lambda} \right)^{1+2\nu}\\
&\le \frac{1}{\lambda^{1-2\nu}}\sum_{k \ge 1}\left(\frac{c_2 a_n k^{-2r_1}}{c_2 a_n k^{-2r_1}+\lambda} \right)^{1+2\nu}\\
&=\frac{(c_2 a_n)^{1+2\nu}}{\lambda^{1-2\nu}}\sum_{k \ge 1}\frac{1}{(\lambda k^{2r_1}+c_2 a_n)^{1+2\nu}}\\
&\le \frac{c_2^{1+2\nu}}{\lambda^{1-2\nu}} \left(c_2^{-(1+2\nu)}+\int_1^\infty \frac{1}{((\lambda/a_n) x^{2r_1}+c_2)^{1+2\nu}}\,{\rm d}x\right)\\
&= \frac{c_2^{1+2\nu}}{\lambda^{1-2\nu}}\left(c_2^{-(1+2\nu)}+(\lambda/a_n)^{-1/(2r_1)}\int_{(\lambda/a_n)^{1/(2r_1)}}^\infty \frac{1}{(y^{2r_1}+c_2)^{1+2\nu}}\,{\rm d}y \right)\\
&\le \frac{d_2}{\lambda^{1-2\nu}}(1+(\lambda/a_n)^{-1/(2r_1)})
\end{aligned}
\end{equation}
for some constant $d_2>0$.

Since $\lambda/a_n\to0$, the term
$1+(\lambda/a_n)^{-1/(2r_1)}$ is bounded by a
constant multiple of $(\lambda/a_n)^{-1/(2r_1)}$
for all sufficiently large $M$.
Hence, by \eqref{proof of lemma2 eq5},
\begin{equation*}
\begin{aligned}
&\bbE\|C_{K,n}^\nu(C_{K,n}+\lambda I_{\cH_{K,n}})^{-1}(\hat{C}_{K,n}-C_{K,n})C_{K,n}^{-\nu}\|_{\rm{op}}\\
&\lesssim (M(\lambda/a_n)^{1-2\nu+1/(2r_1)})^{-1/2}.
\end{aligned}
\end{equation*}
By applying the Markov inequality, the proof of the first part of the lemma is completed.

Next, we prove the second part of the lemma.
By Cauchy-Schwarz inequality, we get
\begin{equation*}
\begin{aligned}
&\|C_{K,n}^{1/2}(C_{K,n}+\lambda I_{\cH_{K,n}})^{-1}(\hat{C}_{K,n}-C_{K,n})C_{K,n}^{-\nu}\|_{\rm{op}}\\
&\le\left|\sum_{k,\ell\ge 1}\frac{s_{k,n} s_{\ell,n}^{-2\nu}}{(s_{k,n}+\lambda)^2}\left\langle \phi_{k,n}, (\hat{C}_{K,n}-C_{K,n})\phi_{\ell,n} \right\rangle_{\cH_{K,n}}^2 \right|^{1/2}
\end{aligned}
\end{equation*}
We consider taking the expectation on the right hand side of the last inequality.
By Jensen's inequality and Tonelli's theorem,
\begin{equation*}
\begin{aligned}
&\bbE\left|\sum_{k,\ell\ge 1}\frac{s_{k,n} s_{\ell,n}^{-2\nu}}{(s_{k,n}+\lambda)^2}\left\langle\phi_{k,n}, (\hat{C}_{K,n}-C_{K,n})\phi_{\ell,n}\right\rangle_{\cH_{K,n}}^2 \right|^{1/2}\\
&\le\left|\sum_{k,\ell\ge 1}\frac{s_{k,n} s_{\ell,n}^{-2\nu}}{(s_{k,n}+\lambda)^2}\bbE\left\langle \phi_{k,n}, (\hat{C}_{K,n}-C_{K,n})\phi_{\ell,n} \right\rangle_{\cH_{K,n}}^2 \right|^{1/2}.
\end{aligned}
\end{equation*}
Following a similar argument as in the proof of the first part of the lemma, we get 
\begin{equation*}
\begin{aligned}
&\bbE\|C_{K,n}^{1/2}(C_{K,n}+\lambda I_{\cH_{K,n}})^{-1}(\hat{C}_{K,n}-C_{K,n})C_{K,n}^{-\nu}\|_{\rm{op}}\\
&\lesssim \left(\frac{1}{M}\sum_{k \ge 1}\frac{s_{k,n}^2}{(s_{k,n}+\lambda)^2}\sum_{\ell \ge 1}s_{\ell,n}^{1-2\nu} \right)^{1/2}\\
&\le d_3 \left(M(\lambda/a_n)^{1/(2r_1)}a_n^{-(1-2\nu)}\right)^{-1/2}
\end{aligned}
\end{equation*}
for some constant $d_3>0$.
The preceding moment and spectral bounds show that
both weighted double sums of squared matrix coefficients
used above have finite expectations and hence are
finite almost surely. The Cauchy--Schwarz bounds
therefore give the claimed unique bounded extensions
from $\cD(C_{K,n}^{-\nu})$ to $\cH_{K,n}$.
The suprema can then equivalently be taken over
all $h_n\in\cH_{K,n}$ with norm at most one.
The proof is completed by applying the Markov inequality.

\qed

% ----------------------------------------------------------
\subsection{\bf Proof of \cref{lemma:lemma3}}\label{sec:proof of lemma3}

Let 
\begin{equation}\label{g_K tilde}
\tilde{g}_{K,n}:=\frac{1}{M}\sum_{m=1}^M (K_{\bmX_m,n}-\mu_{K,n})\varepsilon_m.
\end{equation}

As proved in \cref{sec:proof of lemma2}, every centered feature $K_{\bmX_m,n}-\mu_{K,n}$ belongs to $\cH_{K,n}^{+}$ almost surely.

Hence $\tilde g_{K,n}$, $\bar K_n-\mu_{K,n}$,
and $\hat g_{K,n}$ also belong to that space.
The positive-eigenvalue basis
$\{\phi_{k,n}\}_{k\ge1}$ is therefore complete
for the vectors in the following Parseval expansions.
Then, since $\hat{g}_{K,n}=\tilde{g}_{K,n}-\bar{\varepsilon}(\bar{K}_n-\mu_{K,n})$, we have
\begin{equation}\label{proof of lemma3 decomposition eq}
\begin{aligned}
&\|C_{K,n}^\nu (C_{K,n}+\lambda I_{\cH_{K,n}})^{-1}\hat{g}_{K,n} \|_{\cH_{K,n}}\\
&\le \|C_{K,n}^\nu(C_{K,n}+\lambda I_{\cH_{K,n}})^{-1}\tilde{g}_{K,n} \|_{\cH_{K,n}}\\
&+|\bar{\varepsilon}| \cdot \|C_{K,n}^\nu (C_{K,n}+\lambda I_{\cH_{K,n}})^{-1}(\bar{K}_n-\mu_{K,n})\|_{\cH_{K,n}}\\
&:=J_{1,n}+J_{2,n}.
\end{aligned}
\end{equation}
First, we compute $J_{1,n}$.
By Parseval's identity, for any $0<\nu\le 1/2$, 
\begin{equation*}
\begin{aligned}
&\|C_{K,n}^\nu (C_{K,n}+\lambda I_{\cH_{K,n}})^{-1}\tilde{g}_{K,n} \|_{\cH_{K,n}}^2\\
&=\sum_{k \ge 1}\langle C_{K,n}^\nu(C_{K,n}+\lambda I_{\cH_{K,n}})^{-1}\tilde{g}_{K,n}, \phi_{k,n} \rangle_{\cH_{K,n}}^2\\
&=\sum_{k \ge 1}\langle \tilde{g}_{K,n}, (C_{K,n}+\lambda I_{\cH_{K,n}})^{-1}C_{K,n}^\nu \phi_{k,n} \rangle_{\cH_{K,n}}^2\\
&=\sum_{k\ge 1}\left\langle \frac{1}{M}\sum_{m=1}^M (K_{\bmX_m,n}-\mu_{K,n})\varepsilon_m, \frac{s_{k,n}^\nu}{\lambda+s_{k,n}}\phi_{k,n} \right\rangle_{\cH_{K,n}}^2\\
&=\sum_{k \ge 1}\frac{s_{k,n}^{2\nu}}{(\lambda+s_{k,n})^2}\left(\frac{1}{M}\sum_{m=1}^M \varepsilon_m \langle K_{\bmX_m,n}-\mu_{K,n}, \phi_{k,n} \rangle_{\cH_{K,n}} \right)^2.
\end{aligned}
\end{equation*}
We take expectations on both sides of the above equalities, and get that for some constant $d_1>0$,
\begin{equation}
\begin{aligned}\label{proof of lemma3 eq1}
&\bbE\| C_{K,n}^\nu (C_{K,n}+\lambda I_{\cH_{K,n}})^{-1}\tilde{g}_{K,n}\|_{\cH_{K,n}}^2\\
&=\sum_{k \ge 1}\frac{s_{k,n}^{2\nu}}{(\lambda+s_{k,n})^2}\bbE\left(\frac{1}{M}\sum_{m=1}^M \varepsilon_m \langle  K_{\bmX_m,n}-\mu_{K,n}, \phi_{k,n}\rangle_{\cH_{K,n}} \right)^2\\
&=\frac{1}{M}\sum_{k \ge 1} \frac{s_{k,n}^{2\nu}}{(\lambda+s_{k,n})^2}\bbE\left(\varepsilon_1^2 \langle K_{\bmX_1,n}-\mu_{K,n}, \phi_{k,n}\rangle_{\cH_{K,n}}^2 \right)\\
&\le \frac{\tau^2}{M}\sum_{k \ge 1}\frac{s_{k,n}^{2\nu}}{(\lambda+s_{k,n})^2}\bbE\left(\langle K_{\bmX_1,n}-\mu_{K,n}, \phi_{k,n}\rangle_{\cH_{K,n}}^2 \right)\\
&= \frac{\tau^2}{M}\sum_{k \ge 1}\frac{s_{k,n}^{2\nu+1}}{(\lambda+s_{k,n})^2}\\
&\le \frac{d_1 \tau^2}{M\lambda^{1-2\nu}}\left(1+(\lambda/a_n)^{-1/(2r_1)}\right).
\end{aligned}
\end{equation}

For the first inequality, put $Z_{m,k,n}=\langle K_{\bmX_m,n}-\mu_{K,n},\phi_{k,n}\rangle_{\cH_{K,n}}$. Conditional mean zero gives $\bbE(\varepsilon_mZ_{m,k,n})=0$, and independence of the observations eliminates cross terms with distinct $m$. The conditional second-moment bound gives
\[
\begin{aligned}
\bbE(\varepsilon_1^2Z_{1,k,n}^2)
&=\bbE\{Z_{1,k,n}^2\bbE(\varepsilon_1^2\mid\bmX_1)\}\\
&\le\tau^2\bbE Z_{1,k,n}^2
=\tau^2s_{k,n}.
\end{aligned}
\]
The last inequality in \eqref{proof of lemma3 eq1} uses \eqref{eq:weighted-spectral-sum}, whose calculation is valid for the full range $0<\nu\le1/2$ used here.

By the Markov inequality, 
\begin{equation}\label{proof of lemma3 J1}
\begin{aligned}
J_{1,n}=O_p\left((M a_n^{1-2\nu}(\lambda/a_n)^{1-2\nu+1/(2r_1)})^{-1/2}\right).
\end{aligned}
\end{equation}

Next, we compute $J_{2,n}$.
By Parseval's identity, for any $0<\nu\le 1/2$,
\begin{equation*}
\begin{aligned}
&\|C_{K,n}^\nu (C_{K,n}+\lambda I_{\cH_{K,n}})^{-1}(\bar{K}_n-\mu_{K,n})\|_{\cH_{K,n}}^2\\
&=\sum_{k \ge 1}\left\langle C_{K,n}^\nu (C_{K,n}+\lambda I_{\cH_{K,n}})^{-1}(\bar{K}_n-\mu_{K,n}), \phi_{k,n}\right\rangle_{\cH_{K,n}}^2\\
&=\sum_{k \ge 1}\left\langle \bar{K}_n-\mu_{K,n}, (C_{K,n}+\lambda I_{\cH_{K,n}})^{-1}C_{K,n}^\nu \phi_{k,n}\right\rangle_{\cH_{K,n}}^2\\
&=\sum_{k \ge 1}\left\langle \frac{1}{M}\sum_{m=1}^M (K_{\bmX_m,n}-\mu_{K,n}), \frac{s_{k,n}^\nu}{\lambda+s_{k,n}}\phi_{k,n} \right\rangle_{\cH_{K,n}}^2\\
&=\sum_{k \ge 1}\frac{s_{k,n}^{2\nu}}{(\lambda+s_{k,n})^2}\left(\frac{1}{M}\sum_{m=1}^M \langle K_{\bmX_m,n}-\mu_{K,n}, \phi_{k,n} \rangle_{\cH_{K,n}} \right)^2.
\end{aligned}
\end{equation*}
We take expectations on both sides of the above equalities, and get that for some constant $d_2>0$,
\begin{equation}
\begin{aligned}\label{proof of lemma3 eq2}
&\bbE\| C_{K,n}^\nu (C_{K,n}+\lambda I_{\cH_{K,n}})^{-1}(\bar{K}_n-\mu_{K,n})\|_{\cH_{K,n}}^2\\
&=\sum_{k \ge 1}\frac{s_{k,n}^{2\nu}}{(\lambda+s_{k,n})^2}\bbE\left(\frac{1}{M}\sum_{m=1}^M \langle  K_{\bmX_m,n}-\mu_{K,n}, \phi_{k,n}\rangle_{\cH_{K,n}} \right)^2\\
&=\frac{1}{M}\sum_{k \ge 1} \frac{s_{k,n}^{2\nu}}{(\lambda+s_{k,n})^2}\bbE\left(\langle K_{\bmX_1,n}-\mu_{K,n}, \phi_{k,n}\rangle_{\cH_{K,n}}^2 \right)\\
&= \frac{1}{M}\sum_{k \ge 1}\frac{s_{k,n}^{2\nu+1}}{(\lambda+s_{k,n})^2}\\
&\le \frac{d_2}{M\lambda^{1-2\nu}}\left(1+(\lambda/a_n)^{-1/(2r_1)}\right).
\end{aligned}
\end{equation}
By the Markov inequality and the fact that $\bar{\varepsilon}=O_p(M^{-1/2})$, we get
\begin{equation}\label{proof of lemma3 J2}
\begin{aligned}
J_{2,n}&=O_p(M^{-1/2})O_p\left((M a_n^{1-2\nu}(\lambda/a_n)^{1-2\nu+1/(2r_1)})^{-1/2}\right)\\
&=O_p\left(M^{-1}(a_n^{1-2\nu}(\lambda/a_n)^{1-2\nu+1/(2r_1)})^{-1/2}\right).
\end{aligned}
\end{equation}
By combining $J_{1,n}$ and $J_{2,n}$, we get the desired result of the lemma.
\qed
% ----------------------------------------------------------
\section{Numerical implementation and diagnostics} \label{sec:Additional numerical studies results}
% -----------------------------------------------------------
% -----------------------------------------------------------

% ----------------------------------------------------------
\subsection{Numerical implementation}
\label{sec:simulation_implementation}

For computation, the infinite-interval population process in \eqref{eq:verified_step_input} is approximated by retaining the first $K=256$ intervals with their original lengths and setting the input to zero elsewhere. The zero-input remainder has length $1-\sum_{k=1}^{256}\ell_k$.
We use the first $J=30$ terms of $\gamma_0$ in \eqref{eq:simulation_reference_u}; every integral over a retained interval and the zero-input remainder is analytic.
This finite-interval population covariance has rank at most $15K$ and therefore does not literally satisfy the infinite-spectrum clause of (A1).

The interval positions, not just their lengths, enter $G_k=\int_{\mathcal I_k}\gamma_0(t)\,dt$. Equation~\eqref{eq:canonical-interval-placement} gives an admissible placement for the population construction.
% AUTHOR CHECK: confirm the interval endpoints used by the original numerical
% implementation. Its source was not included in the materials reviewed.

For a quantitative kernel approximation bound, couple the infinite process and its truncation by sharing the first $K$ sign vectors. Let $K^{[K]}$ denote the kernel of the truncated inputs and let $u_k\in[0,1]$ be the pointwise density overlap on interval $k$. Then
\begin{equation}\label{eq:interval-truncation-kernel-bound}
\begin{aligned}
0\le K^{[K]}-K
&=\sum_{k>K}\ell_k(1-u_k)\\
&\le T_K:=\sum_{k>K}\ell_k\\
&\le\frac{K^{1-2r}}{2(2r-1)\sum_{j\ge1}j^{-2r}}.
\end{aligned}
\end{equation}
The last inequality uses $\sum_{k>K}k^{-2r}\le\int_K^\infty x^{-2r}\,dx$.
At $r=1$ and $K=256$, $T_K\simeq1.185\times10^{-3}$.
For the truncated sine profile $\gamma_0^{[J]}$, orthonormality gives
\[
\|\gamma_0-\gamma_0^{[J]}\|_2
=4\left(\sum_{j>J}j^{-4}\right)^{1/2}
\le\frac{4}{\sqrt3\,J^{3/2}}.
\]
These bounds concern kernel and profile approximations; they are not fitted-risk error bounds, and they do not prove a rate for cross-validation-selected penalties.

Since $\|A_{\mathsf{e},n}\|_{HS}=1$, orthonormality
of the sine functions and the feature-space/RKHS
isometry give
\[
\|f_{\mathsf{e},n}^{(a)}\|_{\mathcal H_{K_{\mathsf{e},n}^{(a)}}}
\le
\|\mathcal M_{0,\mathsf{e},n}\|_{\mathcal G_n}
=
4\left(\sum_{j=1}^{\infty}j^{-4}\right)^{1/2}
<5.
\]
The same bound holds for the 30-term measurement profile.

% -----------------------------------------------------------
\subsection{Training-only tuning grids}
\label{sec:supp_simulation_tuning}

Five-fold cross-validation centers each kernel within
the current training fold. For E1$^{(a)}$ and
E2$^{(a)}$, the ridge penalties are
$a_n\{e^{-b}:b=1,\ldots,16\}$; for Gaussian
functional kernel ridge regression, they are
$\{e^{-b}:b=1,\ldots,16\}$.
For a fixed target and kernel, let
$\mathcal V_1,\ldots,\mathcal V_5$ partition the
$M$ training observations, and let
$\hat f_{\lambda}^{(-v)}$ be the regression function
fitted outside $\mathcal V_v$. The selected ridge
penalty minimizes the pooled validation squared error:
\begin{equation}\label{eq:supp_simulation_cv_tuning}
\hat\lambda
=\mathop{\arg\min}_{\lambda\in\Lambda}
\sum_{v=1}^{5}\sum_{i\in\mathcal V_v}
\bigl(Y_i-\hat f_{\lambda}^{(-v)}(\bmX_i)\bigr)^2,
\end{equation}
where $\Lambda$ is the corresponding ridge grid above.
For Gaussian regression, the bandwidth and ridge
penalty are selected jointly by the analogous criterion;
the bandwidth candidates are computed from the full
training sample and held fixed across its validation
folds. FPCR selects its component count using the
same pooled validation squared error.

Gaussian bandwidth candidates are determined from
the pairwise $L_2$ distances between training input
functions:
\[
\begin{aligned}
D_{ij}
&:=\left(
\int_0^1
\|\mathbf X_i(t)-\mathbf X_j(t)\|^2\,{\rm d}t
\right)^{1/2}\\
&=\left(
\sum_{k=1}^{256}\ell_k
\|\delta_k(\mathbf W_{ik}-\mathbf W_{jk})\|^2
\right)^{1/2}.
\end{aligned}
\]
Let $q_u$ denote the empirical $u$-quantile of
$\{D_{ij}:i<j\}$ in the training sample.
The bandwidth grid includes the quantiles
\[
q_{0.001},\ q_{0.005},\ q_{0.01},\ q_{0.025},\
q_{0.05},\ q_{0.1},\ q_{0.25},\ q_{0.5},\
q_{0.75},\ q_{0.9}.
\]
To include smaller bandwidths, we additionally use
\[
\frac{q_{0.001}}{2},\qquad
\frac{q_{0.001}}{4},\qquad
\frac{q_{0.001}}{8},\qquad
\frac{q_{0.001}}{16}.
\]
All quantiles are computed using training inputs only.

For functional principal component regression (FPCR),
the four channels of each input function are analyzed
jointly. Write
$\mathbf x_{ik}=\delta_k\mathbf W_{ik}$ and form
the weighted coordinate vector
\[
\mathbf z_i
=
\bigl(
\sqrt{\ell_1}\mathbf x_{i1}^{\top},
\ldots,
\sqrt{\ell_{256}}\mathbf x_{i,256}^{\top}
\bigr)^{\top}.
\]
The square-root weights ensure that the Euclidean
inner product of these vectors equals the functional
$L_2$ inner product:
\[
\mathbf z_i^{\top}\mathbf z_j
=
\sum_{k=1}^{256}
\ell_k\mathbf x_{ik}^{\top}\mathbf x_{jk}
=
\int_0^1
\mathbf X_i(t)^{\top}\mathbf X_j(t)\,{\rm d}t.
\]
Channel standardization and PCA are fitted using
only the current training fold, with the same interval
weights applied to the standardized coordinates.
The number of retained components is selected by
five-fold cross-validation on training responses,
with an unpenalized intercept. Candidate component
counts range from 1 to 48, subject to the effective
rank of the training-fold data matrix. 

% -----------------------------------------------------------
\subsection{Gaussian and FPCR comparisons and numerical diagnostics}
\label{sec:additional_phase_scaled_simulation}

\begin{figure}[p]
\centering
\captionsetup[subfigure]{justification=centering,singlelinecheck=false}
\begin{subfigure}[t]{0.47\linewidth}\centering
\includegraphics[width=\linewidth]{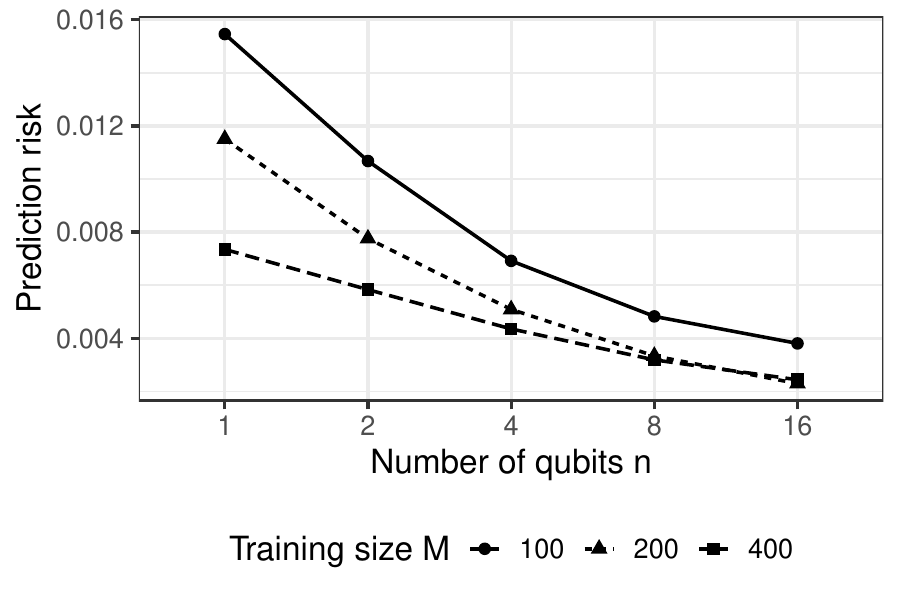}
\caption{E1$^{(a)}$, $\varrho=0$}\end{subfigure}
\hfill
\begin{subfigure}[t]{0.47\linewidth}\centering
\includegraphics[width=\linewidth]{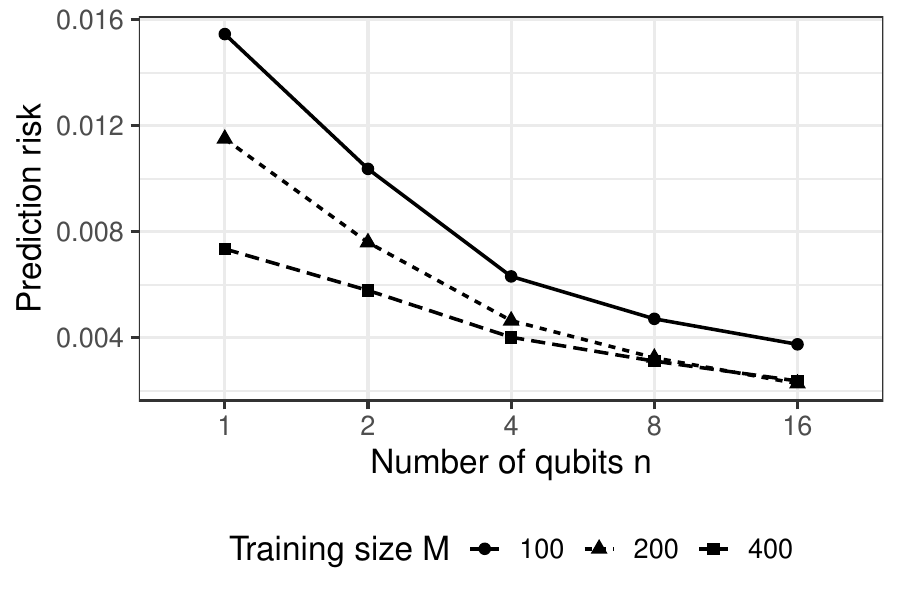}
\caption{E2$^{(a)}$, $\varrho=0$}\end{subfigure}
\par\smallskip
\begin{subfigure}[t]{0.47\linewidth}\centering
\includegraphics[width=\linewidth]{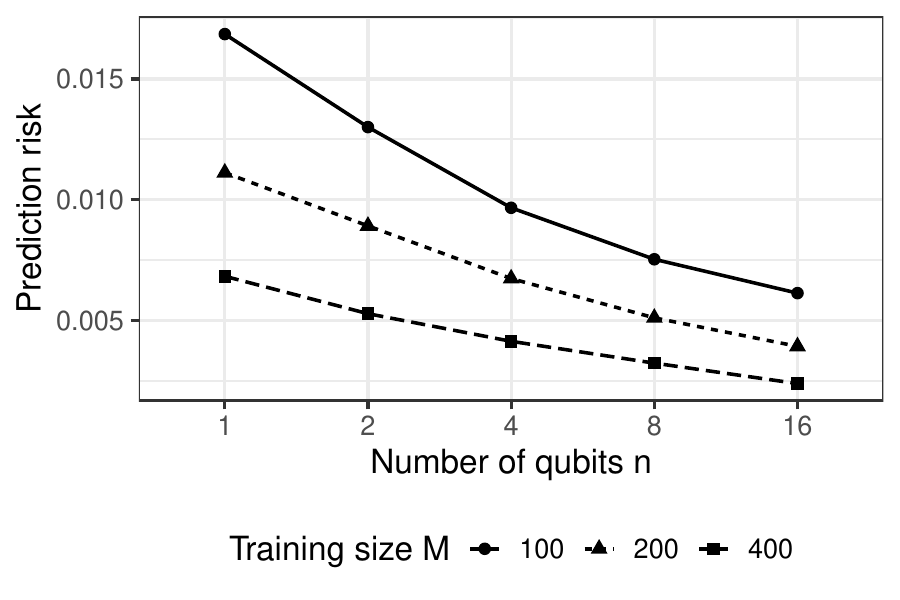}
\caption{E1$^{(a)}$, $\varrho=0.3$}\end{subfigure}
\hfill
\begin{subfigure}[t]{0.47\linewidth}\centering
\includegraphics[width=\linewidth]{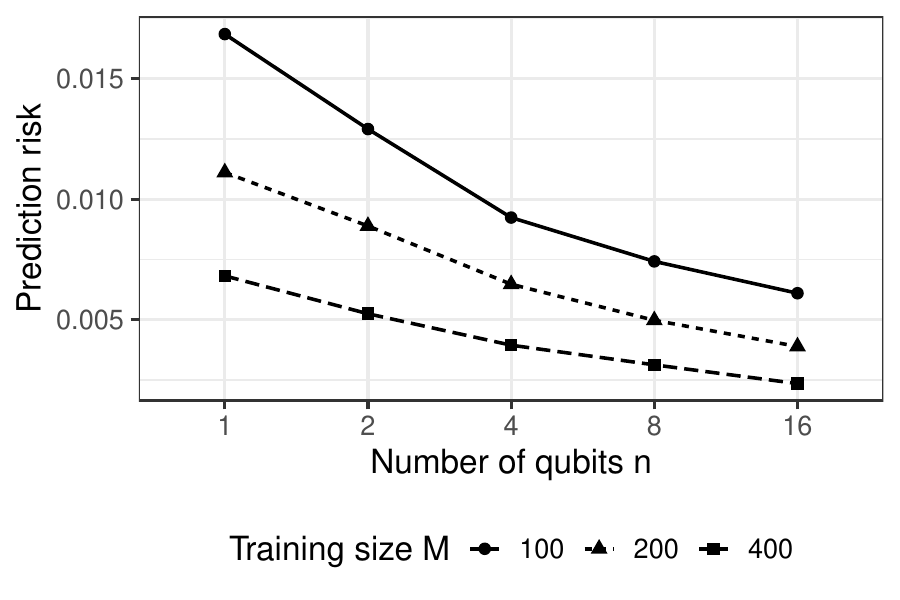}
\caption{E2$^{(a)}$, $\varrho=0.3$}\end{subfigure}
\par\smallskip
\begin{subfigure}[t]{0.47\linewidth}\centering
\includegraphics[width=\linewidth]{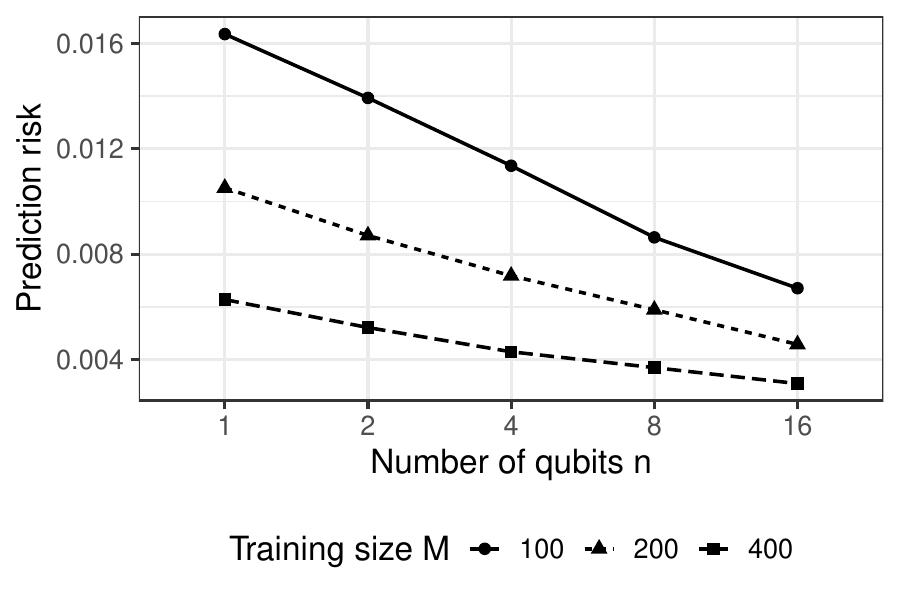}
\caption{E1$^{(a)}$, $\varrho=0.75$}\end{subfigure}
\hfill
\begin{subfigure}[t]{0.47\linewidth}\centering
\includegraphics[width=\linewidth]{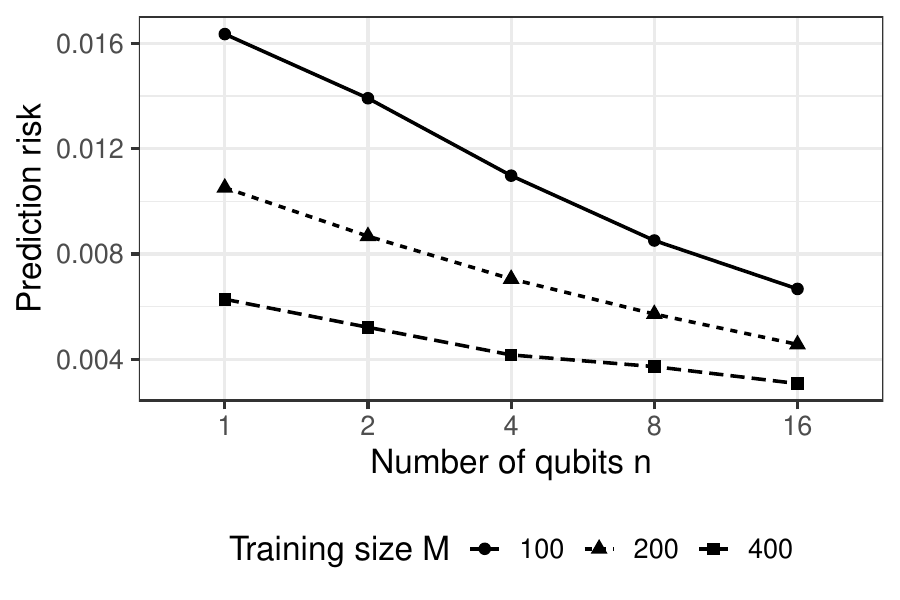}
\caption{E2$^{(a)}$, $\varrho=0.75$}\end{subfigure}
\caption{Gaussian functional kernel ridge regression on the
E1$^{(a)}$ (left column) and E2$^{(a)}$ (right column)
targets. Rows correspond to $\varrho=0,0.3,0.75$ from
top to bottom. Each panel shows mean centered prediction
risk over 100 repetitions for $M=100,200,400$ and
$n=1,2,4,8,16$.}
\label{fig:gaussian_risk_comparison}
\label{fig:gaussian_risk_e1}
\label{fig:gaussian_risk_e2}
\end{figure}

\begin{figure}[p]
\centering
\captionsetup[subfigure]{justification=centering,singlelinecheck=false}
\begin{subfigure}[t]{0.47\linewidth}\centering
\includegraphics[width=\linewidth]{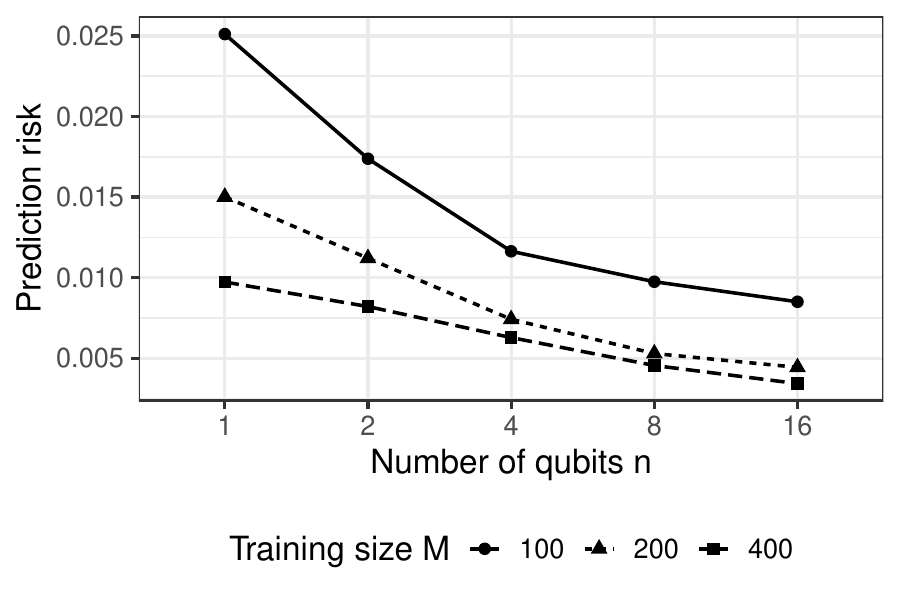}
\caption{E1$^{(a)}$, $\varrho=0$}\end{subfigure}
\hfill
\begin{subfigure}[t]{0.47\linewidth}\centering
\includegraphics[width=\linewidth]{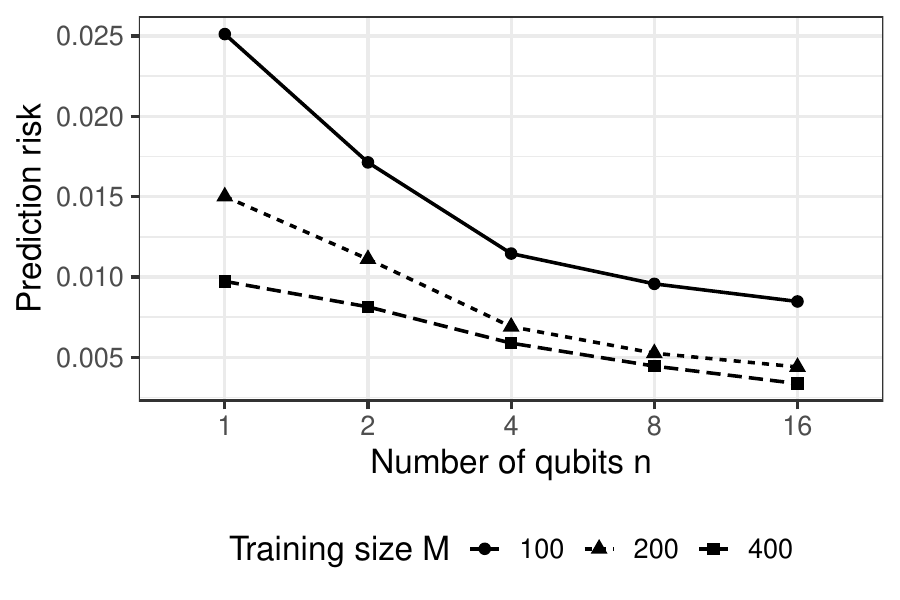}
\caption{E2$^{(a)}$, $\varrho=0$}\end{subfigure}
\par\smallskip
\begin{subfigure}[t]{0.47\linewidth}\centering
\includegraphics[width=\linewidth]{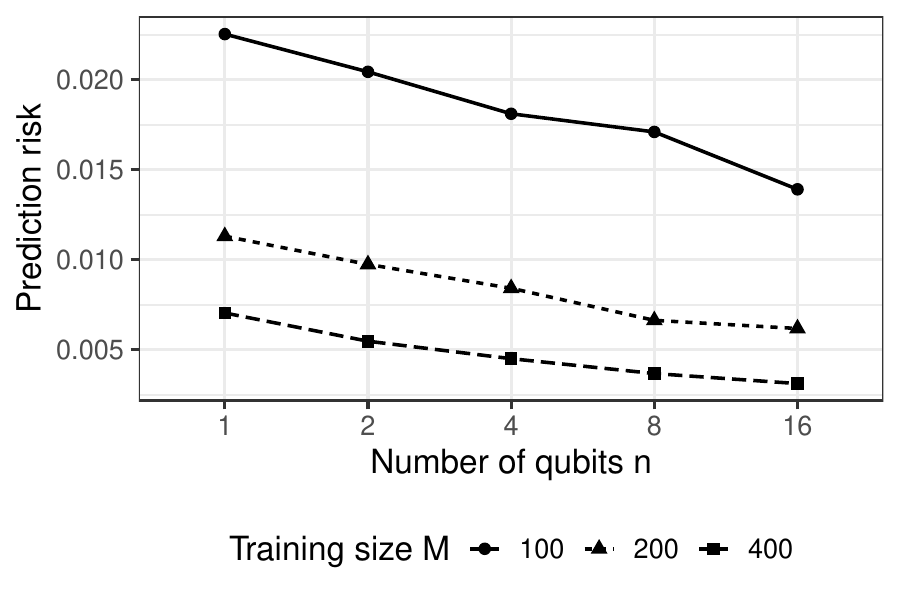}
\caption{E1$^{(a)}$, $\varrho=0.3$}\end{subfigure}
\hfill
\begin{subfigure}[t]{0.47\linewidth}\centering
\includegraphics[width=\linewidth]{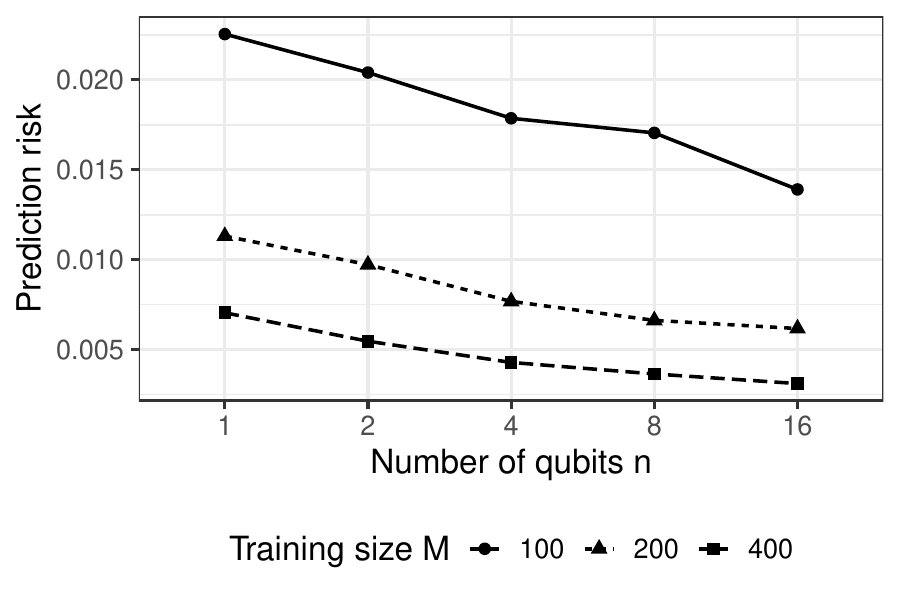}
\caption{E2$^{(a)}$, $\varrho=0.3$}\end{subfigure}
\par\smallskip
\begin{subfigure}[t]{0.47\linewidth}\centering
\includegraphics[width=\linewidth]{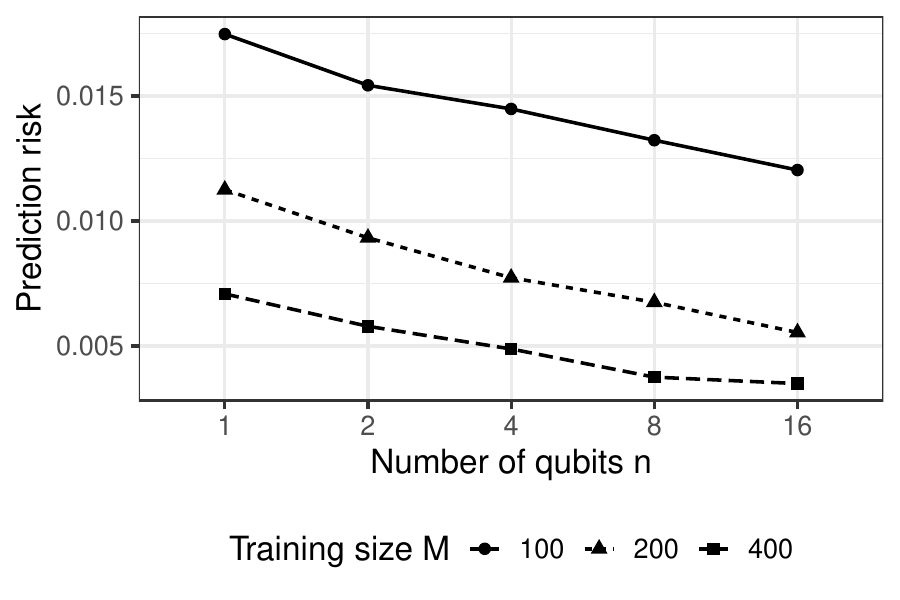}
\caption{E1$^{(a)}$, $\varrho=0.75$}\end{subfigure}
\hfill
\begin{subfigure}[t]{0.47\linewidth}\centering
\includegraphics[width=\linewidth]{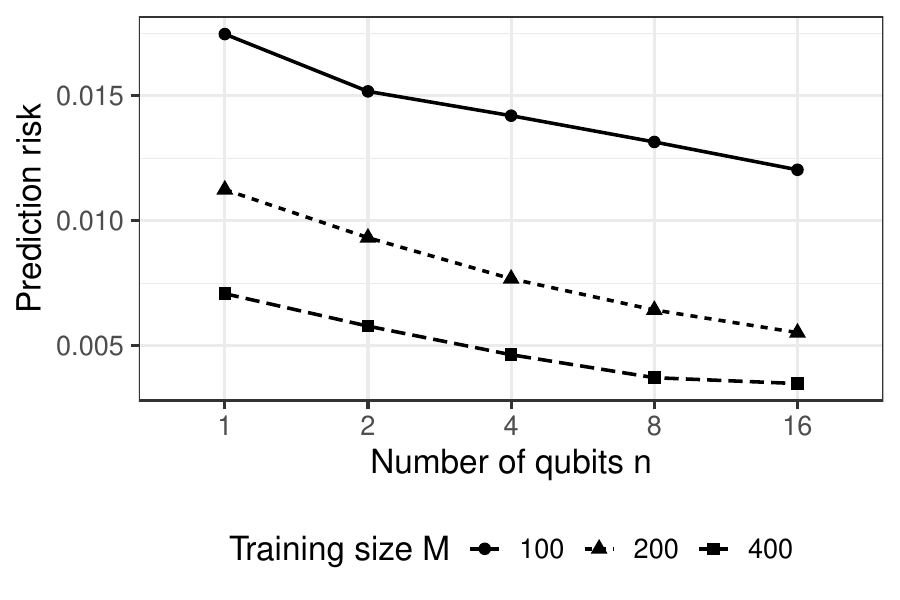}
\caption{E2$^{(a)}$, $\varrho=0.75$}\end{subfigure}
\caption{Functional principal component regression on the
E1$^{(a)}$ (left column) and E2$^{(a)}$ (right column)
targets. Rows correspond to $\varrho=0,0.3,0.75$ from
top to bottom. Each panel shows mean centered prediction
risk over 100 repetitions for $M=100,200,400$ and
$n=1,2,4,8,16$. The horizontal axis indexes the
target-generating encoding. The component count is
selected from $1,\ldots,48$ by five-fold cross-validation.}
\label{fig:fpcr_risk_comparison}
\label{fig:fpcr_risk_e1}
\label{fig:fpcr_risk_e2}
\end{figure}

\Cref{fig:gaussian_risk_comparison} reports 100-repetition
mean centered risk for Gaussian regression on the same
input functions and E1$^{(a)}$ or E2$^{(a)}$ targets as in
the main text. \Cref{fig:fpcr_risk_comparison} reports
the corresponding FPCR results. In each figure, the
left and right columns show the E1$^{(a)}$ and E2$^{(a)}$
targets, respectively, and the rows correspond to
$\varrho=0,0.3,0.75$ from top to bottom.
The FPCR runs use the same sampled input functions,
response noise, and validation folds as the kernel
methods within each repetition.
For FPCR, $n$ indexes the target-generating encoding;
the regression uses the four input functions for every $n$.

\Cref{tab:phase_scaled_benchmarks} reports mean
centered and relative centered prediction risks at
$M=400$ and $n=16$. Encoded denotes E1$^{(a)}$
fitted to the E1$^{(a)}$ target or E2$^{(a)}$
fitted to the E2$^{(a)}$ target. Constant-only denotes
$\hat f_{\mathrm{const}}^{(\mathsf e,n)}(\bmx)
=\bar Y_{\mathrm{train}}^{(\mathsf e,n)}$, which predicts
the training response mean for every input. Its centered
risk equals the empirical test-signal variance in each
repetition. The relative centered risk in
\eqref{eq:simulation_relative_centered_risk} divides
each repetition's risk by that repetition's test-signal
variance before averaging. All entries are means over
100 repetitions; parentheses give Monte Carlo standard
errors where shown. Centered risks are in units of
$10^{-3}$, whereas relative risks are dimensionless.

\par\smallskip
\begin{center}
\small
\begin{tabular}{@{}cccrrrr@{}}
\toprule
$\varrho$ & Target & Measure & Encoded & Gaussian & FPCR
& Constant-only \\
\midrule
$0$ & E1 & Centered risk & $1.826\,(0.139)$ & $2.439\,(0.313)$ & $3.428\,(0.354)$ & $1.390\,(0.016)$ \\
 &  & Relative risk & $1.324\,(0.101)$ & $1.764\,(0.227)$ & $2.514\,(0.266)$ & $1.000$ \\
\addlinespace[2pt]
$0$ & E2 & Centered risk & $1.682\,(0.105)$ & $2.369\,(0.306)$ & $3.372\,(0.358)$ & $1.353\,(0.016)$ \\
 &  & Relative risk & $1.253\,(0.079)$ & $1.760\,(0.228)$ & $2.538\,(0.275)$ & $1.000$ \\
\addlinespace[2pt]
$0.3$ & E1 & Centered risk & $1.945\,(0.134)$ & $2.380\,(0.149)$ & $3.127\,(0.302)$ & $2.123\,(0.029)$ \\
 &  & Relative risk & $0.919\,(0.063)$ & $1.129\,(0.073)$ & $1.492\,(0.147)$ & $1.000$ \\
\addlinespace[2pt]
$0.3$ & E2 & Centered risk & $2.312\,(0.198)$ & $2.357\,(0.149)$ & $3.115\,(0.302)$ & $2.078\,(0.028)$ \\
 &  & Relative risk & $1.116\,(0.092)$ & $1.142\,(0.075)$ & $1.517\,(0.150)$ & $1.000$ \\
\addlinespace[2pt]
$0.75$ & E1 & Centered risk & $2.267\,(0.135)$ & $3.094\,(0.259)$ & $3.502\,(0.337)$ & $4.085\,(0.049)$ \\
 &  & Relative risk & $0.560\,(0.033)$ & $0.760\,(0.060)$ & $0.862\,(0.080)$ & $1.000$ \\
\addlinespace[2pt]
$0.75$ & E2 & Centered risk & $2.534\,(0.120)$ & $3.079\,(0.259)$ & $3.491\,(0.337)$ & $4.024\,(0.049)$ \\
 &  & Relative risk & $0.636\,(0.031)$ & $0.767\,(0.061)$ & $0.873\,(0.081)$ & $1.000$ \\
\bottomrule
\end{tabular}
\end{center}
\refstepcounter{table}\label{tab:phase_scaled_benchmarks}
\noindent\begin{minipage}{\columnwidth}
\raggedright\small
\textbf{TABLE~\thetable.} Mean centered and relative
centered prediction risks at $M=400$ and $n=16$.
Centered risks and their Monte Carlo standard errors
are in units of $10^{-3}$; relative risks are dimensionless.
Parentheses give Monte Carlo standard errors.
\end{minipage}
\par\smallskip

The E1 test-signal variance at $M=400$,
$\varrho=0$ falls from $0.019889$ ($n=1$)
to $0.001390$ ($n=16$); thus decreasing absolute
risk does not by itself show improved prediction.
At $n=16$, $\varrho=0$, the constant-only benchmark
still outperforms E1, whereas at $\varrho=0.75$
the mean relative centered risks of E1 and E2 are $0.560$
and $0.636$ (\cref{tab:phase_scaled_benchmarks}). The target changes with $n$.
Some selected regularization or bandwidth values
reach the candidate-grid boundary (at most $61\%$
and $54\%$ of repetitions, respectively), so
grid sensitivity has not been established.

At $M=400$ and $n=16$, FPCR has higher mean centered
risk than the encoded and Gaussian methods on both
targets at each correlation setting in
\cref{tab:phase_scaled_benchmarks}.
Its mean relative centered risk is below one only at
$\varrho=0.75$ among these settings
(\cref{tab:phase_scaled_benchmarks}).

% -----------------------------------------------------------
\subsection{Real-data encoding and tuning diagnostics}
\label{sec:supp_real_data_protocol}

The Seoul bike-sharing analysis uses the original
fixed-strength E1 and E2 encodings with
$\gamma=\zeta=1$, rather than the phase-scaled
synthetic-study encodings. Every method is evaluated
on the same 238 days with five outer folds and five
inner folds for tuning. Weather inputs are
standardized using training data within each fold;
daily rental totals remain on their original scale.
The quantum ridge candidates retain the comparison
grid $\Lambda_n=\{c/n:c\in\{4,2,1,e^{-1},\ldots,e^{-16}\}\}$;
Gaussian ridge uses the same $c$ values. For an outer
fold $v$, partition its training days into five inner
validation folds $\mathcal J_{v,1},\ldots,\mathcal J_{v,5}$.
For E1 or E2 at fixed $n$, let
$\hat f_{\lambda}^{(-v,-s)}$ be the fit on the outer
training days excluding $\mathcal J_{v,s}$. The ridge
penalty for outer fold $v$ is selected by minimizing
the pooled inner-fold squared prediction error:
\begin{equation}\label{eq:supp_real_data_inner_cv}
\hat\lambda_v
=\mathop{\arg\min}_{\lambda\in\Lambda_n}
\sum_{s=1}^{5}\sum_{i\in\mathcal J_{v,s}}
\bigl(Y_i-\hat f_{\lambda}^{(-v,-s)}(\bmX_i)\bigr)^2.
\end{equation}
Gaussian ridge and bandwidth are selected jointly by
the analogous criterion; each bandwidth candidate is
recomputed from its inner training fold. FPCR selects
its component count by the same inner-fold criterion.
These are tuning-grid
choices for the real-data comparison: the factor
$1/n$ in the ridge candidates does not turn the
fixed-strength encodings into $a_n=1/n$ encodings.

% -----------------------------------------------------------

% -----------------------------------------------------------

\FloatBarrier
% -----------------------------------------------------------

\end{document}